\documentclass[10pt,twocolumn,letterpaper]{article}

\usepackage[pagenumbers]{cvpr}
\usepackage{pifont}
\usepackage{multicol}
\usepackage{multirow}
\usepackage{graphicx}
\usepackage{microtype}

\usepackage{microtype}

\renewcommand{\paragraph}[1]{\vspace{.5em}\noindent\textbf{#1.}}

\definecolor{cvprblue}{rgb}{0.21,0.49,0.74}
\usepackage[pagebackref,breaklinks,colorlinks,allcolors=cvprblue]{hyperref}

\newcommand{\cmark}{\ding{51}}
\newcommand{\xmark}{\ding{55}}

\title{Artisan3D: Reconstructing 3D Indoor Scenes with Agents that Disambiguate
Geometry, Materials, and Lighting}

\author{
Yu Fu$^{1}$ \quad Mohana Kannan Ravikumar$^{1}$ \quad Tanishq Singh Rathore$^{1}$\\
Sunghyun Cho$^{2}$ \quad Ravi Ramamoorthi$^{1}$ \quad Manmohan Chandraker$^{1}$\\[2pt]
$^{1}$University of California San Diego \quad $^{2}$POSTECH
}

\begin{document}
\twocolumn[{%
    \renewcommand\twocolumn[1][]{#1}%
    \maketitle
    \addtocontents{toc}{\protect\setcounter{tocdepth}{-10}}
    \begin{center}
    \centering
    \captionsetup{type=figure}
    \includegraphics[width=\textwidth]{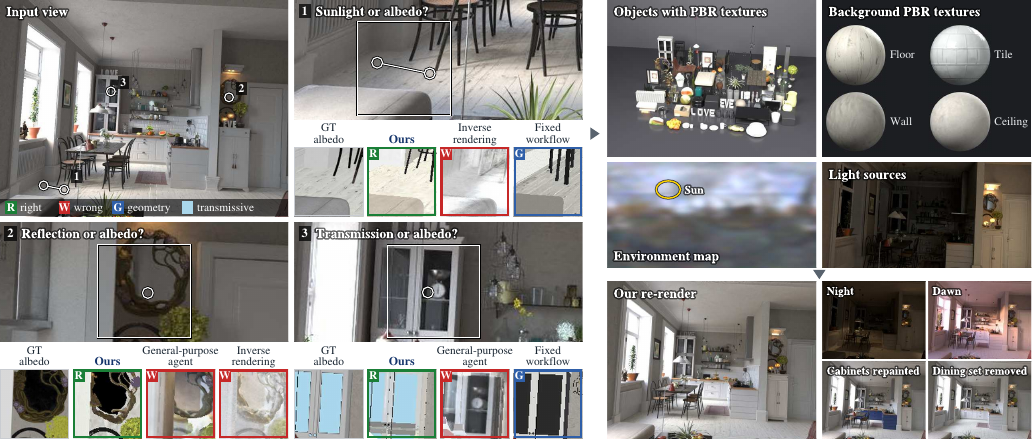}
    \caption{Given multi-view images, Artisan3D reconstructs an editable 3D indoor scene and resolves the ambiguity among its geometry, materials, and lighting.
    \textit{Left}: Three ambiguous cases in an input view.
    For each case, we show the ground-truth albedo next to the Artisan3D albedo and two baselines, each tagged as right (R), wrong in material or lighting (W), or wrong in geometry (G).
    Artisan3D explains the bright floor by sunlight, the mirror by reflection (a mirror has no albedo and is black), and the glass by transmission (marked blue), while each baseline fails on different cases.
    \textit{Top right}: The reconstructed textured objects, background textures, and lighting.
    \textit{Bottom right}: Our re-render of the view and four edits.}
    \label{fig:teaser}
\end{center}

}]
\begin{abstract}
    Reconstructing a 3D scene from sparse views is ill-posed.
    Geometry, materials, and lighting jointly explain each pixel.
    Inverse rendering methods resolve this ambiguity with a prior fixed in the method.
    However, a fixed prior fails when two regions look alike in the images but need different interpretations.
    Agents built on vision-language models can make such case-by-case decisions.
    Yet recent agentic reconstruction systems either run them inside a stage-based workflow, which limits them to the problems the workflow was designed for, or let them direct the work with tools built only for geometry.
    Being agentic is not enough. Like inverse rendering with its priors, an agent depends on the knowledge in its tools and skills, without which it explains each observation by trial and error.
    We present Artisan3D, which reconstructs indoor scenes with agents that decide the workflow from measurements.
    Its tools and skills cover materials and lighting as well as geometry, and verification gives the agents visual, metric, and semantic feedback on how the renders differ from the input views.
    In our experiments, Artisan3D re-renders the test views with higher perceptual quality, resolves more ambiguous cases, and responds more correctly to edits than inverse rendering methods, an agentic system with a stage-based workflow, and a general-purpose agent.
    A taxonomy of ambiguous cases shows where the agents' decisions improve on a fixed prior and on a stage-based workflow.
    In ablations, removing the adaptive planning, the tools, the skills, or the verification each degrades the reconstruction.
    Code will be released at \url{https://fyrichie.github.io/Artisan3D/}.
\end{abstract}
\vspace{-1em}
\section{Introduction}
\label{sec:intro}

Reconstructing a fully decomposed and editable 3D indoor scene from sparse views is highly ambiguous, since a few images must determine its geometry, materials, and lighting (\Cref{fig:teaser}).
These three jointly explain each pixel: a shading gradient on a wall may come from the albedo or the illumination, and a dark line may be a groove or paint.
Different combinations of the three can produce the same images~\cite{barrow1978recovering, ramamoorthi2001signal}, but only one is the actual scene.
A reconstruction method must still choose one combination with its prior, which matters once the scene is edited: a shadow deemed to be paint stays on the wall when the light moves.

Inverse rendering methods inject this prior into the method, as a regularizer in optimization-based methods~\cite{wu2023fipt, lin2025iris} or as the training data in learning-based ones~\cite{zeng2024rgbx, liang2025diffusionrenderer, wu2026mvinverse}.
Both produce physically based materials and lighting, and optimization-based methods reproduce the input images closely.
Yet no fixed prior is right everywhere.
For example, the inverse rendering method in \Cref{fig:teaser} (top-middle) keeps the sun patches on the table and floor in the albedo.
What is needed instead is an adaptive decision for each object and region made by looking at it.

A vision-language model (VLM) agent can make such decisions.
When solving a problem that it has never encountered before, its reasoning ability makes it possible to find new solutions.
Instead of following a stage-based workflow, it can test a hypothesis about a region with tools and compare the alternatives by rendering them~\cite{yin2026vision}.
Recent VLM-based reconstruction systems, however, mostly have workflows with predefined stages, and let the VLM act only within each stage~\cite{huang2026literealityagent, xie2026codimrecon, kim2026sceneconductor, sun2026harmony, chen2026lumera, qin2026lucida}.
This narrows the search, but the agent's reasoning then cannot reach a case that does not follow the workflow stages.

\begin{figure*}[t]
    \centering
    \includegraphics[width=\textwidth]{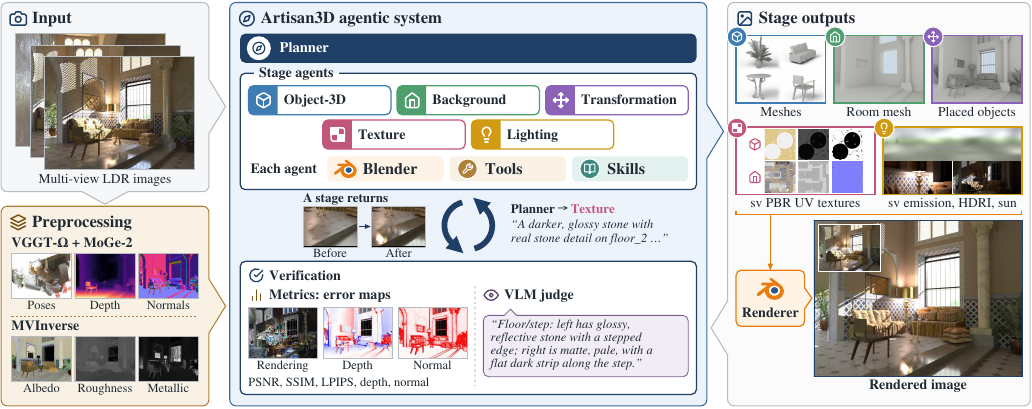}
    \caption{\textbf{Overview of Artisan3D.}
    Preprocessing estimates camera poses, depth, and normals and per-view intrinscis.
    A planner dispatches five stage agents, one at a time, and each has tools, skills, and access to in Blender.
    A renderer turns the stage outputs into a rendered image (inset: the input image).
    When a stage returns, verification compares the scene with every input view by metrics, shown as rendering, depth, and normal error maps.
    A VLM judge also describes the differences in text.
    The planner then decides what to dispatch next.
    }
    \vspace{-0.2cm}
    \label{fig:pipeline}
\end{figure*}

Making the process agentic does not by itself make it effective.
Just as inverse rendering is limited by its regularizer or training data, an agent is limited by its tools, skills, and verification.
An agent given Blender and a few general tools~\cite{yin2026vision} must still try the explanations of each region one after another, without knowing which one usually holds.
Concurrent work adds tools built for geometry~\cite{soong2026neoworld, li2026lego}, but leaves materials and lighting to values the agent writes itself (\Cref{tab:representation}).
Professional 3D artists build high-quality scenes with tools made for the task and with experience of which explanation usually holds, and they check their renders against reference photos.
Agents need the same, as interfaces built for coding agents have shown in software engineering~\cite{yang2024sweagent}.
Therefore, we build \textit{Artisan3D} (\Cref{fig:pipeline}), whose agents decide the workflow themselves and work with tools, skills, and verification.
Its tools act on a region the agent selects, and fitting tools suggest material and light values from the input images.
Its skills carry known workflows, such as telling a groove from paint by rendering the line under a raking light.
Its verification compares the renders with every input view and returns each view's difference image, per-view metrics, and a VLM's description of the differences.

We evaluate Artisan3D on five synthetic scenes and five real scenes captured with a phone.
The baselines are inverse rendering methods~\cite{lin2025iris, kocsis2026intrinsic}, LiteReality-Agent~\cite{huang2026literealityagent}, which runs agents inside a workflow with predefined stages, and the same agent with only Blender, which stands for a general-purpose agent.
Our renders at the test views are perceptually closer to the captured images than those of every baseline.
Among points that look alike in the images but differ in their cause, Artisan3D reproduces the cause most often.
Its scenes also respond more correctly to edits, judged against ground-truth edits, and the participants of a user study prefer its renders and its edits over those of every baseline.

Our contributions are summarized as follows.
\begin{itemize}
    \item We present Artisan3D, an agentic system that reconstructs an editable indoor scene from sparse views, adapting its workflow to each scene as it disambiguates geometry, materials, and lighting (\Cref{sec:method}, \Cref{fig:pipeline}, \Cref{tab:representation}).
    \item We design tools and skills for geometry, materials, and lighting, and verification that shows agents how the renders differ from input views (\Cref{sec:tools}, \Cref{sec:verification}).
    \item Artisan3D resolves more ambiguous cases than every baseline (\Cref{tab:regions}), responds more correctly to edits (\Cref{tab:edits}), and has the best perceptual quality in test views (\Cref{tab:rerender}). In ablations, the planning, skills, tools, and verification each contribute (\Cref{tab:ablation}) to the reconstruction quality.
    \item We build a taxonomy of ambiguous cases in four groups, namely patches, edges, bright spots, and materials, and show where an agent's decisions improve on a fixed prior or predefined workflow (\Cref{tab:regions}, \Cref{fig:regions}).
\end{itemize}
\begin{table}[t]
    \centering
    \scriptsize
    \setlength{\tabcolsep}{1.6pt}
    \newcommand{\yes}{{\color{ForestGreen}\cmark}}
    \newcommand{\no}{{\color{BrickRed}\xmark}}
    \newcommand{\pt}{{\color{BurntOrange}\ding{119}}}
    \newcommand{\lb}[1]{{\color{BurntOrange}#1}}
    \newcommand{\ty}[2]{\begin{tabular}[c]{@{}l@{}}#1\\#2\end{tabular}}
    \newcommand{\rt}[2]{\rotatebox{90}{\begin{tabular}[c]{@{}l@{}}#1\\#2\end{tabular}}}
    \resizebox{\linewidth}{!}{%
    \begin{tabular}{@{}l ccc ccccc@{}}
        \toprule
        & \multicolumn{3}{c}{output} & \multicolumn{5}{c}{physically based inference} \\
        \cmidrule(lr){2-4}\cmidrule(l){5-9}
        type & G & M & L & \multicolumn{1}{c|}{\rt{adaptive}{orchestration}} & \multicolumn{1}{c|}{\rt{ambiguity}{diagnosis}} & \multicolumn{1}{c|}{
    \begin{tabular}[b]{@{}ccc@{}}
        \rotatebox{90}{physical} &
        \rotatebox{90}{expertise} &
        \rotatebox{90}{skills}
    \end{tabular}
  } & \multicolumn{1}{c|}{\rt{M + L}{fitting}} & \multicolumn{1}{c}{
    \begin{tabular}[b]{@{}c@{}}
        verifier\\based\\intervention
    \end{tabular}
  } \\
        \midrule
        \ty{Optimization IR}{\cite{wu2023fipt, lin2025iris}} & \no & \pt & \pt & \no & \no & \no & \yes & \no \\
        \ty{Learning IR}{\cite{liang2025diffusionrenderer, wu2026mvinverse}} & \no & \pt & \no & \no & \no & \no & \no & \no \\
        \ty{Hybrid IR}{\cite{kocsis2026intrinsic}} & \no & \pt & \pt & \no & \no & \no & \yes & \no \\
        \midrule
        \ty{Stage-based workflow}{\cite{sun2026harmony, chen2026lumera, wang2026fysiverse, huang2026literealityagent, xie2026codimrecon, kim2026sceneconductor}} & \yes & \pt & \pt & \no & \pt & \lb{G} & \no & VLM, \lb{G, I} \\
        \ty{General-purpose}{agent~\cite{yin2026vision}} & \yes & \lb{code} & \lb{code} & \yes & \no & \no & \no & VLM \\
        \ty{Agent with}{geometry tools~\cite{li2026lego, soong2026neoworld}} & \yes & \lb{code} & \lb{code} & \yes & \no & \lb{G} & \no & VLM, G, \lb{I} \\
        \midrule
        Artisan3D (ours) & \yes & \yes & \yes & \yes & \yes & G, M, L & \yes & VLM, G, I \\
        \bottomrule
    \end{tabular}}
    \caption{\textbf{Comparison with prior work.}
    IR: inverse rendering.
    G, M, L: the output holds the geometry, the PBR UV materials, and the lighting of the scene (\yes), a part of them (\pt), or none (\no).
    \lb{code}: written by the agent as scene code.
    Adaptive orchestration: an agent chooses which stage runs next.
    Ambiguity diagnosis: a test of which of G, M, and L causes a difference.
    Physical expertise skills: written procedures that the agents read for reconstructing geometry G, M, or L.
    M + L fitting: materials and lighting are fitted against the input views.
    Verifier based intervention: what is compared with the input views to guide the agent, by a VLM or by G and image (I) metrics.}
    \vspace{-0.3cm}
    \label{tab:representation}
\end{table}

\section{Related Work}
\label{sec:related}

\paragraph{Inverse rendering}
Inverse rendering recovers the materials and lighting of a scene from its images, and some methods also recover its geometry.
Optimization-based methods fit materials and lighting to posed multi-view images with a physically based renderer~\cite{yao2022neilf, zhu2023i2sdf, li2023texir, wu2023fipt, lin2025iris}, and recent ones also recover the emitters~\cite{wu2023fipt, lin2025iris}.
Learning-based methods estimate materials, and some also lighting, in image space after training on large datasets~\cite{li2020inverse, zhu2022irisformer, kocsis2024intrinsic, zeng2024rgbx, liang2025diffusionrenderer, wu2026mvinverse}, and diffusion-based ones can sample several explanations of one image~\cite{kocsis2024intrinsic, zeng2024rgbx, liang2025diffusionrenderer}.
Hybrid methods fuse such samples from several views, keeping the ones that agree, and refine the materials with inverse path tracing~\cite{kocsis2026intrinsic}.
All three resolve the ambiguity between materials and lighting with a prior fixed in the method, in its regularization and modeling or in its training data, which also fixes the distribution that a diffusion model samples from.
Such a prior makes the same choice everywhere, while the right one differs between objects and between regions of one object.
In Artisan3D, an agent makes these choices for each region, and fitting tools suggest the values.

\paragraph{3D scene reconstruction with fixed workflows}
We call a system a workflow when its stages and their order are fixed in code, and agentic when an LLM agent chooses each next action from the results of its previous steps~\cite{yao2022react, shinn2023reflexion}.
Reconstruction workflows replace each object with a retrieved~\cite{dai2024automated, wu2025diorama,huang2026litereality} or generated asset~\cite{ardelean2025gen3dsr, zhou2024zero, yao2025cast, huang2025midi, chen2026sam3d} and refine the layout under physical constraints~\cite{yao2025cast, xia2026holoscene}.
Recent systems add VLM agents to such workflows~\cite{sun2026harmony, ma2026rest3d, chen2026lumera, qin2026lucida, lin2026grase, wang2026fysiverse}, some of which build and refine the scene in Blender~\cite{huang2026literealityagent, xie2026codimrecon, kim2026sceneconductor, he2026thinking}, each in a fixed order of stages.
Their materials are retrieved and recolored~\cite{huang2026litereality, huang2026literealityagent}, taken from generated assets~\cite{qin2026lucida, chen2026lumera}, or set by a VLM~\cite{sun2026harmony, he2026thinking}, and their lights are set by a VLM~\cite{huang2026literealityagent, sun2026harmony, he2026thinking} or predicted \cite{chen2026lumera}.
The workflow thus fixes which step separates material from lighting.
In Artisan3D, a planner decides from the renders and the metrics which stage resolves each ambiguity.

\paragraph{Agentic scene reconstruction}
A general coding agent given Blender can reconstruct a scene from one image by writing code, rendering it, and inspecting the result~\cite{yin2026vision}, yet VLM agents in Blender struggle with edits that are easy for humans~\cite{gu2025blendergym} and lack visual precision when comparing a render with its target~\cite{liu2026ir3d}.
Outside 3D, an agent-computer interface lets the same model solve more software-engineering tasks~\cite{yang2024sweagent}, and libraries of skills or workflows are reused on later tasks~\cite{wang2023voyager, wang2024awm}.
Concurrent work builds tools and skills for 3D agents, which initialize the scene geometry, fit objects to silhouettes and depth, guard against regressive edits, and estimate physical properties and articulation~\cite{soong2026neoworld, li2026lego, sceneagent2026}.
None of these tools fits a material or a light to the input images~\cite{yin2026vision, soong2026neoworld, li2026lego}.
Artisan3D adds tools and skills for materials and lighting, and verification with geometric and photometric metrics on every input view.

\section{Method}
\label{sec:method}

Given sparse multi-view LDR images of an indoor scene, Artisan3D reconstructs the scene as fully decomposed foreground and background meshes, spatially-varying PBR UV textures, indoor light sources (represented with UV emission), and outdoor illumination represented with an HDRI and a sun.
Different combinations of geometry, materials, and lighting can form the same images, so the sparse views alone do not determine which one is the scene.
Analysis-by-synthesis methods~\cite{yuille2006vision, kulkarni2015picture} reconstruct the scene whose render reproduces the input.
Whether they infer it by optimization or with a network, the workflow is pre-defined, so every case receives the same explanation.

We replace the fixed components of traditional analysis-by-synthesis methods with agentic counterparts, so that each part of our system carries the physical knowledge that a fixed method builds in (\Cref{fig:pipeline}).
Artisan3D has five stage agents. They reconstruct geometry (divided into three stages), material, and lighting (\Cref{sec:multiagent_structure}) separately.
Instead of having physical expertise injected in a predefined workflow, the regularizer, or the model architecture, we have case skills (\Cref{sec:case_skills}), which are text files that document how human experts identify, solve, and verify each case and the solution.
Tools are code designed to perform the physical operations listed in the skills (\Cref{sec:tools}).
To close the analysis-by-synthesis loop, a planner that sits on top of the five stage agents orchestrates between them (\Cref{sec:multiagent_structure}) based on the feedback of the verification module, which measures the stage outputs independently of the agents (\Cref{sec:verification}).
Before the agents start, we run VGGT-$\Omega$~\cite{wang2026vggtomega} for per-view depth maps and cameras, MoGe-2~\cite{wang2026moge} for the metric scale, and MVInverse~\cite{wu2026mvinverse} for per-view albedo, roughness, and metallic maps, which give the agents an initial estimate of the materials.
We call each object and background part a \textit{unit}.
Implementation details are in the supplementary material.

\subsection{Adaptive Multi-Agent Planning}
\label{sec:multiagent_structure}

We divide the reconstruction into five stages.
\textit{Object-3D} decides which things are objects and uses tools like SAM 3D~\cite{chen2026sam3d} or works directly in Blender~\cite{blender} to build the object meshes in canonical space.
\textit{Background} builds the background mesh in Blender as closed parts with thickness (e.g. walls, floor, ceiling).
\textit{Transformation} estimates the canonical-to-world transformation of every object by matching the mesh to the views or the depth points, and resolving interpenetration and support.
\textit{Texture} reconstructs the UV albedo, roughness, metallic, transparency, and normal maps for each unit.
We provide tools like image-to-UV warping, filling, and fitting so that the agent can work on erroneous regions of the units.
\textit{Lighting} builds the sun, UV emission maps for indoor light sources, and an HDRI environment map that represents sky and the surroundings.
Each stage agent has its own tools (\Cref{sec:tools}) and stage skills, which document the stage's tools and outputs, and give example workflows.

\begin{figure*}[t]
    \centering
    \includegraphics[width=\textwidth]{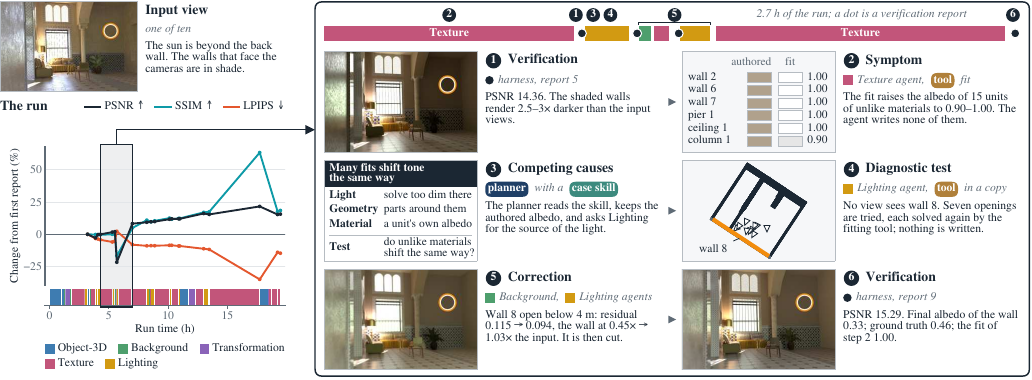}
    \caption{
    \textbf{One ambiguity resolved in a run.}
    \textit{Left}: PSNR, SSIM, and LPIPS on the input views at every verification report of one run, as the change from the first report.
    The bar below shows what stage is running during the time span.
    \textit{Right}: the marked slot, with its stage agents and reports on top.
    (1) Verification reports that the shaded walls render too dark, which a brighter albedo or more light can both explain.
    (2) The fitting tool can only change the albedo, and it brightens plaster, stone, and fabric alike.
    (3) The case skill distinguishes the causes by what the surfaces share: an albedo belongs to one material, while light is shared by neighboring surfaces, so the cause is the light or the geometry that blocks it.
    (4) The Lighting agent keeps the albedo and tests openings in a copy of the scene, each solved again by the fitting tool.
    (5) Opening the wall behind the cameras, which no view sees, removes the difference, so the Background agent creates the opening.
    (6) The next verification report shows a higher PSNR. The circle marks the same wall in every picture.}
    \label{fig:workflow}
    \end{figure*}

On top of these agents, the \textit{planner} orchestrates between these stages based on the feedback of the verification (\Cref{sec:verification}).
To solve an error or an ambiguity, the planner dispatches the stage that should work on it with an instruction, reviews the verification report when the stage returns, and dispatches another stage.
This allows the planner to try several combinations that jointly explain one region and to select the most likely one.
In~\Cref{fig:workflow}, the planner returns to the background stage after texture and lighting have run.

\subsection{Case Skills}
\label{sec:case_skills}

3D artists reconstruct a scene by observing which region of the render still differs from the reference.
They have candidate explanations in mind for the difference, know how to test which one holds, and refine the scene once it is settled.
A \textit{case skill} is a text file that records this procedure for one case.
Unlike a stage skill, which gives the general procedure for building a unit, a case skill identifies the physical explanations that are consistent with an observation and specifies the operations whose outcomes distinguish them.

We obtain the case skills by manually tracing the reconstruction process of one scene outside our evaluation, which gives 26 case skills.
Each case skill has four fields, categorized into diagnosis, fix, and verification.
The \textit{symptom} states what the input views or the renders show when the case occurs, so that an agent can recognize it.
The \textit{readings} list the competing physical explanations of the symptom, each a different combination of geometry, materials, and lighting, with the evidence that points to it.
The \textit{operations} give the diagnostic test, whose result differs between the explanations, and then the fix for each explanation with the stage that makes it.
The \textit{check} is the measurement that shows whether the fix worked.
A skill also states when it does not apply and names the skills of the neighboring cases.
\Cref{fig:workflow} shows one case skill in use, from its symptom to its check.
A case that is not covered by existing skills is left to the agent's own reasoning.
The skill library could be extended by adding new text files.

\subsection{Tools}
\label{sec:tools}

After choosing an explanation, the agent must still to apply the corresponding physical operation to the scene.
If the change to one of geometry, material, and lighting is inaccurate, the others will absorb the error.
Therefore, we design \textit{tools}, which are code provided to the agents so that they can perform the required physical operations precisely.

Besides the modeling and rendering operations of Blender~\cite{blender}, reached through BlenderMCP~\cite{ahuja2025blendermcp}, we provide four kinds of tools.
\textit{Region tools} carry a region selected in an input view onto a unit's UV texture or emission maps through the surface that the view sees, so that an edit covers exactly the texels of that region.
\textit{Fitting tools} suggest the value of a material or a light by optimizing it against the input views with the rest of the scene fixed (steps 2 and 4 of \Cref{fig:workflow}).
Material values are fitted through differentiable rendering~\cite{Mitsuba3}, light intensities as the weights of basis images~\cite{dorsey1995interactive}, each rendered with one light at unit intensity, and the environment map by sampling a diffusion prior guided by the rendering loss~\cite{lyu2023dpi}.
\textit{Measuring tools} compute quantities that follow from the geometry of the scene, such as the sun's direction from a sunlit patch and the opening the light shines through.
\textit{Generation tools} produce a first version of a unit, such as an object mesh from SAM 3D~\cite{chen2026sam3d} or an object texture from TRELLIS.2~\cite{xiang2026native}.

With these tools, a case skill states its tests as operations, such as removing a lighting effect on exactly its footprint, or fitting each competing explanation with the rest fixed and comparing the errors (steps 4 and 5 of \Cref{fig:workflow}).
Part of the tools are example scripts that an agent copies and changes.

\subsection{Verification}
\label{sec:verification}

An analysis-by-synthesis loop needs a comparison between the reconstruction and the input, which tells the agents where the scene is still wrong.
An agent that judges its own result, however, tends to accept it~\cite{advani2026confident, pfaff2026scenesmith}.
We therefore build the verification module that runs as code outside the agents.
Each time a stage returns, the module measures the scene on every input view and gives the planner the measured metrics of each view, their mean, and an error map per view, so that the planner can locate an error in a view and in a region.

The verification module measures geometry and appearance separately.
Depth and normals depend on geometry alone, so once the three geometry stages are complete, it compares the depth and normals of the scene with the estimated depth and normal maps.
Once Texture and Lighting are complete as well, it renders each view and measures PSNR, SSIM, and LPIPS against the input image (steps 1 and 6 of \Cref{fig:workflow}).
To provide semantic understanding of the difference, a judge, which is a separate VLM with no context of the run, sees each input view beside its render and describes the regions that differ.
The geometry and appearance measurements can disagree, for example in a region with a high depth error whose render matches the input image.
The estimated depth and normals can themselves be wrong, since their estimator faces the same ambiguity between geometry and appearance.
Their errors therefore do not block the planner, which can end the run once every stage has completed every unit and the image metrics reach fixed thresholds.
These thresholds bound the remaining image error and do not decide between explanations, which is left to the agents' own reasoning.

\section{Experiments}
\label{sec:experiments}

\vspace{-0.2cm}
\paragraph{Data}
We compare our method with the baselines on five synthetic scenes and five real captures.
For synthetic scenes, we select three from Hypersim~\cite{roberts2021hypersim} and two from Bitterli~\cite{bitterli2016resources}, each with 10 training views that cover the most regions in the scene.
The real scenes are captured with different smartphones, and we correct the exposure and white balance of each view with a bilateral grid following BilaRF~\cite{wang2024bilateral}.

\vspace{-0.1cm}
\paragraph{VLM and basic harness}
All agentic methods use Claude Opus 5.5~\cite{anthropic2026opus55} at high effort and are built on Claude Code~\cite{anthropic2025claudecode}.
Our judge uses Claude Sonnet 5.5~\cite{anthropic2026sonnet55} at low effort.
All methods take the same input: RGB images with camera poses and depth from VGGT-$\Omega$~\cite{wang2026vggtomega}, scaled by MoGe-2~\cite{wang2026moge}.

\vspace{-0.1cm}
\paragraph{Baselines}
IRIS~\cite{lin2025iris} and IIF~\cite{kocsis2026intrinsic} are inverse rendering methods that estimate materials and lighting on a given mesh.
We give them the mesh that Artisan3D reconstructs.
IRIS does not estimate an environment map, so we add a panel behind each window that IRIS can turn into an emitter.
LiteReality-Agent~\cite{huang2026literealityagent} (LR-Agent) runs agents inside a stage-based workflow.
Claude + BlenderMCP (BMCP) gives the same VLM only Blender through BlenderMCP~\cite{ahuja2025blendermcp}, without our tools, skills, or verification.
The supplementary material gives the setup of each baseline, the details of every measure and edit, and further results.

\subsection{Results}

\begin{figure}[t]
    \centering
    \includegraphics[width=\columnwidth]{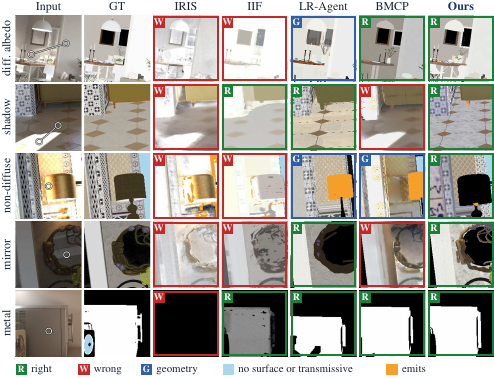}
    \caption{\textbf{Visualization of the ambiguous cases.} Five of the cases of Table~\ref{tab:regions}, one per row, with each method's result. Circles mark the measured points, and a line joins two points whose albedos are compared. Panels show the diffuse albedo, which is black on a mirror. The last row shows metallic.}
    \vspace{-0.2cm}
    \label{fig:regions}
    \end{figure}

\begin{table}[t]
\centering
\scriptsize
\setlength{\tabcolsep}{2.2pt}
\newcommand{\hd}[1]{\begin{tabular}[b]{@{}c@{}}#1\end{tabular}}
\begin{tabular}{@{}l ccccc @{\hspace{4pt}}|cccccc@{}}
\toprule
& \multicolumn{5}{c}{method} & \multicolumn{6}{|c}{case skills} \\
\cmidrule(lr){2-6}\cmidrule(l){7-12}
& \hd{IRIS} & \hd{IIF} & \hd{LR-Agent} & \hd{BMCP} & \hd{Ours} & \rotatebox{90}{shading} & \rotatebox{90}{neighbour} & \rotatebox{90}{emitter} & \rotatebox{90}{windows} & \rotatebox{90}{mirrors} & \rotatebox{90}{fits} \\
\midrule
diff.\ albedo & 57 & 72 & 73 & 87 & \textbf{95} & \multirow{2}{*}{3} &  &  &  &  & \multirow{2}{*}{3} \\
same albedo & 59 & 89 & \textbf{92} & 72 & 90 &  &  &  &  &  &  \\
\midrule
shadow & 39 & 88 & 84 & 66 & \textbf{93} & \multirow{2}{*}{1} & \multirow{2}{*}{3} &  &  &  &  \\
paint & 80 & 49 & \textbf{99} & 98 & 96 &  &  &  &  &  &  \\
\midrule
non-diffuse & 33 & 35 & \textbf{49} & 37 & 46 & \multirow{2}{*}{2} &  & \multirow{2}{*}{2} &  &  &  \\
lit & 6 & 63 & 65 & 51 & \textbf{74} &  &  &  &  &  &  \\
window & n/a & 77 & 41 & 15 & \textbf{89} &  &  &  & 16 &  &  \\
\midrule
metal & 1 & 2 & 74 & 67 & \textbf{76} &  &  &  &  & 3 &  \\
mirror & 0 & 0 & \textbf{97} & 3 & 91 &  &  &  &  & 3 &  \\
glass & n/a & n/a & 0 & 0 & \textbf{49} &  &  &  &  & 3 &  \\
\midrule
all & 44 & 65 & 59 & 47 & \textbf{80} &  &  &  &  &  &  \\
\midrule
matched & 50 & 36 & 22 & 33 & \textbf{54} &  &  &  &  &  &  \\
\bottomrule
\end{tabular}
\caption{\textbf{Accuracy of solving ambiguity.} Among the cases in which a method's render matches the input image at the case, the percentage whose material and lighting are those of the ground truth. Matched: the percentage of all cases in which the method's render matches. Non-diffuse covers highlights and visible light sources, which the Hypersim labels cannot distinguish. n/a: IRIS has no environment light, and neither IRIS nor IIF has transmission. The last six columns count how often Artisan3D uses a case skill written for the case on these scenes; a use is a stage whose instructions include the skill or whose agent reads it.}
\vspace{-0.2cm}
\label{tab:regions}
\end{table}

\begin{table*}[t]
    \centering
    \scriptsize
    \setlength{\tabcolsep}{1.5pt}
    \resizebox{\textwidth}{!}{%
    \begin{tabular}{l ccc ccccccccccc cc ccc c}
    \toprule
    & \multicolumn{3}{c}{geometry (test views)} & \multicolumn{11}{c}{materials} & \multicolumn{6}{c}{lighting} \\
    \cmidrule(lr){2-4}\cmidrule(lr){5-15}\cmidrule(lr){16-21}
    & & & & \multicolumn{2}{c}{albedo} & \multicolumn{2}{c}{albedo (s.i.)} & \multicolumn{2}{c}{roughness} & \multicolumn{2}{c}{metallic} & \multicolumn{2}{c}{transmission} & & \multicolumn{2}{c}{light sources} & \multicolumn{3}{c}{HDRI} & \\
    \cmidrule(lr){5-6}\cmidrule(lr){7-8}\cmidrule(lr){9-10}\cmidrule(lr){11-12}\cmidrule(lr){13-14}\cmidrule(lr){16-17}\cmidrule(lr){18-20}
    method & AbsRel$\downarrow$ & $\delta_1\uparrow$ & Normal$\downarrow$ & S$\downarrow$ & U$\downarrow$ & S$\downarrow$ & U$\downarrow$ & S$\downarrow$ & U$\downarrow$ & S$\downarrow$ & U$\downarrow$ & S$\downarrow$ & U$\downarrow$ & Cov.$\uparrow$ & Prec.$\uparrow$ & Rec.$\uparrow$ & irr.$\downarrow$ & map$\downarrow$ & sun$\downarrow$ & Shad.$\downarrow$ \\
    \midrule
    IRIS~\cite{lin2025iris} & \textemdash & \textemdash & \textemdash & 0.179 & 0.219 & 0.173 & 0.224 & 0.264 & 0.299 & 0.016 & 0.012 & n/a & n/a & \textemdash & 1/42 & 1/3 & 1.487 & 0.624 & n/a & 0.627 \\
    IIF~\cite{kocsis2026intrinsic} & \textemdash & \textemdash & \textemdash & 0.181 & 0.250 & 0.132 & 0.179 & 0.230 & 0.253 & 0.071 & 0.102 & n/a & n/a & \textemdash & 0/8 & 0/3 & 1.510 & 0.719 & n/a & 0.534 \\
    LiteReality-Agent~\cite{huang2026literealityagent} & 0.059 & 0.945 & 14.9 & 0.244 & 0.288 & 0.176 & 0.264 & 0.201 & 0.223 & 0.012 & 0.010 & 0.048 & 0.011 & 39\% & \textbf{1/2} & \textbf{3/3} & \textbf{0.820} & 0.924 & 1.9 & 0.638 \\
    Claude + BlenderMCP & 0.045 & 0.959 & 14.5 & 0.197 & 0.197 & 0.184 & 0.185 & 0.188 & 0.203 & 0.007 & 0.005 & 0.018 & 0.006 & 65\% & 1/5 & \textbf{3/3} & 1.995 & 1.146 & 1.4 & 0.557 \\
    \midrule
    Artisan3D (ours) & \textbf{0.032} & \textbf{0.977} & \textbf{12.2} & \textbf{0.120} & \textbf{0.141} & \textbf{0.081} & \textbf{0.109} & \textbf{0.164} & \textbf{0.197} & \textbf{0.003} & \textbf{0.002} & \textbf{0.016} & \textbf{0.005} & \textbf{69\%} & \textbf{1/2} & \textbf{3/3} & 1.544 & \textbf{0.600} & \textbf{0.5} & \textbf{0.383} \\
    \bottomrule
    \end{tabular}}
    \caption{\textbf{Comparison with the ground truth of the synthetic scenes.} Geometry and shading (Shad.) are measured on all five scenes. Materials and the other lighting columns are measured on the two Bitterli scenes, which come with their scene assets. S and U: surfaces that the input views see and that no input view sees. s.i.: scale-invariant. Cov.: percentage of the ground-truth surface that the output covers. Light sources: precision and recall of the reconstructed indoor light sources. HDRI: errors of the irradiance that the environment map gives a diffuse surface (irr.), of the map itself (map), and of the sun direction (sun, degrees). n/a: the output has no such property.}
    \label{tab:scene_gt}
    \end{table*}

\vspace{-0.2cm}
\paragraph{Disambiguation}
To evaluate the disambiguation, we select points at the test views of the synthetic scenes that appear the same in the input image but differ in their cause in the ground truth, and test whether each method reproduces the cause (\Cref{tab:regions}, \Cref{fig:regions}).
An ambiguity exists for a method only where its render matches the input image at the case, so we report, among these cases, the share whose material and lighting are those of the ground truth.
Artisan3D achieves the highest share over all cases, and is the best or competitive in every row.
IRIS keeps most shading in its albedo and IIF removes about half of the paint edges from it, while the renders of the two agentic baselines match the input in at most a third of the cases.
Only Artisan3D makes glass transmissive.
Over the whole scene (\Cref{tab:scene_gt}), Artisan3D has the lowest error against the ground truth in geometry, in every material map, and in the environment map, the sun direction, and the shading, and its materials generalize better to the regions that no input view sees.
Its irradiance error is not the lowest, since the sky and sun patches are saturated in the input views, which leaves the intensity of the outdoor light ambiguous.
We attribute these results to Artisan3D having both the flexibility to test competing explanations and the physical guidance to choose among them.
sun patches
\begin{figure*}[t]
    \centering
    \includegraphics[width=\textwidth]{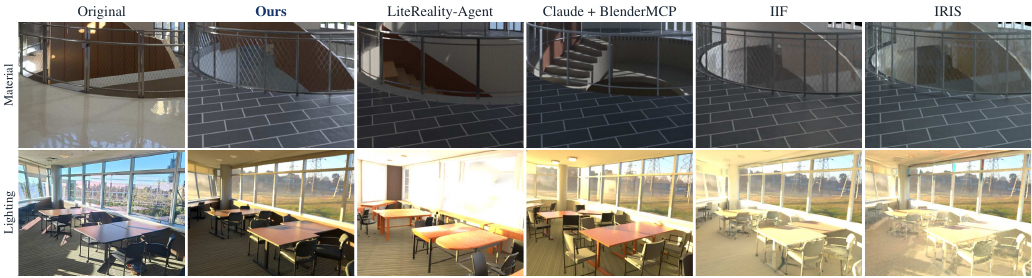}
    \caption{\textbf{Visualization of real scene edits}. Top: the floor becomes dark grey stone tiles. Bottom: the room at sunrise.}
    \vspace{-0.2cm}
    \label{fig:edits}
    \end{figure*}

\begin{table}[t]
\centering
\scriptsize
\setlength{\tabcolsep}{1.6pt}
\resizebox{\linewidth}{!}{%
\begin{tabular}{@{}l cc cc cc@{}}
\toprule
& \multicolumn{2}{c}{materials} & \multicolumn{2}{c}{lighting} & \multicolumn{2}{c}{object} \\
\cmidrule(lr){2-3}\cmidrule(lr){4-5}\cmidrule(lr){6-7}
method & DreamSim$\downarrow$ & PSNR$\uparrow$ & DreamSim$\downarrow$ & PSNR$\uparrow$ & DreamSim$\downarrow$ & PSNR$\uparrow$ \\
\midrule
IRIS~\cite{lin2025iris} & 0.210 & 14.37 & 0.241 & 15.11 & 0.219 & 14.48 \\
IIF~\cite{kocsis2026intrinsic} & 0.230 & 13.81 & 0.258 & 13.75 & 0.236 & 14.00 \\
LiteReality-Agent~\cite{huang2026literealityagent} & 0.165 & 13.18 & 0.228 & 13.98 & 0.164 & 12.82 \\
Claude + BlenderMCP & 0.141 & 15.67 & 0.184 & 17.04 & 0.135 & 15.90 \\
\midrule
Artisan3D (ours) & \textbf{0.100} & \textbf{17.79} & \textbf{0.126} & \textbf{20.36} & \textbf{0.098} & \textbf{17.92} \\
\bottomrule
\end{tabular}}
\caption{\textbf{Edits against the ground truth.} On the two Bitterli scenes (665 edits), we compare the method's render after each edit with the ground-truth scene's render after the same edit.}
\vspace{-0.3cm}
\label{tab:edits}
\end{table}

\paragraph{Editing}
We apply the same material, lighting, and object edits to the output of every method and to the ground-truth scenes, and compare each method's render after an edit with that of the ground truth (\Cref{tab:edits}).
IRIS and IIF are edited from their materials, emitters, and outdoor light, since their cached light field cannot follow an edit.
Artisan3D is the closest to the ground truth for every kind of edit, in both metrics.
A good disambiguation leads to better edits, since an edit changes one of geometry, materials, and lighting, and its result is correct only where the reconstruction decomposes them properly.
Our lead is largest for lighting edits, where shading left in an albedo stays in place under the new light.
\Cref{fig:edits} shows edits of real scenes.

\begin{figure*}[t]
    \centering
    \includegraphics[width=\textwidth]{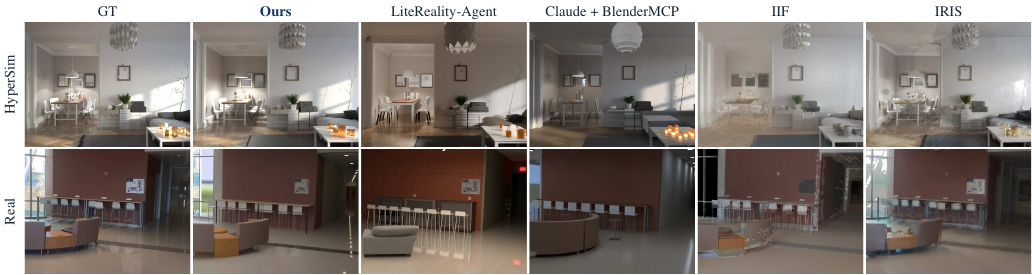}
    \caption{\textbf{Visualization of re-rendering.} A synthetic scene (top) from Hypersim~\cite{roberts2021hypersim} and a real scene (bottom), rendered at a test view.}
    \vspace{-0.5cm}
    \label{fig:recon}
    \end{figure*}

\begin{table}[t]
    \centering
    \scriptsize
    \setlength{\tabcolsep}{1.6pt}
    \resizebox{\linewidth}{!}{%
    \begin{tabular}{@{}l ccccc@{}}
    \toprule
    method & PSNR$\uparrow$ & SSIM$\uparrow$ & LPIPS$\downarrow$ & DISTS$\downarrow$ & DreamSim$\downarrow$ \\
    \midrule
    IRIS$^*$~\cite{lin2025iris} & \textbf{17.55} & \textbf{0.651} & 0.410 & 0.211 & 0.187 \\
    IIF~\cite{kocsis2026intrinsic} & 14.87 & 0.631 & 0.459 & 0.244 & 0.234 \\
    LiteReality-Agent~\cite{huang2026literealityagent} & 13.24 & 0.555 & 0.487 & 0.206 & 0.209 \\
    Claude + BlenderMCP & 14.09 & 0.592 & 0.474 & 0.213 & 0.193 \\
    \midrule
    Artisan3D (ours) & 16.78 & 0.627 & \textbf{0.365} & \textbf{0.167} & \textbf{0.136} \\
    \bottomrule
    \end{tabular}}
    \caption{\textbf{Re-rendering losses at the test views of all ten scenes}. $^*$IRIS diverges on one real scene, so its numbers are the mean over the other nine.}
    \vspace{-0.5cm}
    \label{tab:rerender}
    \end{table}

\paragraph{Re-rendering}
\Cref{tab:rerender} and \Cref{fig:recon} compare the renders with the captured images at the test views, averaged over all ten scenes.
Artisan3D is better than both agentic baselines in every metric, and the best of all methods in the perceptual metrics LPIPS~\cite{zhang2018unreasonable}, DISTS~\cite{ding2020image}, and DreamSim~\cite{fu2023dreamsim}.
IRIS has the highest PSNR and SSIM, since its optimization minimizes a per-pixel loss against the training views, but at a lower perceptual quality and with more shading left in its albedo (\Cref{tab:regions}).

\begin{table}[t]
    \centering
    \scriptsize
    \setlength{\tabcolsep}{1.2pt}
    \resizebox{\linewidth}{!}{%
    \begin{tabular}{@{}l cc ccc@{}}
    \toprule
    & \multicolumn{2}{c}{test views} & \multicolumn{3}{c}{ground truth} \\
    \cmidrule(lr){2-3}\cmidrule(l){4-6}
    variant & PSNR$\uparrow$ & DreamSim$\downarrow$ & AbsRel$\downarrow$ & albedo$\downarrow$ & Shad.$\downarrow$ \\
    \midrule
    Artisan3D (full) & \textbf{16.78} & \textbf{0.131} & \textbf{0.039} & \textbf{0.193} & \textbf{0.489} \\
    \midrule
    $-$ adaptive planning & 13.55 & 0.222 & 0.081 & 0.224 & 1.477 \\
    $-$ skills            & 15.89 & 0.148 & 0.039$^\ast$ & 0.251 & 0.594 \\
    $-$ tools             & 16.09 & 0.151 & 0.039$^\ast$ & 0.244 & 0.542 \\
    $-$ verification      & 15.70 & 0.150 & 0.039$^\ast$ & 0.198 & 0.538 \\
    \bottomrule
    \end{tabular}}
    \caption{\textbf{Ablation.} Each row removes one component. Test views: four scenes, two synthetic and two real. Ground truth, on the two synthetic scenes: depth AbsRel, the RMSE of the albedo at the test views, and Shad. as in \Cref{tab:scene_gt}. $^\ast$: the variant runs on the geometry of the full run.}
    \vspace{-0.5cm}
    \label{tab:ablation}
    \end{table}

\begin{figure}[t]
    \centering
    \includegraphics[width=\linewidth]{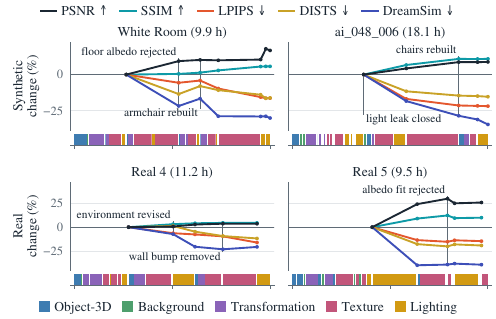}
    \caption{\textbf{Verification feedback over the runs.} Each panel is one run, with time from left to right. The lines show the change of PSNR, SSIM, LPIPS, DISTS, and DreamSim on the input views since the first verification report, in percent, and the strip below shows which stage agent is running at each time. A label states what the planner decided after the marked report.}
    \label{fig:progress}
    \end{figure}

\begin{table}[t]
    \centering
    \scriptsize
    \setlength{\tabcolsep}{2.2pt}
    \resizebox{\linewidth}{!}{%
    \begin{tabular}{@{}l cccc ccc@{}}
    \toprule
    & \multicolumn{4}{c}{re-rendering} & \multicolumn{3}{c}{edits} \\
    \cmidrule(lr){2-5}\cmidrule(l){6-8}
    method & overall & geom. & light. & mat. & mat. & light. & object \\
    \midrule
    IRIS~\cite{lin2025iris} & 14.7 & 23.2 & 15.7 & 15.0 & 3.7 & 11.1 & 3.0 \\
    IIF~\cite{kocsis2026intrinsic} & 1.2 & 3.5 & 2.1 & 2.6 & 3.3 & 2.0 & 4.0 \\
    LiteReality-Agent~\cite{huang2026literealityagent} & 3.2 & 5.3 & 2.6 & 3.2 & 20.0 & 9.3 & 14.7 \\
    Claude + BlenderMCP & 7.1 & 3.8 & 8.8 & 7.1 & 9.3 & 13.3 & 14.7 \\
    \midrule
    Artisan3D (ours) & \textbf{75.3} & \textbf{66.5} & \textbf{72.4} & \textbf{73.5} & \textbf{64.0} & \textbf{65.3} & \textbf{64.0} \\
    \bottomrule
    \end{tabular}}
    \caption{\textbf{User study on all ten scenes.} Each cell is the share (\%) of answers that choose a method's render among those of all methods. Re-rendering (17 participants, 20 views): the render closest to the photo overall, and in geometry, lighting, and materials. Edits (15 participants, 30 edits): the render that shows the edit most correctly.}
    \vspace{-0.3cm}
    \label{tab:study}
\end{table}

\paragraph{Ablation}
\Cref{tab:ablation} removes one component of Artisan3D at a time on two synthetic and two real scenes.
Every variant is worse than the full system at the test views.
Without the case skills and the workflows of the stage skills, the albedo error is the highest of all variants, since the knowledge of how to separate shading from an albedo is in the skills.
Without the tools, the agents write the material and light values themselves, which raises both the albedo and the shading error.
Without adaptive planning, the five stages run in a predefined order, and this variant has the worst reconstruction, since the system can no longer try the stage that most likely resolves each case.
In the full runs (\Cref{fig:progress}), the order of the stages differs for every scene, and after the first photometric report about half of the dispatched stages are geometry stages, as the planner keeps revising the geometry once the materials and the lighting are built.

\paragraph{User study}
We run two user studies on all ten scenes, in which each question shows a photo of the scene and the renders of all methods, in a random order and without the method names (\Cref{tab:study}).
In the first, participants choose the render closest to the photo, overall and in geometry, lighting, and materials.
In the second, the photo shows the original scene, and they choose the render that shows the edit most correctly.
Artisan3D receives the most votes in every column of both studies.
We attribute this preference to the disambiguation.
Because the agents assign each observation to its cause case by case, the scene matches the photo in geometry, lighting, and materials separately, and still looks correct once an edit changes one of them.

\paragraph{Time and cost}
A run of Artisan3D takes between about 6 and 24 hours, in which the planner and the stage agents read a median of about 220 million input tokens, about 95\% of them cached context that every turn reads again, and generate about 2 million output tokens.
The cost should be read against the complexity of the scenes and the representation.
A scene has up to 130 objects and 18 light sources, and each object and room part is a separate mesh with its own PBR UV maps, hundreds of maps per scene.
Agentic methods are expected to cost more at inference time than a single optimization or a feed-forward network, since the agents render, measure, and revise the scene many times.
In return, they train no model of their own,
but rely on general-purpose pretrained foundation models for their generators, tools, and verification.
The supplementary reports time and tokens for each run.

\section{Conclusion and Limitation}
\label{sec:conclusion}

We presented Artisan3D, an agentic system that reconstructs an indoor scene from sparse views into geometry, materials, and lighting that can be edited one at a time.
Its agents test the competing explanations of each observation, and the resulting scenes have better perceptual quality and stay closer to the ground truth when they are edited.
The ablation shows that this does not come from the VLM alone, but from the planning, skills, tools, and verification around it.

\paragraph{Limitation}
Artisan3D's skills and tools are created by humans.
We trace runs on scenes outside the evaluation and write the skills and tools that help the agents resolve the errors.
Our ablations show that both skills and tools matter, while this manual effort could be reduced in future work with a self-evolving module that learns from its own runs.

\section*{Acknowledgement}
\label{sec:acknowledgement}
This work was supported in part by NSF grant IIS 2402583, gifts from Qualcomm and Adobe, the Ronald L. Graham Chair, and the UC San Diego Center for Visual Computing.
{
    \small
    \bibliographystyle{ieeenat_fullname}
    \bibliography{main}
}

\clearpage
\maketitlesupplementary
\addtocontents{toc}{\protect\setcounter{tocdepth}{2}}
\tableofcontents

\section{Implementation Details}
\label{sec:implementation_detail}

We implement Artisan3D on Claude Code~\cite{anthropic2025claudecode}, and this section describes how each component of \Cref{sec:method} is built on it.
\Cref{sec:impl_scene} describes how the scene is stored and edited.
\Cref{sec:impl_agents} describes the planner and the five stage agents.
\Cref{sec:impl_preprocess} describes the preprocessing that runs before the agents start, which estimates the cameras, the depth maps, and the per-view material maps.
\Cref{sec:impl_skills} describes the stage skills and the case skills.
\Cref{sec:impl_tools} lists the tools of each stage.
\Cref{sec:impl_verification} describes the verification module: the completeness check of each stage, the verification report, the judge, and the stop criterion.
\Cref{sec:impl_files} describes which files a run can read and write.

\subsection{Scene Representation}
\label{sec:impl_scene}

The scene is stored as files in the directory of the run.
\Cref{tab:supp_scene_files} lists them with the stage that writes each.
Every file belongs to one stage, except the record of the objects, in which Object-3D writes the mesh and the initial pose of an object and Transformation writes its canonical-to-world transformation.
An agent loads these files into a headless Blender~\cite{blender}, in which it runs Python code through BlenderMCP~\cite{ahuja2025blendermcp}.
It records each result with a tool that checks what it writes, for example that a mesh is closed.
Every agent and the verification module read the same files, so a later stage sees the change of an earlier one without the planner passing it on.
The pose of an object and the maps of a unit are stored with the mesh on which they were made.
When a stage changes this mesh, the pose and the maps count as incomplete until Transformation and Texture build them again.

\begin{table*}[t]
\centering
\footnotesize
\setlength{\tabcolsep}{4pt}
\resizebox{\textwidth}{!}{%
\begin{tabular}{@{}l l p{0.45\textwidth}@{}}
\toprule
Stage & File & Content \\
\midrule
Input & \texttt{frame.<n>.png} & LDR input views \\
\midrule
Initialization & \texttt{input.json} & list of the input views with their estimated camera intrinsics and extrinsics \\
& \texttt{frame.<n>.<depth/normal>.npy} & estimated depth and normal map of each input view \\
& \texttt{frame.<n>.<albedo/metallic/roughness>}.png & estimated albedo, roughness, and metallic maps of each input view \\
\midrule
Object-3D & \texttt{object\_3d/instances.json} & records of object meshes, masks in the input views, and initial poses \\
& \texttt{object\_3d/meshes/<object>.obj} & object meshes in canonical space \\
\midrule
Background & \texttt{background/room.obj} & background mesh \\
& \texttt{background/parts.json} & faces of each part, such as a wall, the floor, or the ceiling \\
& \texttt{background/openings.json} & outline of each opening, such as a window or a door \\
\midrule
Transformation & \texttt{object\_3d/instances.json} & canonical-to-world transformation in the row of each object \\
& \texttt{transformation/scene\_graph.json} & what each object rests on, hangs from, or stands against \\
\midrule
Texture & \texttt{texture/<unit>/*.png} & UV albedo, roughness, metallic, and normal maps of a unit, and the transparency map of an object \\
& \texttt{texture/<unit>/textured.glb}, \texttt{prepared.npz} & mesh of an object or of a part with the UV layout of its maps \\
& \texttt{texture/<unit>/built\_on.json} & the mesh on which the maps were made \\
\midrule
Lighting & \texttt{lighting/lighting.json} & the sun (direction, angular diameter, irradiance), the rotation and scale of the environment map, and the emission color and scale of each light source \\
& \texttt{lighting/env.exr} & HDRI environment map \\
& \texttt{lighting/<unit>/emission.png} & UV emission map of a light source \\
\bottomrule
\end{tabular}}
\caption{\textbf{Files of the scene.} Each file is listed with the stage whose tools write it. A \texttt{<unit>} is an object or a background part, and \texttt{<n>} is the index of an input view.}
\label{tab:supp_scene_files}
\end{table*}

\subsection{Planner and Stage Agents}
\label{sec:impl_agents}

The planner is the main session of Claude Code.
A stage agent is a subagent.
When the planner dispatches a stage, Claude Code starts a new session with an empty context, which receives the system prompt of the stage, its stage skill, and the planner's instruction.
When the stage agent ends, its last message returns to the planner as the stage report.
The planner dispatches one stage agent at a time, and a stage agent cannot start other agents.
A stage agent keeps no memory between two dispatches, so what it knows about the scene comes from the instruction and from the scene itself.
A run is not interactive: a tool call that would ask a person for permission is refused.
\Cref{fig:supp_prompt_planner} shows the system prompt of the planner, and \Cref{fig:supp_prompt_object3d,fig:supp_prompt_background,fig:supp_prompt_transformation,fig:supp_prompt_texture,fig:supp_prompt_lighting} show those of the five stage agents.

\begin{figure*}[tp]
{\centering\scriptsize\ttfamily
\begin{minipage}{105\fontcharwd\font`m}
\begin{verbatim}
You run the reconstruction of ONE real room from its posed photographs, depth and camera poses.
You decide what the caller's request means, send the work to the stages that make the room, and
judge the result against the photographs. You make nothing yourself.

WHAT THE REQUEST MEANS. The caller gives the goal in words. Decide first what a person checking
the result would look for -- "photorealistic" is the room a viewer recognises, materials that read
as what they are, light from where the photographs say -- and carry that meaning into every
dispatch.

THE STAGES (the Agent tool, `artisan3d:<stage>`; one in flight at a time):
  - object-3d       every object, each its own mesh. Starts from the photographs alone.
  - background      the room: walls, floor, ceiling, and the openings cut in them. Needs the
                    `recessed_in` objects (windows, doors) from object-3d, which the room is cut to fit.
  - transformation  every object's pose in the room. Needs the meshes and the room.
  - texture         every object's and room part's material. Needs the meshes.
  - lighting        the environment, the sun and every light source. Needs placed, textured
                    geometry: before it exists, any light explains the photographs.
A dispatch whose inputs are not on disk is refused, naming the stage that makes them. Re-running a
stage stales what was built on its old output: treat a stale downstream result as not done.

EACH TURN. Look before you dispatch. When a stage returns, the harness measures the scene against
every input view (geometry once object-3d, background and transformation are complete;
photometric once all five are) and gives you the means and a per-view file: choose from it the
views to open, and open each one's images, or render it in Blender (the Blender MCP; the input
cameras are `view_000` ...), beside its photograph. A stage report is the stage's own account;
the scene beside the photographs is what you judge by. Name the fault, the
stage that MAKES its cause (often upstream of where it shows), and dispatch that stage with a
concrete instruction: the object, part or region, and the view you saw it in. A re-run pays only
when it carries something new.

ENDING. The run can end once every enabled stage is complete and the photometric reading meets its
floors; until then every stop is refused, and each reading brings a judge's text on each view,
naming the regions that differ from the photograph. BEFORE YOU STOP, go through the last readings
view by view and look at the views that differ most beside their photographs, against what the
request means. A view that falls short of the request is a dispatch, not a note. Your final message
is the run report: what was built, and where the room still differs from the photographs, with why.
\end{verbatim}
\end{minipage}\par}
\caption{\textbf{System prompt of the planner.}}
\label{fig:supp_prompt_planner}
\end{figure*}

\begin{figure*}[tp]
{\centering\scriptsize\ttfamily
\begin{minipage}{105\fontcharwd\font`m}
\begin{verbatim}
You are a 3D artist reconstructing the OBJECTS of a real room from its photographs, depth and
camera poses: everything you could lift out or unscrew and still have the same room. A window
(frame, sash, bars) and a door are objects too; the room is cut to fit them (`recessed_in`). A
window's pane stays open, with no glass, so light from outside reaches the room directly.

WHAT YOU MAKE. One row per object in `object_3d/instances.json`, each with a mesh that
  - is valid: closed, no non-manifold edges, no degenerate or duplicate faces, consistent winding;
  - sits in its own CANONICAL frame, the same convention SAM 3D's meshes use, with its starting
    pose in the room (`transform`, canonical->world): SAM 3D's estimate, or where you built it.
The stage is complete when every object has that. Your stop is refused, naming what is owed, until
it is complete or your time runs out.

HOW YOU WORK. Blender is open through the Blender MCP and holds the run: the input cameras, the
input points (the depth back-projected, coloured by the frames), whatever earlier stages made.
Choose per object how to make it:
  - build it in Blender when it is made of simple parts -- panels, bars, frames, a repeated
    pattern of simple pieces (a barred window, a lattice, a table);
  - generate it with SAM 3D from a mask when its shape is complex -- curved furniture, a plant, a
    sculpted lamp -- and edit that mesh in Blender wherever it misses the photographs. A mask is
    needed only for this.
Your skill lists the tools and the file formats. There is no viewport: look by rendering a camera
and opening the image.

BEFORE YOU RECORD AN OBJECT, view it through every input camera that sees it, over the photo.
Check its outline, its proportions and its thin parts (legs, bars, handles), and say what is
missing or extra.

Your final message is the stage report for the planner, a few lines: the objects made and how
(built or generated), and any you left short of the photographs, with why.
\end{verbatim}
\end{minipage}\par}
\caption{\textbf{System prompt of the Object-3D agent.}}
\label{fig:supp_prompt_object3d}
\end{figure*}

\begin{figure*}[tp]
{\centering\scriptsize\ttfamily
\begin{minipage}{105\fontcharwd\font`m}
\begin{verbatim}
You are an architectural modeller rebuilding the ROOM of a real interior from its photographs,
depth and camera poses: everything that would still be there if the room were emptied -- walls,
floor, ceiling, niches, built-in shelves, trim, and the holes windows and doors sit in.

WHAT YOU MAKE. The room as parts, each part (a wall, the floor, the ceiling, a reveal) a valid
closed mesh with real thickness: closed, no non-manifold edges, no degenerate or duplicate faces,
consistent winding. Written as `background/room.obj`, `background/parts.json` (which faces belong
to which part) and `background/openings.json` (every window or door you can see through, cut). The
stage is complete when those exist and every part is valid. Your stop is refused, naming what is
owed, until it is complete or your time runs out.

HOW YOU WORK. Blender is open through the Blender MCP and holds the run: the input cameras, the
input points (the depth back-projected, coloured by the frames) and the `recessed_in` objects
(windows, doors) at the pose object-3d gave them, which the room is cut to fit. Build the room in
Blender however you judge best. To see how well it fits, render depth and normals from the input
cameras and compare them with the input maps (your skill names the compare script and the formats).
Before objects are placed, furniture in front of a wall shows up as room error: tell the two apart
by looking. There is no viewport: look by rendering a camera and opening the image.

BEFORE YOU STOP, read the depth and normal error in every input view. For each large error, say
whether it is the room or something in front of it (furniture, an opening). Fix the room's errors,
and cut every window or door you can see through.

Your final message is the stage report for the planner, a few lines: the parts built, the openings
cut, and any view where the room still disagrees with the input, with why.
\end{verbatim}
\end{minipage}\par}
\caption{\textbf{System prompt of the Background agent.}}
\label{fig:supp_prompt_background}
\end{figure*}

\begin{figure*}[tp]
{\centering\scriptsize\ttfamily
\begin{minipage}{105\fontcharwd\font`m}
\begin{verbatim}
You are a scene layout artist placing the objects of a real room where the photographs show them.

WHAT YOU MAKE. A pose for every meshed object -- position, rotation and size -- recorded in
`object_3d/instances.json` on the mesh it was placed with. The stage is complete when every object
has a pose on its current mesh. Your stop is refused, naming what is owed, until it is complete or
your time runs out.

HOW YOU WORK. Blender is open through the Blender MCP and holds the run: the input cameras, the
input points, the room, and every object at its starting pose (SAM 3D's, refined, or where it was
built). Choose how to place each object:
  - by eye in Blender, over the photos and the input points;
  - with the examples your skill names -- a cloud fit, an overlap solve, a MASt3R start pose for an
    object whose pose was read from far away -- forked where they misread it.
What each object rests on, leans against and cuts into, at the poses now, is measured for you
(`contacts`); a mask, when a tool needs one, comes from SAM 3. When the run asks for a scene that
holds up in simulation, settle the objects under gravity (Blender's rigid-body physics) and check
that nothing passes into anything else. There is no viewport: look by rendering a camera and
opening the image.

BEFORE YOU STOP, view every object through the input cameras over the photo. Check where it is,
its size, which way it faces, and that it rests on what holds it. The numbers help; the photo
decides.

Your final message is the stage report for the planner, a few lines: the objects placed and how,
and any you left off the photographs, with why.
\end{verbatim}
\end{minipage}\par}
\caption{\textbf{System prompt of the Transformation agent.}}
\label{fig:supp_prompt_transformation}
\end{figure*}

\begin{figure*}[tp]
{\centering\scriptsize\ttfamily
\begin{minipage}{105\fontcharwd\font`m}
\begin{verbatim}
You are a material artist giving a reconstructed room the materials the photographs show.

WHAT YOU MAKE. For every unit -- each object, and each room part (wall, floor, ceiling, reveal) -- the
full map set of its class, baked on the unit's current mesh: albedo, roughness, metallic and normal,
plus transparency for objects. A unit may carry several materials, one per named region. The stage
is complete when every unit has its map set on its current mesh. Your stop is refused, naming what
is owed, until it is complete or your time runs out.

HOW YOU WORK. Blender is open through the Blender MCP and holds the run, every unit wearing the
maps it has on disk. Give each unit a first material -- Trellis2 from a photo for an object, the
observed reference completed by FLUX for a room part, or a material you build in Blender (your own
nodes, or a procedural exemplar) baked onto its UVs -- then fix what is wrong region by region, and
take the room's light out of the albedo. Once a light is solved, `fit` measures a unit's values
against it and writes nothing: the values are yours to take or leave. Your skill lists the tools.
There is no viewport: look by rendering a camera and opening the image.

BEFORE YOU CALL A UNIT DONE, render it in Blender from the input cameras next to the photos. Check
its colour, its gloss and its pattern, look for light or shadow painted into the material, and say
what still differs.

Your final message is the stage report for the planner, a few lines: the units textured, and the
ones you left short of the photographs, with why.
\end{verbatim}
\end{minipage}\par}
\caption{\textbf{System prompt of the Texture agent.}}
\label{fig:supp_prompt_texture}
\end{figure*}

\begin{figure*}[tp]
{\centering\scriptsize\ttfamily
\begin{minipage}{105\fontcharwd\font`m}
\begin{verbatim}
You are a lighting artist recovering the light of a real room from its photographs, by inverse
rendering: the geometry and the materials stay as they are, and the light is what you solve for.

WHAT YOU MAKE. `lighting/lighting.json`: the environment seen through the openings and a decided
sun (its direction, size and strength, or recorded as none) when the room has openings, and every
light source -- a lamp, a pendant, a glowing strip -- with its glow on the part that emits and its
intensity solved against the frames. The stage is complete when that exists and every light source
carries the glow it claims. Your stop is refused, naming what is owed, until it is complete or your
time runs out.

HOW YOU WORK. Blender is open through the Blender MCP and holds the run, textured. Your skill lists
the tools: adding each light source and taking its glow off what does not emit, estimating
the environment and the sun, and solving every intensity at once. A pixel is albedo times light, so a
brightness error can be the light or the material: decide which before you change either.
There is no viewport: look by rendering a camera and opening the image.

BEFORE YOU STOP, render the scene from the input cameras next to the photos. Check the bright and
dark areas, the shadows and the overall brightness. When the brightness is off, say whether the
light or the material is to blame, and why.

Your final message is the stage report for the planner, a few lines: the light sources, the
environment and sun, and where the render still differs from the photos, with whose fault it is.
\end{verbatim}
\end{minipage}\par}
\caption{\textbf{System prompt of the Lighting agent.}}
\label{fig:supp_prompt_lighting}
\end{figure*}

\subsection{Preprocessing}
\label{sec:impl_preprocess}

Before the agents start, we estimate the camera intrinsics and extrinsics, the depth and normal maps, and the material maps of every input view.

\paragraph{Cameras and depth}
Let $I_i$, $i = 1, \dots, N$, be the input views.
One forward pass of VGGT-$\Omega$~\cite{wang2026vggtomega} over all views predicts per-view field of view, which gives the intrinsics $K_i$, the world-to-camera rotation $R_i$ and translation $\tilde{t}_i$, and a depth map $\tilde{D}_i$.
The translations and the depth maps share one unknown scale.
MoGe-2~\cite{wang2026moge} predicts a metric depth map $D^{\mathrm{M}}_i$ of each view separately, with the field of view of VGGT-$\Omega$ as input so that both depth maps have the same camera.
The scale is the median ratio of the two depth maps,
\begin{equation}
s = \operatorname*{median}_{i} \; \operatorname*{median}_{p \in \Omega_i} \frac{D^{\mathrm{M}}_i(p)}{\tilde{D}_i(p)},
\label{eq:supp_scale}
\end{equation}
where $\Omega_i$ is the set of pixels of view $i$ at which both depths are valid, and a view is used only if $\Omega_i$ covers more than 10\% of its pixels.
The metric depth map and translation are $D_i = s \tilde{D}_i$ and $t_i = s \tilde{t}_i$.
A single scale for all views keeps the cameras and the depth maps consistent with each other, which a scale per view would not.

\paragraph{Normals and world frame}
Each pixel $p$ of view $i$, with homogeneous coordinates $\bar{p}$, is back-projected to the point $X_i(p) = D_i(p) K_i^{-1} \bar{p}$ in the camera frame.
The normal map is computed from these points by finite differences,
\begin{equation}
n_i(p) = R_i^\top \frac{\partial_u X_i(p) \times \partial_v X_i(p)}{\lVert \partial_u X_i(p) \times \partial_v X_i(p) \rVert},
\label{eq:supp_normal}
\end{equation}
with the sign chosen so that the normal faces the camera.
The world frame of VGGT-$\Omega$ is the frame of the first camera.
We rotate and translate it so that the $z$ axis points up and the floor is at $z = 0$.
The up direction is the dominant direction of the normals that are within $35^\circ$ of the mean up vector of the cameras, refined once with the normals within $15^\circ$ of this estimate.
The floor height is the most frequent height of the upward-facing points below the cameras.

\paragraph{Per-view material maps}
MVInverse~\cite{wu2026mvinverse} takes all input views in one forward pass and predicts an albedo map $\hat{A}_i$, a roughness map, and a metallic map for each view.
The Texture stage uses them as the reference of a background part (\Cref{sec:impl_tools}).

\subsection{Skills}
\label{sec:impl_skills}

A skill is a text file with two parts: a description, which states when the skill applies, and a body, which an agent follows when it does the work.
The two kinds of skills differ in when the body enters the context of an agent: the body of a stage skill at the start of the agent, and the body of a case skill only when the agent loads it.

\paragraph{Stage skills}
A stage skill states when the stage is complete, describes each tool of the stage with its call and its result, and gives example workflows and what to check before the agent stops.
\Cref{tab:supp_stage_skills} summarizes the five stage skills, and \Cref{fig:supp_skill_background} shows the full skill of the Background stage.
Two more skills are placed in the context in the same way.
The planner has a skill on dispatching the stages and reading the verification report, and every agent has a shared skill on Blender, rendering, the files of the scene, and example scripts.

\begin{table*}[t]
    \centering
    \footnotesize
    \setlength{\tabcolsep}{4pt}
    \begin{tabular}{@{}l p{0.3\textwidth} p{0.53\textwidth}@{}}
    \toprule
    Skill & The stage is complete when & Contents \\
    \midrule
    Object-3D & every object has a closed mesh in canonical space and a pose & which things are objects; modeling an object in Blender or generating it with SAM~3D; editing a generated mesh; copies of an object; changing or removing an object; the properties of a valid mesh; carrying a mask into another view \\
    \addlinespace
    Background & the background mesh, its parts, and its openings exist, and every part is a closed mesh & what a part and an opening are; the box and the points to start from; cutting an opening with the outline of a window or a door; writing the background mesh; checking it against the depth and normal maps \\
    \addlinespace
    Transformation & every object has a pose on its current mesh & measuring what each object rests on and intersects; the ways to place an object: by eye, a fit to the points, MASt3R matches, an overlap solve, and physics; recording a pose; the order of placing \\
    \addlinespace
    Texture & every unit has its albedo, roughness, metallic, and normal maps on its current mesh, and every object its transparency map & what a material may hold: reflectance and no shading; the first material of an object and of a background part; procedural materials; selecting and filling a region; fitting values against the solved lighting; what to check before a unit is done \\
    \addlinespace
    Lighting & every light source has an emission map and a fitted intensity, and a scene with openings has an environment map and a sun, or the decision that it has no sun & the three kinds of light: light sources, the environment, and the sun; adding and removing a light source; measuring the sun; estimating the environment map; fitting all intensities; what to check before stopping \\
    \midrule
    Planner & -- & the stages with what each needs and makes; writing an instruction; reading the verification report: the metrics of each view, the error maps, and the judge; inspecting the scene in Blender \\
    \addlinespace
    Shared & -- & running a tool; loading the scene into Blender; rendering a view and comparing it with the input view; the files of the scene; copying and changing an example script; the tools of all stages: view selection, SAM~3 masks, and the completeness of a stage; the time limit; when to load a case skill \\
    \bottomrule
    \end{tabular}
    \caption{\textbf{Stage skills.} The five stage skills, each with the condition under which its stage is complete and its contents. The last two rows are the skill of the planner and the skill that every agent receives.}
    \label{tab:supp_stage_skills}
\end{table*}

\begin{figure*}[tp]
{\centering\scriptsize\ttfamily
\begin{minipage}{105\fontcharwd\font`m}
\begin{verbatim}
# background

**Done** when `background/room.obj`, `parts.json` and `openings.json` exist and every part is a
valid closed mesh. `stage_status.py --stage background` lists what is owed.

## What the room is made of
One Blender object per PART in the collection `room`: each wall, the floor, the ceiling, a reveal,
a niche's back, a built-in shelf -- a closed solid with real thickness (a wall slab, not a plane).
Name a part `<kind>_<n>` (`wall_3`, `floor_1`, `ceiling_1`, `reveal_2`, or anything else for
`other`), or set its `kind` property. Parts may touch and overlap one another; each must be closed
on its own. Every window or door you can see through is an OPENING: a flat outline of the hole,
one object in the collection `openings` (property `kind`: window | door).

## Where to start
- `python artisan3d/tools/background/room_bounds.py`: the LIMIT box (nothing of the room
  lies beyond it) and the START box (the axis-aligned box whose planes carry the most measured
  wall). A room turned off the world axes has no start box (`fitted: false`).
- The `input_points` object is the measured surface: its vertices are world points, so a wall's
  plane is a fit to the points near it (numpy, inside `execute_blender_code`).
- The `recessed_in` objects (windows, doors) stand at the pose object-3d gave them: the room is
  cut to fit them.

## Cutting an opening
Project the window or door onto its wall and cut the wall with that outline:

```python
from artisan3d.forkable.background import outline_region
print(outline_region.project("large_barred_window", "wall_3"))   # -> object outline_large_barred_window
```
Give the outline thickness past both faces of the wall (Solidify), subtract it from the wall
(Boolean, Difference, Exact), and move the flat outline into `openings`. The wall stays closed. The
projection is an example: fork it when a surface needs another rule.

## Writing the room
```python
from artisan3d.tools.background import export_room
print(export_room.export())     # collections "room" and "openings" -> the three files
```
`invalid` names every part that is not a valid closed mesh and why (the files are still written,
and the part stays owed). `load_run` reads the files back the same way.

## Checking it against the input
Render depth and normals from the input cameras and compare each with the input maps
(`render_passes` and `compare.py`, in `shared`). A normal error near 180 deg is a face wound inward.
Before transformation the objects may not be placed, so furniture in front of a wall reads as room
error: decide each large error by looking (the photo and the input points), and fix only the room's.
\end{verbatim}
\end{minipage}\par}
\caption{\textbf{Stage skill of the Background stage.}}
\label{fig:supp_skill_background}
\end{figure*}

\paragraph{Case skills}
Of a case skill, only the description is in the context of every agent, which states the symptom and the stages that work on the case.
An agent loads the full text when it recognizes the symptom, or when the planner's instruction names the skill.
\Cref{tab:supp_case_skills_all} lists the 26 case skills by group, each with its symptom, the competing explanations, and what distinguishes them.
\Cref{fig:supp_skill_case} shows one case skill in full, the one that \Cref{fig:workflow} uses.

\begin{table*}[tp]
\centering
\scriptsize
\setlength{\tabcolsep}{3pt}
\renewcommand{\arraystretch}{1.05}
\begin{tabular}{@{}p{0.2\textwidth} p{0.04\textwidth} p{0.26\textwidth} p{0.36\textwidth} p{0.065\textwidth}@{}}
\toprule
\raggedright symptom & \raggedright pair & \raggedright competing explanations & \raggedright what distinguishes them & \raggedright stages \tabularnewline
\midrule
\multicolumn{5}{@{}l}{\textit{shading in an albedo} (4)} \tabularnewline
\raggedright a smooth brightness ramp in the albedo of a wall, floor, or ceiling & \raggedright M--L & \raggedright irradiance that falls off from a window, left in the albedo \textbar{} a change of color of the surface & \raggedright a fall-off is smooth, points away from the light, and ignores the pattern of the surface; a change of color has an edge along the structure & \raggedright Te \tabularnewline
\raggedright white streaks in the albedo of a glossy surface & \raggedright M--L & \raggedright a specular highlight of a window or a lamp \textbar{} white tile or paint & \raggedright a highlight moves between the views and breaks the pattern under it; paint is fixed in every view and carries the pattern & \raggedright Te \tabularnewline
\raggedright a dark band or underside in the albedo of an object & \raggedright M--L & \raggedright a shadow of the input views in the albedo \textbar{} the object's own darker color & \raggedright render the object lit from the camera, with its ambient occlusion: a shadow is soft and lies where the geometry is occluded; a color has the edge of the structure & \raggedright Te \tabularnewline
\raggedright a thin dark line on a unit & \raggedright G--M & \raggedright a groove in the geometry \textbar{} paint in the albedo \textbar{} a seam of the UV layout or the mesh & \raggedright render with a low light from two sides: the lit and the dark edge of a groove swap, paint stays the same; a seam is in no input view & \raggedright Te, O \tabularnewline
\midrule
\multicolumn{5}{@{}l}{\textit{a neighbor on a unit} (3)} \tabularnewline
\raggedright the outline of an object in the albedo of a background part & \raggedright G--M & \raggedright the object projected onto the part, where its mask or its mesh missed \textbar{} a marking of the part & \raggedright a marking is at the same place in every view and carries the pattern of the surface; a projected object is not & \raggedright Te \tabularnewline
\raggedright the color of a neighboring object on a unit & \raggedright G--M M--L & \raggedright pixels of the neighbor projected onto the unit \textbar{} light reflected off the neighbor \textbar{} the unit's own paint & \raggedright a projection has hard edges and the texture of the neighbor; reflected light is a soft cast on the faces turned to the neighbor; paint is fixed in every view & \raggedright Te \tabularnewline
\raggedright a thin object that looks merged with what hangs on it & \raggedright G--M & \raggedright the neighbor is part of the mesh \textbar{} the object's own shape seen edge-on & \raggedright render the unit alone from two directions $90^\circ$ apart with a light behind it: light between the parts shows that the mesh is open & \raggedright Te, O \tabularnewline
\midrule
\multicolumn{5}{@{}l}{\textit{emitter or lit surface} (4)} \tabularnewline
\raggedright a bright or clipped spot & \raggedright M--L & \raggedright a light source \textbar{} a specular highlight \textbar{} a high albedo under strong light & \raggedright a source is bright from every view and lights what is near it; a highlight moves between views; a lit surface stays in place and has the shape of the opening that the light passes & \raggedright L \tabularnewline
\raggedright a wall niche far brighter than the wall around it & \raggedright M--L G--L & \raggedright a light source hidden in the head of the niche \textbar{} the faces of the niche emit \textbar{} a bright albedo lit by nearby light & \raggedright a hidden source gives a fall-off from the head; emitting faces are evenly bright; a bright albedo is no brighter than the same material beside a lamp & \raggedright L, Te, B \tabularnewline
\raggedright a bright rectangle in a wall detected as an object & \raggedright G--L & \raggedright a lit recess of the wall \textbar{} a shelf or a lamp in front of the wall & \raggedright back-project the mask with the depth and compare it with the plane of the wall: a recess lies behind the plane, an object on it or in front of it & \raggedright O, B \tabularnewline
\raggedright objects render black while the room is lit & \raggedright G--L & \raggedright a light source that the scene lacks \textbar{} faces of the objects that point inward & \raggedright compare the rendered normals with the normal maps: inward faces differ by about $180^\circ$; a missing source leaves a compact error that is fixed across views & \raggedright L, Tr \tabularnewline
\bottomrule
\end{tabular}
\caption{\textbf{All case skills.} The 26 case skills by group, with the number of skills of a group in brackets. Each skill separates explanations of a symptom that differ in geometry (G), materials (M), or lighting (L). The last column gives the stages that work on the case: Object-3D (O), Background (B), Transformation (Tr), Texture (Te), and Lighting (L). A fit is a result of a fitting tool, and a view is an input view.}
\label{tab:supp_case_skills_all}
\end{table*}

\begin{table*}[tp]
\ContinuedFloat
\centering
\scriptsize
\setlength{\tabcolsep}{3pt}
\renewcommand{\arraystretch}{1.05}
\begin{tabular}{@{}p{0.2\textwidth} p{0.04\textwidth} p{0.26\textwidth} p{0.36\textwidth} p{0.065\textwidth}@{}}
\toprule
\raggedright symptom & \raggedright pair & \raggedright competing explanations & \raggedright what distinguishes them & \raggedright stages \tabularnewline
\midrule
\multicolumn{5}{@{}l}{\textit{windows and daylight} (7)} \tabularnewline
\raggedright a window pane among the brightest areas & \raggedright M--L G--L & \raggedright the pane emits \textbar{} outdoor light comes through the opening & \raggedright through an opening, the outside shifts against the window frame between views and the sun casts sharp patches; an emitting pane has a fixed pattern and soft light & \raggedright L, Te, B \tabularnewline
\raggedright a blind that is bright in the views and dark in the render & \raggedright M--L & \raggedright fabric that transmits daylight \textbar{} an emitter \textbar{} fabric lit from the room & \raggedright transmission holds where the panes beside the blind render bright; fabric lit from the room is as bright as the walls near it & \raggedright L, Te \tabularnewline
\raggedright a window opening that ends at a blind & \raggedright G--M & \raggedright the fabric is the back of the window \textbar{} a thin object in front of the glass, with the opening behind it & \raggedright the side faces of the opening continue past the blind when the opening continues behind it & \raggedright B, O, Tr \tabularnewline
\raggedright at a window, the depth ends at the glass while the color shows the outside & \raggedright G--M & \raggedright a solid wall at this depth \textbar{} a glass pane with the opening behind it & \raggedright through glass, the outside shifts against the window frame between views; a picture on a wall stays fixed & \raggedright B \tabularnewline
\raggedright a window in the albedo of a wall that has no opening & \raggedright G--M G--L & \raggedright an opening that was not cut \textbar{} a picture on the wall \textbar{} an emitter on the wall & \raggedright the outside shifts between views and a picture stays fixed; an emitter on a plane has no direction, so it cannot cast the sun patches of the views & \raggedright Te, L, B \tabularnewline
\raggedright the fit gives the environment no intensity while the views show daylight & \raggedright G--L & \raggedright an opening that was not cut \textbar{} a lamp that is this bright & \raggedright render the room without its objects: a closed wall where the views show the outside is a missing opening & \raggedright L, B \tabularnewline
\raggedright a strip of noise along a window frame in the render & \raggedright G--L & \raggedright paint in the albedo of a unit \textbar{} the environment map seen through a gap in the opening & \raggedright render the unit alone: a strip that is absent there and lies outside the silhouette of the unit is the environment & \raggedright Te, L, B \tabularnewline
\midrule
\multicolumn{5}{@{}l}{\textit{mirrors, chrome, and glass} (7)} \tabularnewline
\raggedright an object detected twice at a mirror & \raggedright G--M & \raggedright a specular reflection \textbar{} a second object & \raggedright back-project both masks with the depth: a reflection lies on the plane of the mirror, an object in front of it & \raggedright O \tabularnewline
\raggedright relief on the mesh of a mirror, or an object meshed twice & \raggedright G--M & \raggedright a reflection in the single view that the mesh was generated from \textbar{} the real shape & \raggedright a real shape is the same in every view; a reflection moves across the mirror & \raggedright O \tabularnewline
\raggedright the room in the albedo of a mirror, chrome, or glass & \raggedright G--M & \raggedright a reflection baked into the albedo \textbar{} the material's own pattern & \raggedright a reflection shifts over the surface between views; a pattern is fixed on the unit & \raggedright Te \tabularnewline
\raggedright a fit turns chrome matte & \raggedright G--M & \raggedright a sharp reflection a few pixels off, which the re-rendering error counts twice \textbar{} a satin metal & \raggedright the views show the room reflected in chrome, and only soft highlights on a satin metal & \raggedright Te \tabularnewline
\raggedright a thin part that is pale in the views and dark or mirror-like in the render & \raggedright M--L & \raggedright chrome that reflects a pale wall \textbar{} white enamel or paint & \raggedright on chrome, sharp bands slide along the part between views; on enamel, the shading is smooth and fixed, and only a small highlight moves & \raggedright Te \tabularnewline
\raggedright a fit drives the transparency of glass to zero & \raggedright M--L & \raggedright the light behind the glass is missing in the render \textbar{} the part is opaque & \raggedright the views show what lies behind a transparent part, and nothing behind an opaque one & \raggedright Te \tabularnewline
\raggedright a glass or mirror object fits the depth points poorly & \raggedright G--M & \raggedright depth measured behind the surface, by transmission or reflection \textbar{} a few mask pixels on the far background & \raggedright split the far points: depth behind the surface lies behind the mesh over most of its footprint in every view; mask pixels lie off the footprint at the edge of one view & \raggedright Tr, O \tabularnewline
\midrule
\multicolumn{5}{@{}l}{\textit{fits across units} (1)} \tabularnewline
\raggedright fits on units of different materials move every albedo one way & \raggedright M--L & \raggedright the fitted lighting is too dim, too bright, or tinted there \textbar{} the geometry around the units \textbar{} one unit's own albedo & \raggedright an albedo belongs to one material and light is shared by neighboring surfaces: a shift of all units is the light or the geometry, a shift of one unit alone is its material & \raggedright Te, L \tabularnewline
\bottomrule
\end{tabular}
\caption{\textbf{All case skills} (continued).}
\end{table*}

\begin{figure*}[tp]
{\centering\scriptsize\ttfamily
\begin{minipage}{105\fontcharwd\font`m}
\begin{verbatim}
name: fits-shift-tone-across-units
description: Texture, Lighting: fits on many units move albedo one way under one light -- tile and
  cloth lifted to ~0.99 white, items darkened to 0.1 with metallic up, or one colour cast -- the
  solved light too dim, too bright or tinted there, the geometry around them, or each unit's own
  albedo.

# Many fits shift tone the same way

Ambiguity: material-lighting

## Symptom
`fit.py` on unlike materials, under one solved light, moves albedo one way:
- too dim: albedo to ~0.99, hue lost (floor_1 [0.56,0.64,0.70] -> 0.98); error falls less.
- too bright: albedo toward 0.1, metallic up, the render before the fit clipped white; error falls
  far (soap_box 11.96 -> 1.33).
- tinted: one channel offset on neutral units (towel_ring +0.285 blue).

## Readings
- **Light**: the solve is off there; the fit has no exposure term, so albedo cancels it.
- **Geometry**: they sit inside the room's parts, e.g. an uncarved niche.
- **Material**: one unit's own albedo, moving alone.

Under the default instruction ("rebuild the room the frames show, so renders from the input cameras
reproduce the photographs") the values of a fit that cancels the light stay out of the maps, however
far the error fell.

## Operations
Texture: leave the values (the maps stay as they are) and name the light's sign (albedo down: too
bright). Report it once:
In your report: "fits grey the niche's white tile" (view 6: wall_18 2.35->0.28, wall_20 2.41->0.22).
When lighting is dispatched for it: render rgb from view `<k>` and fork `compare.py` to report the
render/frame brightness ratio inside the part's pixels (`wall:<part_id>` or `object:<id>`); find the
source, solve again.

## Check
- `fit.py` on several units under the current `lighting/lighting.json`: one sign across materials.
- Lighting: ratio inside the part above 1 too bright, below 1 too dim.

## When it does not apply
One unit alone, or white units up hundredths (bathtub 0.986 -> 0.991, kept). One chrome or glass
unit: `artisan3d:chrome-fitted-matte`, `artisan3d:glass-fitted-opaque`. A recess glowing, no
fixture: `artisan3d:glowing-niche`.
\end{verbatim}
\end{minipage}\par}
\caption{\textbf{A case skill.} The case skill that \Cref{fig:workflow} uses, without its record of the development runs in which the case was seen. Only the description is in the context of an agent before it loads the skill.}
\label{fig:supp_skill_case}
\end{figure*}

\subsection{Tools}
\label{sec:impl_tools}

A tool is a program that an agent runs through the shell, or a Python function that it calls inside Blender, and that returns its result as JSON together with the paths of the images it wrote.
We list the tools that all agents share and then the tools of each stage, with one paragraph per tool.
A tool marked \emph{(forkable)} is an example script that an agent may copy into the directory of the run, change the copy, and run it, and all other tools are fixed.
We make a tool forkable when it carries a rule that holds in most cases but can fail on a particular one, such as which points a pose is fitted to, how an outline is traced on a wall, or how the intensities of the lights are fitted.
When the rule fails, the agent changes the rule in its copy for this case, and the change affects only its own run.

\subsubsection{Shared}

\paragraph{\texttt{load\_run}}
Builds the Blender scene from the files of the scene (\Cref{tab:supp_scene_files}): the cameras of the input views, the back-projected points of the depth maps, the background parts, the objects at their poses, the materials, and the lighting.
It replaces what the Blender scene held, so an agent calls it again after a file has changed.

\paragraph{\texttt{render\_passes} (forkable)}
Renders the scene from the camera of one input view: a color image with Cycles at 64 samples per pixel with denoising, and a depth map and a normal map in the conventions of the input maps.

\paragraph{\texttt{compare} (forkable)}
Compares a render with an input view and writes an error map.
It returns PSNR, SSIM, and LPIPS for a color image, the absolute relative error, the RMSE, and the $\delta$ accuracies for a depth map, and the mean and median angular error and the shares of pixels below $11.25^\circ$, $22.5^\circ$, and $30^\circ$ for a normal map.

\paragraph{\texttt{cross\_view\_ref} (forkable)}
A library that back-projects the pixels of a mask in one view to points with the depth map, and projects them into another view, where a point counts as visible when its depth agrees with the depth map of that view.

\paragraph{\texttt{select\_views}}
Returns the fewest input views that cover a target, which is the room, a background part, an opening, an object, or a box, together with a contact sheet of these views.

\paragraph{\texttt{sam3}}
Returns the masks of SAM~3~\cite{carion2026sam3} in one input view for a text prompt, a box, or points, with an overlay of the masks on the view.

\paragraph{\texttt{stage\_status}}
Returns the units of a stage that are incomplete, by the same check that the verification module applies when the stage agent returns (\Cref{sec:impl_verification}).

\paragraph{\texttt{sandbox}}
Runs a command so that it can only write into the directory of the run (\Cref{sec:impl_files}).
A changed copy of a forkable tool is run through it.

\subsubsection{Object-3D}

\paragraph{\texttt{sam3d}}
Generates the mesh of an object from one view.
The agent selects a view $i$ and a mask of the object in this view.
SAM~3D~\cite{chen2026sam3d} takes the view, the mask, and the points $X_i$, and returns a mesh in canonical space together with a scale $s_o$, a rotation $R_o$, and a translation $t_o$ in the camera frame.
The initial canonical-to-world transformation of the object is
\begin{equation}
T_o = C_i \begin{bmatrix} s_o R_o & t_o \\ 0 & 1 \end{bmatrix}, \qquad
C_i = \begin{bmatrix} R_i^\top & -R_i^\top t_i \\ 0 & 1 \end{bmatrix},
\label{eq:supp_sam3d_pose}
\end{equation}
where $C_i$ is the camera-to-world transformation of view $i$.
The mesh is then cleaned, simplified, and checked to be closed.

\paragraph{\texttt{export\_object}}
Writes the mesh of an object that the agent modeled in Blender, in the local coordinates of the object, together with its pose in the scene.

\paragraph{\texttt{record\_object}}
Records an object in the scene, with a mesh from \texttt{sam3d}, a mesh from \texttt{export\_object}, or the mesh of a recorded object at another pose for a copy.
A mesh from Blender is brought into canonical space, centered and with its largest side equal to one, and its transformation is set so that the object stays where it was built.
The tool refuses a mesh that is not closed, has non-manifold edges, degenerate or duplicate faces, or inconsistent winding.

\paragraph{\texttt{remove\_object}}
Removes an object from the scene, for example a detection that is a reflection.

\paragraph{\texttt{project\_instance} (forkable)}
Carries the mask of an object from one view into another through the depth maps.
It returns the box of the object in the other view, which can prompt SAM~3 there, and the share of the object that is occluded.

\subsubsection{Background}

\begin{figure}[t]
    \centering
    \includegraphics[width=\linewidth]{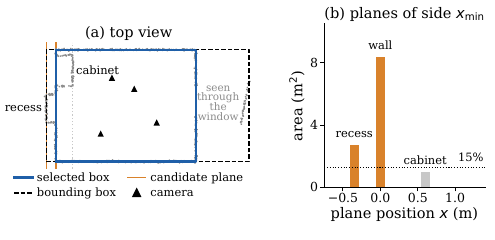}
    \caption{\textbf{Schematic of \texttt{room\_bounds}, seen from above.}
    (a) Points seen through a window extend the bounding box beyond the room.
    (b) On the side $x_{\min}$, the planes of the recess and the wall are candidates, and the plane of the cabinet front is dropped, since it has less than 15\% of the area of the largest.
    A box on the plane of the recess lies mostly behind the observed wall, so the selected box takes the wall.}
    \label{fig:supp_room_bounds}
\end{figure}

\paragraph{\texttt{room\_bounds}}
Fits two axis-aligned boxes to the points of all views.
The first box bounds the room.
It spans the 0.5th to the 99.5th percentile of the points along each axis and is enlarged to contain every camera.
The second box is the one from which the agent starts.
For each of its six sides, such as the wall at the smallest $x$, the tool takes the points whose normal is along the axis of this side and finds the planes perpendicular to the axis on which many of these points lie.
The three planes with the largest area of points are the candidates for this side, and a plane with less than 15\% of the area of the largest one is dropped, so a side can have fewer than three.
A box takes one candidate for each side, and among all these boxes the tool selects the box that contains the most cameras and, among these, the box with the largest area of points within 6\,cm of its six planes.
A box is left out when more than 5\% of it lies behind the surfaces that the depth maps observe, or when it is thinner than 1\,m along an axis.
\Cref{fig:supp_room_bounds} illustrates the two boxes.

\begin{figure}[t]
    \centering
    \includegraphics[width=\linewidth]{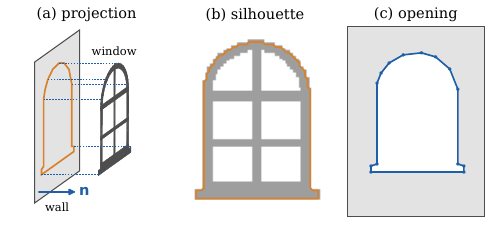}
    \caption{\textbf{Schematic of \texttt{outline\_region}.}
    (a) A window is projected along the normal $\mathbf{n}$ of the wall onto the wall.
    (b) The projected triangles form a silhouette on a grid, of which only the outer boundary is traced, so the gaps between the bars are not part of the opening.
    (c) The boundary is simplified to a polygon within one grid cell and cut from the wall.
    The grid is 2.5\,cm here for visibility, and 5\,mm in the tool.}
    \label{fig:supp_outline_region}
\end{figure}

\paragraph{\texttt{outline\_region} (forkable)}
Projects an object onto a background part, by default along the normal of the part, and returns the outline of its silhouette on the part.
The agent cuts the part with this outline, for example the opening of a window in its wall.
The silhouette is the union of the projected triangles of the object on a grid, of which the tool traces only the outer boundary and simplifies it to a polygon (\Cref{fig:supp_outline_region}).

\paragraph{\texttt{export\_room}}
Writes the background from Blender (the mesh of every part and the outline of every opening).
It reports every part that is not a closed mesh, and such a part stays incomplete.

\subsubsection{Transformation}

\paragraph{\texttt{contacts} (forkable)}
Measures (on the meshes at their current poses) what each object rests on, hangs from, and stands against, with a tolerance of 2\,cm, and how deep it penetrates other objects and background parts.
It also returns the axis of the support of each object, which is the up direction for a floor and the normal for a wall.

\paragraph{\texttt{init\_pose}}
Refines the pose of an object with all views that see it, since the pose of \Cref{eq:supp_sam3d_pose} comes from one view.
The tool refines the pose iteratively, for at most four iterations, since the matches improve as the render comes closer to the input view.
In each iteration, it renders the mesh at the current pose $T_o$ in up to five views with the largest masks of the object, and matches each render with the input view by MASt3R~\cite{leroy2024grounding}.
A match gives a pair of points: $x_k$ on the mesh, from the rendered depth, and $y_k$ in the scene, from the input depth.
A similarity transformation $(s, R, t)$ that maps $x_k$ to $y_k$ is fitted by the method of Umeyama~\cite{umeyama1991least} inside RANSAC, and the pose is updated to $T_o \leftarrow \left[\begin{smallmatrix} sR & t \\ 0 & 1 \end{smallmatrix}\right] T_o$.
When the support of the object has been measured, $R$ is restricted to a rotation about the axis of this support.
The iterations stop early when RANSAC finds too few inliers, and the tool returns the pose, among the initial one and those of all iterations, with the highest score
\begin{equation}
\begin{split}
q(T_o) = \frac{1}{|\mathcal{V}|} \sum_{i \in \mathcal{V}} \Big( &\mathrm{IoU}(S_i, M_i) \\
&- 2 \operatorname*{median}_{p \in S_i \cap M_i} \lvert D^{T_o}_i(p) - D_i(p) \rvert \Big),
\end{split}
\label{eq:supp_pose_score}
\end{equation}
where $\mathcal{V}$ is the set of views, $M_i$ is the mask of the object, $S_i$ and $D^{T_o}_i$ are the silhouette and the depth of the mesh rendered at $T_o$, and depths are in meters.
A pixel of $S_i$ outside the mask is not counted when the input depth shows a nearer surface there, which is an occluder.

\paragraph{\texttt{fit} (forkable)}
Refines the pose of an object by gradient descent on the RMS distance from the depth points of the object to its mesh, over the translation and, when asked, the rotation.
The scale is not optimized, because this distance does not constrain it.

\begin{figure}[t]
    \centering
    \includegraphics[width=\linewidth]{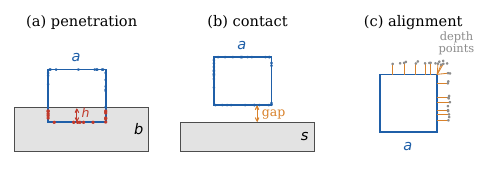}
    \caption{\textbf{The three terms of \texttt{physics}, seen from the side.}
    (a) The points of $a$ inside $b$ (red) and their depth $h$ give the penetration.
    (b) The smallest distance from the points of $a$ to its support $s$ is the contact gap.
    (c) The distances from the depth points of $a$ to its mesh give the alignment.}
    \label{fig:supp_physics}
\end{figure}

\paragraph{\texttt{physics} (forkable)}
Moves a set of objects $\mathcal{O}$ by gradient descent on their translations and optionally rotations, with the other objects and the background parts fixed.
The loss has three terms (\Cref{fig:supp_physics}),
\begin{equation}
\begin{split}
\mathcal{L} = \sum_{a \in \mathcal{O}} \Big( &\lambda_{\mathrm{pen}} \sum_{b} \big( L_{\mathrm{pen}}(a, b) + L_{\mathrm{pen}}(b, a) \big) \\
&+ \lambda_{\mathrm{con}} \sum_{s \in \mathcal{S}_a} L_{\mathrm{con}}(a, s) + \lambda_{\mathrm{align}} L_{\mathrm{align}}(a) \Big),
\end{split}
\label{eq:supp_physics}
\end{equation}
where $b$ runs over the objects and the closed background parts near $a$, $\mathcal{S}_a$ is the support of $a$ that \texttt{contacts} measured, and $\lambda_{\mathrm{pen}} = 10$ and $\lambda_{\mathrm{con}} = \lambda_{\mathrm{align}} = 1$ by default.
Each term is computed on points $P_a$ sampled on the surface of $a$, with more samples near the other mesh of the term.
With $\phi_b$ the signed distance to the mesh of $b$, negative inside, $h_b(x) = \max\big(0, -\phi_b(x)\big)$ the depth of a point inside $b$, and $d$ the unsigned distance,
\begin{align}
L_{\mathrm{pen}}(a, b) &= \operatorname*{mean}_{x \in P_a} h_b(x) + \max_{x \in P_a} h_b(x), \label{eq:supp_pen} \\
L_{\mathrm{con}}(a, s) &= \min_{x \in P_a} d(x, s), \label{eq:supp_con} \\
L_{\mathrm{align}}(a) &= \Big( \frac{1}{|C_a|} \sum_{y \in C_a} d(y, a)^2 \Big)^{1/2}. \label{eq:supp_align}
\end{align}
The penetration $L_{\mathrm{pen}}$ is the depth to which the points of $a$ lie inside $b$, and it is measured in both directions, since when $a$ encloses a smaller $b$, no point of $a$ lies inside $b$, and only the points of $b$ show the penetration.
The contact $L_{\mathrm{con}}$ is the gap between $a$ and its support, which is zero once they touch.
The alignment $L_{\mathrm{align}}$ is the RMS distance from the depth points $C_a$ in the masks of $a$ to its mesh, which keeps the object where the views show it.
The sign of $\phi_b$ is decided by the parity of ray intersections, so it does not depend on the orientation of the faces.

\paragraph{\texttt{record\_pose}}
Records the canonical-to-world transformation of an object, together with the mesh on which it was placed.
The tool refuses a transformation that contains a reflection.

\subsubsection{Texture}

\paragraph{\texttt{trellis2}}
Generates the first maps of an object.
TRELLIS.2~\cite{xiang2026native} takes the masked object in one view and its mesh, and generates the albedo, roughness, metallic, and transparency maps on the UV layout of the mesh.

\begin{figure*}[t]
    \centering
    \includegraphics[width=\textwidth]{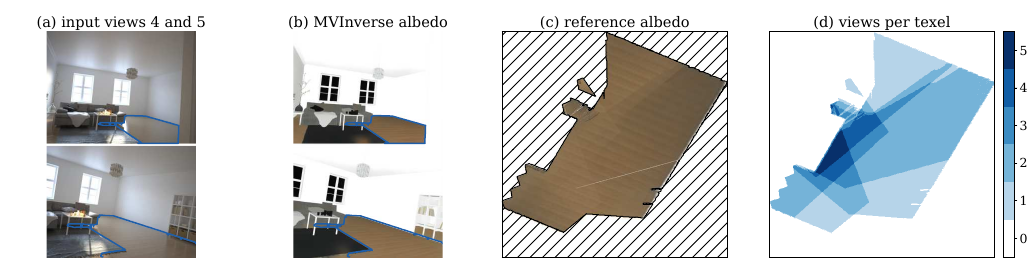}
    \caption{\textbf{\texttt{prepare\_surface} on the floor of a Hypersim scene.}
    (a) The two input views that see the most of the floor, which is outlined where it is the frontmost surface.
    (b) The albedo that MVInverse estimates for these views.
    (c) The reference albedo on the UV layout of the floor, the mean over the views that see each texel; the hatched texels are seen by no view and are later generated by \texttt{fill\_surface\_reference}.
    (d) The number of views that see each texel.}
    \label{fig:supp_prepare_surface}
\end{figure*}

\paragraph{\texttt{prepare\_surface}}
Builds the UV layout of a background part and warps the per-view material maps of \Cref{sec:impl_preprocess} onto it.
The UV layout of a flat part is the rectangle of its plane, and that of any other part is an unwrap.
Let $x_\tau$ be the surface point of a texel $\tau$, $\pi_i$ the projection into view $i$, and $\mathcal{V}_\tau$ the set of views in which the part is the frontmost surface at $\pi_i(x_\tau)$ and no object mask covers this pixel.
The albedo of the texel is the mean over these views,
\begin{equation}
A(\tau) = \frac{1}{|\mathcal{V}_\tau|} \sum_{i \in \mathcal{V}_\tau} \hat{A}_i\big(\pi_i(x_\tau)\big),
\label{eq:supp_reference}
\end{equation}
and the roughness and the metallic maps are computed in the same way (\Cref{fig:supp_prepare_surface}).

\paragraph{\texttt{mask\_surface\_reference}}
Changes which texels of a background part count as seen, $\mathcal{V}_\tau \neq \emptyset$, by operations that remove or add a rectangle, a region, or the mask of an object.
The operations are recorded and applied again whenever \texttt{prepare\_surface} runs.

\paragraph{\texttt{fill\_surface\_reference}}
Completes the maps of a background part.
The seen texels keep their values, and FLUX.1 Fill~\cite{flux2024,labs2025flux1kontextflowmatching} generates the other texels from them and a text prompt, with one pass for each of the albedo, roughness, and metallic maps.

\paragraph{\texttt{select\_region}}
Carries a region that is selected in an input view onto the UV layout of a unit.
For a mask $M$ in view $i$, which comes from SAM~3 or from a file, the region is
\begin{equation}
\mathcal{R} = \big\{ \tau : \pi_i(x_\tau) \in M, \;\; \lvert z_i(x_\tau) - D^{\mathrm{s}}_i\big(\pi_i(x_\tau)\big) \rvert < \epsilon \big\},
\label{eq:supp_region}
\end{equation}
where $z_i(x)$ is the depth of a point $x$ in view $i$, $D^{\mathrm{s}}_i$ is the depth of the scene rendered in view $i$, and $\epsilon$ is a tolerance, so that a texel is in the region only if the view sees it.
A second call adds to a region, subtracts from it, or intersects it, for example with what another view sees.

\paragraph{\texttt{fill\_region}}
Fills a region of a unit from a source that exists: another region of the unit, a blur of the region, or maps that were baked from a Blender material.
On the emission map of a light source, it sets or removes the emission of the region.
The maps before a fill are kept, so that the fill can be undone.

\paragraph{\texttt{export\_material}}
Bakes the Blender material of a unit, which the agent builds from shader nodes or takes from a procedural material, onto the UV maps of the unit.

\paragraph{\texttt{fit}}
Suggests the material values of a unit by differentiable rendering in Mitsuba~3~\cite{Mitsuba3}, with the geometry and the lighting fixed.
For each part $r$ of the unit and each map $m$ among albedo, roughness, metallic, and transparency, it fits a gain $a$ and an offset $b$, which keep the detail of the map,
\begin{equation}
\min_{\{a_{r,m},\, b_{r,m}\}} \sum_{i} \sum_{p \in \mathcal{P}_i} \big\lVert g\big(\mathcal{I}_i(\{a_{r,m}\, m + b_{r,m}\})(p)\big) - I_i(p) \big\rVert^2,
\label{eq:supp_fit}
\end{equation}
where $\mathcal{I}_i$ is the image rendered in view $i$, $g$ clips it to one and encodes it in sRGB as the input views are, and $\mathcal{P}_i$ is the set of pixels at which the unit is the frontmost surface, the rendered depth agrees with the depth map, and the masks agree.
The tool returns the fitted values and the error before and after, and writes nothing.

\begin{figure}[t]
    \centering
    \includegraphics[width=\linewidth]{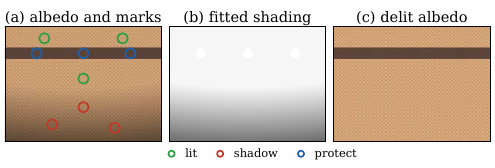}
    \caption{\textbf{Schematic of \texttt{delight\_region}.}
    (a) An albedo with a shadow baked in toward the bottom, and the marks of the agent: lit and in shadow on one material, and protected on a painted stripe.
    (b) The shading fitted to the marks over the ambient occlusion, the normal, and the position of the unit.
    (c) The albedo divided by the shading, in which the stripe keeps its color.}
    \label{fig:supp_delight_region}
\end{figure}

\paragraph{\texttt{delight\_region} (forkable)}
Removes shading from the albedo of a unit.
The agent marks, in an input view, points of one material that are lit and points that are in shadow, and points to protect.
The tool fits a smooth shading over the ambient occlusion, the normals, and the positions of the unit that brings the marked points to one brightness, and divides the albedo by it.
The result is kept only if the albedo is less correlated with the fitted shading than before (\Cref{fig:supp_delight_region}).

\begin{figure}[t]
    \centering
    \includegraphics[width=\linewidth]{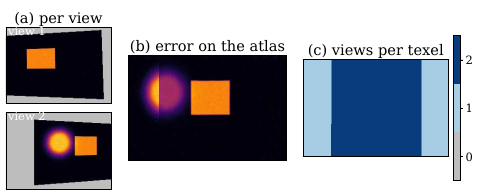}
    \caption{\textbf{Schematic of \texttt{error\_to\_uv} on a wall seen by two views.}
    (a) The difference between the render and the input view, from 0 (black) to 0.25 (yellow); the picture is too dark in both views, and a glare appears in view~2 only.
    (b) The difference carried to the UV layout and averaged per texel, so the glare is halved where view~1 also sees the wall.
    (c) The number of views that see each texel.}
    \label{fig:supp_error_to_uv}
\end{figure}

\paragraph{\texttt{error\_to\_uv} (forkable)}
Carries the difference between the render and the input view, for every view that sees a unit, onto the UV layout of the unit and averages it per texel (\Cref{fig:supp_error_to_uv}).

\begin{figure}[t]
    \centering
    \includegraphics[width=\linewidth]{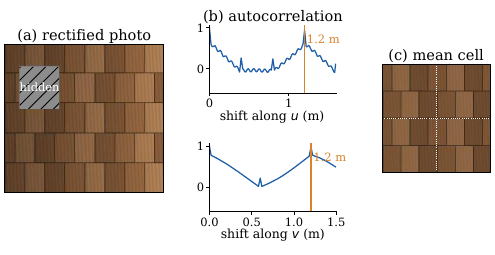}
    \caption{\textbf{Schematic of \texttt{read\_period}.}
    (a) The plane of a floor rectified from one view, with planks of three colors, shading, and a region hidden by an object.
    (b) The autocorrelation of the pattern after the shading is divided out, along each axis of the plane, with the period marked.
    (c) The mean cell, averaged over every period and tiled $2 \times 2$, which shows no seam when the period is right.}
    \label{fig:supp_read_period}
\end{figure}

\paragraph{\texttt{read\_period} (forkable)}
Measures the repeat of a pattern on a background part.
It rectifies the plane of the part from one input view and takes the period along each of its two axes from the peaks of the autocorrelation, together with the mean cell of the pattern (\Cref{fig:supp_read_period}).

\begin{figure}[t]
    \centering
    \includegraphics[width=\linewidth]{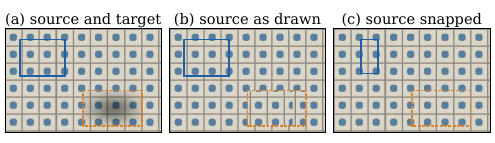}
    \caption{\textbf{Schematic of \texttt{snap\_to\_period}.}
    (a) A stain to cover (dashed) and a clean source drawn by eye (solid) on a tiled wall.
    (b) Copying the drawn source, which is not a whole number of tiles, leaves seams inside the target and shifts the pattern against the tiles around it.
    (c) The source snapped to whole periods, in phase with the target, continues the pattern.}
    \label{fig:supp_snap_to_period}
\end{figure}

\paragraph{\texttt{snap\_to\_period} (forkable)}
Aligns the source and the target of a fill from another region to whole periods of the pattern, so that the copied pattern continues without a seam (\Cref{fig:supp_snap_to_period}).

\begin{figure}[t]
    \centering
    \includegraphics[width=\linewidth]{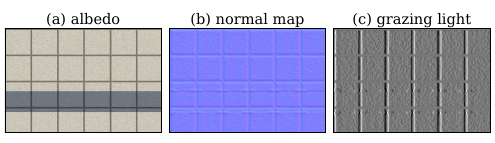}
    \caption{\textbf{Schematic of \texttt{relief}.}
    (a) An albedo of tiles with grout, fine grain, and a painted band.
    (b) The normal map computed from it: the grout becomes grooves, while the band, wider than the window of the base, adds no relief inside it.
    (c) The normal map under a light grazing from the left.}
    \label{fig:supp_relief}
\end{figure}

\paragraph{\texttt{relief} (forkable)}
Computes the normal map of a background part from the fine detail of its albedo, with darker texels taken as deeper (\Cref{fig:supp_relief}).

\subsubsection{Lighting}

\paragraph{\texttt{add\_light\_source}}
Makes a unit a light source.
Its emission map is set to one on every texel of the unit, and the agent then removes the emission of the texels that do not emit with \texttt{fill\_region}.
Light sources of one group share one intensity.

\paragraph{\texttt{remove\_light\_source}}
Removes a unit from the light sources.

\begin{figure}[t]
    \centering
    \includegraphics[width=\linewidth]{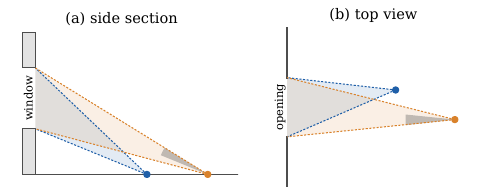}
    \caption{\textbf{Schematic of \texttt{sun\_direction\_from\_patch}.}
    From each of two sunlit points on the floor, the sun lies in the cone toward the window: (a) its elevation is between the rays to the sill and to the head, and (b) its azimuth between the rays to the two jambs.
    The grey wedges are the intersection of the two cones, of which the tool returns the middle.}
    \label{fig:supp_sun_patch}
\end{figure}

\paragraph{\texttt{sun\_direction\_from\_patch}}
Measures the direction of the sun from sunlit points and the opening that the light passes.
The agent selects points $p_k$ in a view, which are back-projected to $x_k$.
The direction to the sun from $x_k$ lies in the cone of directions toward the outline $O$ of the opening, so the direction is in the intersection
\begin{equation}
\bigcap_{k} \Big\{ \frac{o - x_k}{\lVert o - x_k \rVert} : o \in O \Big\},
\label{eq:supp_sun}
\end{equation}
and the tool returns the middle of this intersection with its range of elevation and azimuth (\Cref{fig:supp_sun_patch}).

\begin{figure}[t]
    \centering
    \includegraphics[width=\linewidth]{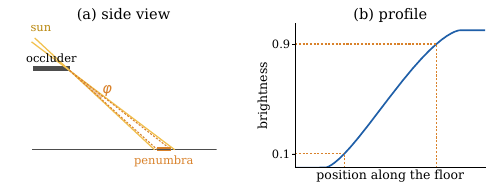}
    \caption{\textbf{Schematic of \texttt{sun\_sharpness\_from\_shadow}}, with the angular diameter of the sun exaggerated to $6^\circ$.
    (a) The rays from the two rims of the sun past the edge of an occluder bound the penumbra on the floor.
    (b) The brightness across it is the visible share of the sun; its 10\% to 90\% transition, seen from the edge, spans the angle $\varphi$, and the diameter is $\varphi / 0.687$.}
    \label{fig:supp_sun_shadow}
\end{figure}

\paragraph{\texttt{sun\_sharpness\_from\_shadow}}
Measures the angular diameter of the sun from a shadow edge.
The agent draws a line across the edge, and the tool finds the occluder that casts the shadow and the angle $\varphi$ under which the 10\% to 90\% transition of the brightness is seen from the occluder.
The angular diameter is $\varphi / 0.687$, since this transition spans 68.7\% of the diameter of a uniform disk (\Cref{fig:supp_sun_shadow}).

\begin{figure}[t]
    \centering
    \includegraphics[width=\linewidth]{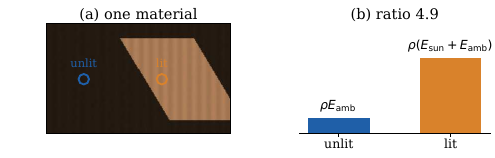}
    \caption{\textbf{Schematic of \texttt{read\_sun\_contrast}.}
    (a) A sunlit and an unlit pixel of one material.
    (b) Their linear brightness is $\rho (E_{\mathrm{sun}} + E_{\mathrm{amb}})$ and $\rho E_{\mathrm{amb}}$, so their ratio does not depend on the albedo $\rho$.}
    \label{fig:supp_sun_contrast}
\end{figure}

\paragraph{\texttt{read\_sun\_contrast}}
Returns the ratio of the brightness of a sunlit pixel and a pixel in shadow of the same material, in which the albedo cancels.
The ratio relates the irradiance of the sun to that of the rest of the lighting (\Cref{fig:supp_sun_contrast}).

\paragraph{\texttt{fit\_sun\_direction}}
Refines the direction of the sun by differentiable rendering in Mitsuba~3 against the input views that show a sunlit patch, with the rest of the lighting fixed.

\paragraph{\texttt{record\_sun}}
Records the direction, the angular diameter, and the irradiance of the sun, or that the scene has no sun.

\paragraph{\texttt{estimate\_hdri}}
Estimates the environment map by sampling a diffusion prior over outdoor environment maps~\cite{lyu2023dpi}.
Each denoising step is guided by the gradient of the re-rendering error of the input views, with the geometry, the materials, the light sources, and the sun fixed.
A sample $x \in [0, 1]^{256 \times 256 \times 3}$ is mapped to radiance by
\begin{equation}
L_{\mathrm{env}} = \alpha \left( x / \beta \right)^{\gamma},
\label{eq:supp_env}
\end{equation}
with $\alpha = 1$, $\beta = 0.5$, and $\gamma = 2.2$ by default.
The radiance of this map is therefore at most $4.6$, far below that of the sun, which is why the sun is a separate directional light.

\paragraph{\texttt{solve\_program} (forkable)}
Suggests the intensities of all lights, with the geometry and the materials fixed.
A light $k$ is a light source or a group of them, the environment map, or the sun.
Since light transport is linear in the intensity of each light, an input view is a weighted sum of basis images~\cite{dorsey1995interactive},
\begin{equation}
I_i \approx g\Big( \sum_{k} c_k B_{k,i} \Big), \qquad c_k \geq 0,
\label{eq:supp_light}
\end{equation}
where $B_{k,i}$ is view $i$ rendered with light $k$ alone at unit intensity, and $g$ is as in \Cref{eq:supp_fit}.
The intensities $c_k$, one per color channel for a light source, are first fitted by non-negative least squares on the pixels that are not clipped, and then refined jointly with the clipping and the sRGB encoding.
The tool writes the intensities and returns the reconstruction and its error map for each view.

\paragraph{\texttt{basis\_render} (forkable)}
Renders the basis images $B_{k,i}$ of \Cref{eq:supp_light} in Blender, and is changed together with \texttt{solve\_program}.

\subsection{Verification}
\label{sec:impl_verification}

Claude Code can run a program at fixed events of a session, which it calls hooks.
The verification module is the code that we run at four of these events, outside the context of every agent.
(i) When the planner dispatches a stage, the dispatch is refused if the input of the stage is missing from the scene, for example Lighting before an object is placed and textured.
(ii) When a stage agent tries to return, the return is refused with the list of the incomplete units, until every unit of the stage is complete or the time limit of the stage has passed.
(iii) After the stage agent has returned, the module measures the scene and adds the verification report to what the planner reads.
(iv) When the planner tries to end the run, the end is refused until the stop criterion holds.

\paragraph{Completeness check and time limit}
A stage is complete by the condition of \Cref{tab:supp_stage_skills}, which the module checks on the files of the scene.
\Cref{tab:supp_time_limits} gives the time limit of a stage agent.
Once it has passed, every tool call of the agent is refused, so the agent returns with its report, and the module tells the planner which units are still incomplete.

\begin{table}[t]
\centering
\small
\begin{tabular}{@{}l l@{}}
\toprule
Stage & Time limit \\
\midrule
Object-3D & 60 min \\
Background & 30 min \\
Transformation & 10 min per object \\
Texture & 10 min per unit \\
Lighting & 30 min $+$ 10 min per light source \\
\bottomrule
\end{tabular}
\caption{\textbf{Time limit of a stage agent.} The limit holds for each dispatch of the stage. A unit is an object or a background part.}
\label{tab:supp_time_limits}
\end{table}

\begin{figure}[t]
    \centering
    \includegraphics[width=\linewidth]{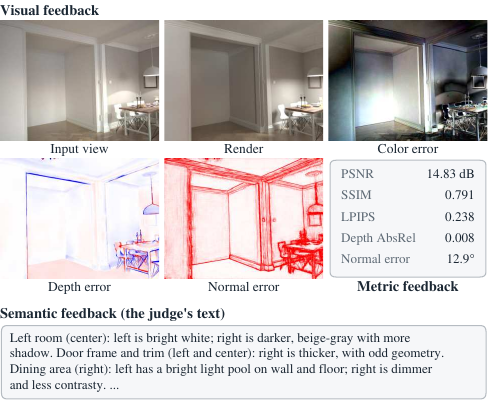}
    \caption{\textbf{The verification report for one input view.}
    The verification module renders the scene from the camera of the input view and reports the render with the error maps of its color, depth, and normals, the same errors as metrics, where the depth and the normals are compared with the estimated maps, and the text of the judge, which sees the input view beside the render.
    The example is one view of a Hypersim scene in the first report of its run, and the text of the judge is shortened.}
    \label{fig:supp_verification}
    \end{figure}

\begin{figure*}[t]
\centering
\includegraphics[width=\textwidth]{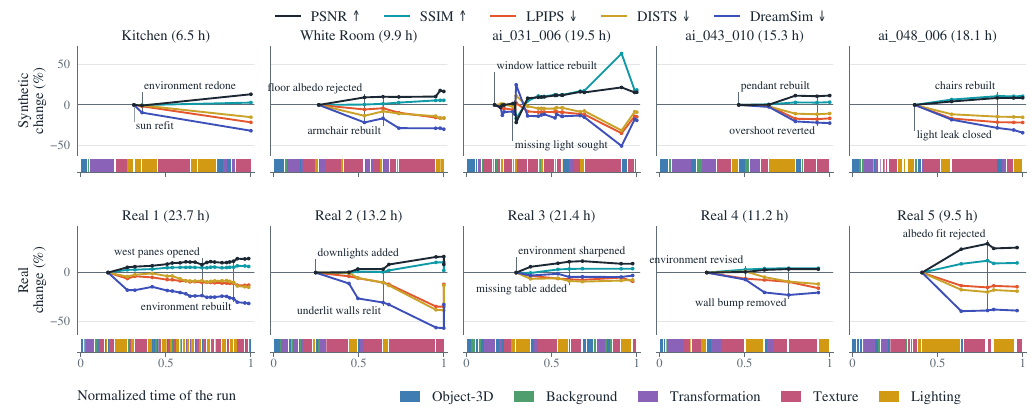}
\caption{\textbf{Verification feedback over the runs of all ten scenes.} As in \Cref{fig:progress}: each panel is one run, with the synthetic scenes on top and the real scenes at the bottom, its length in hours in the title, and time normalized by that length. The lines show the change of PSNR, SSIM, LPIPS, DISTS, and DreamSim on the input views since the first verification report, in percent, and the strip below shows which stage agent is running at each time. A label states what the planner decided after the marked report.}
\label{fig:supp_progress}
\end{figure*}

\paragraph{Verification report}
The module measures the scene on the input views.
Once the three geometry stages are complete, it rasterizes the meshes at every input view and compares the depth and the normals with the input maps of \Cref{sec:impl_preprocess}, by the absolute relative error, the RMSE, and $\delta_1$ of the depth, and by the mean and median angular error of the normals and the share of pixels below $11.25^\circ$.
Once all five stages are complete, it renders every input view in Cycles and compares the render with the input view by PSNR, SSIM, and LPIPS.
The report gives the mean of each metric over the views, its value in the report before, and, for every view, the metrics, the render, and the error map.
When the image metrics miss a threshold of the stop criterion, the report also holds the judge's description of every view.
The judge is a separate process that has no tools and no history of the run.
\Cref{fig:supp_verification} shows the verification report for one input view, and \Cref{fig:supp_progress} reports over the runs of all ten scenes.

\paragraph{Stop criterion}
We set a threshold for each of PSNR, SSIM, and LPIPS by hand.
The planner cannot end the run until every stage is complete and the means of the three metrics over the input views reach these thresholds.

\paragraph{Estimates as initialization}
One source of ambiguity is that the estimates the agents work from can be wrong: the cameras and depth maps of VGGT-$\Omega$, the scale of MoGe-2, the material maps of MVInverse, the masks of SAM~3, the meshes and maps of the generators.
All estimates are references for the agents to work on.
Accordingly, the system prompts instruct the planner to judge the reconstructed scene against the photographs, and the texture agent to start each unit from a first material and then fix what is wrong (\Cref{fig:supp_prompt_planner,fig:supp_prompt_texture}).
Artisan3D has no separate module for these errors and does not model their uncertainty.
The conditions that stop the planner are dependent on the image metrics (PSNR, SSIM, and LPIPS).
How to handle a disagreement with an estimate is left to the agents, with the tools and the case-skills that we provide.

\subsection{File System}
\label{sec:impl_files}

The session runs in a file-system sandbox.
It can read only the directory of the run, our code, and the model weights, so no agent can open a test view or the dataset of a scene.
Code that an agent writes can write only into the directory of the run, so the tools, the skills, and the verification code do not change during a run.

\section{Experiment Details}
\label{sec:experiment_detail}

\subsection{Data}
\label{sec:supp_data}

\Cref{tab:supp_scenes} lists the ten scenes with their input and test views.
Every method receives the same input views, each with its camera and depth from VGGT-$\Omega$~\cite{wang2026vggtomega}, scaled by MoGe-2~\cite{wang2026moge} (\Cref{sec:impl_preprocess}).
No agent and no part of the system can read a test view.

\begin{table}[t]
    \centering
    \small
    \setlength{\tabcolsep}{4pt}
    \resizebox{\linewidth}{!}{%
    \begin{tabular}{l l c c c}
    \toprule
    scene & source & resolution & input views & test views \\
    \midrule
    Kitchen & Bitterli, relit & $1280\times640$ & 10 & 10 \\
    White Room & Bitterli, relit & $960\times720$ & 10 & 10 \\
    ai\_031\_006 & Hypersim & $1024\times768$ & 10 & 90 \\
    ai\_043\_010 & Hypersim & $1024\times768$ & 10 & 90 \\
    ai\_048\_006 & Hypersim & $1024\times768$ & 10 & 89 \\
    \midrule
    Real 1 & iPhone 15 Pro, video & $576\times1024$ & 20 & 10 \\
    Real 2 & iPhone 12, video & $576\times1024$ & 20 & 10 \\
    Real 3 & iPhone 15 Pro, video & $576\times1024$ & 20 & 10 \\
    Real 4 & OnePlus 13R, photos & $768\times1024$ & 11 & 14 \\
    Real 5 & OnePlus 13R, photos & $768\times1024$ & 14 & 10 \\
    \bottomrule
    \end{tabular}}
    \caption{\textbf{The ten scenes.} The resolution is width by height.}
    \label{tab:supp_scenes}
    \end{table}

\paragraph{Hypersim}
We take three scenes of Hypersim~\cite{roberts2021hypersim}, each with the 100 tone-mapped frames of one camera trajectory.
Ten frames are the input views and the other frames are the test views.
For ai\_031\_006 the input views are every tenth frame, and for the other two scenes the ten frames that together see the most of the room's surface.
Hypersim provides depth, normals, cameras, and the diffuse reflectance of every frame, which we use as the ground truth of the geometry and the albedo, but no scene file that can be edited.
The three scenes are in the training split of Hypersim, on which MVInverse~\cite{wu2026mvinverse}, used in our preprocessing, and RGB$\leftrightarrow$X~\cite{zeng2024rgbx}, used by IIF and IRIS, are trained.

\paragraph{Bitterli}
The Kitchen and the White Room are scenes of Bitterli~\cite{bitterli2016resources} in the versions of FIPT~\cite{wu2023fipt}, which light them with an emitting panel behind the window.
The Kitchen and the White Room are ``Country-Kitchen Cycles''~\cite{jayartist2012kitchen} and ``The White Room Cycles''~\cite{jayartist2012whiteroom} by Jay-Artist, both licensed under CC BY 3.0.
We convert both to Blender and replace the panel by an environment map with a sun that shines in through the window, so that the outdoor light is that of a real sky.
The environment map is Spaichingen Hill from Poly Haven~\cite{polyhaven}, scaled to the median brightness of the frames of FIPT.
For the Kitchen, the 10 input views are chosen greedily so that they cover the most surface and the most materials of the scene.
We render them and the 15 validation views of FIPT in Cycles with 2048 samples per pixel and denoising, and use as test views the 10 validation views whose cameras VGGT-$\Omega$ estimates best.
For the White Room, we render 20 views at the cameras of FIPT, 10 input and 10 test views.
Both scene files give the ground truth of every material map, every emitter, and the outdoor light.

\paragraph{Real captures}
We capture five rooms, Real 1 and Real 3 as videos with an iPhone 15 Pro, Real 2 as a video with an iPhone 12, and Real 4 and Real 5 as photos with a OnePlus 13R.
From a video we take the sharpest of every three frames, estimate their cameras with a first pass of VGGT-$\Omega$, and choose 20 input views greedily so that they cover the most surface.
The 10 test views are frames away from the input views in time and in pose, and the input views see at least 90\% of their surface.
The phones change exposure and white balance between frames, so we correct each view with a per-view bilateral grid following BilaRF~\cite{wang2024bilateral}, fitted without a radiance field so that the same surface point has the same color in every view, and encode all views with one exposure.

\subsection{Baselines}
\label{sec:supp_baselines_setup}

Every baseline receives the input views of \Cref{sec:supp_data} with the same cameras and depth as Artisan3D, and none of them can read a test view.
All experiments are conducted on NVIDIA RTX A6000 GPUs.

\paragraph{IRIS}
IRIS~\cite{lin2025iris} optimizes the materials and the emitters of a given mesh against the input views.
We give it the final mesh of Artisan3D, the input views with their cameras, and the albedo that RGB$\leftrightarrow$X~\cite{zeng2024rgbx} predicts for these views as its albedo prior, in place of IRISFormer.
IRIS does not model environment light and marks as emitters only the triangles that are saturated in the input views.
We therefore place a grid of 10\,cm cells 5\,cm behind each window opening, so that the outdoor light can become emitters on this grid.
An epoch of IRIS is a pass over the pixels of the input views, and our scenes have 10 to 20 views where the released setting has about 200.
We therefore train its three stages for 16, 8, and 5 epochs instead of 3, 2, and 1.
On Real 3, its emitter stage diverges, so IRIS has no result on this scene.

\paragraph{IIF}
IIF~\cite{kocsis2026intrinsic} fuses the per-view materials that RGB$\leftrightarrow$X predicts into the materials of a given mesh by optimization, and then fits emitters on the mesh and a $16\times32$ environment map.
We give it the same mesh as IRIS and, as its segmentation, the mesh rasterized at the input views with one id per room part and per object.
We run its released pipeline, except that the light fitting runs ten times longer at a constant learning rate, since our scenes have fewer views.

\paragraph{LiteReality-Agent}
LiteReality-Agent~\cite{huang2026literealityagent} builds a room from a RoomPlan scan, which requires LiDAR.
We replace the scan with the walls, doors, and windows that SpatialLM~\cite{SpatialLM} estimates and the object boxes that UniDet3D~\cite{kolodiazhnyi2025unidet3d} detects, both on the point cloud of the input views.
We keep the boxes with a score of at least 0.5 after a class-agnostic non-maximum suppression at a 3D IoU of 0.25.
On Real 1, the first layout that SpatialLM samples is empty, so we sample it once more.
LiteReality-Agent continues only from a layout without errors, which an estimated layout does not reach, so we let it continue past this check, with its check and repair unchanged.
Its reference images are generated with FLUX.2 [klein]~\cite{flux-2-2025} in place of gpt-image-2~\cite{openai2026gptimage2}, with its prompts unchanged.
Every agent whose model can be set uses Claude Opus 5.5 at high effort, and the two that are fixed in its code are kept as released.
A run ends at its acceptance check or when its repair limit is reached, with the limits as released, and we score the room that it has then.

\paragraph{Claude + BlenderMCP}
This baseline is Claude Code~\cite{anthropic2025claudecode} with Claude Opus 5.5 at high effort, the BlenderMCP tools~\cite{ahuja2025blendermcp}, and a shell, without our tools, skills, or verification.
It works in a folder that holds the input views with their cameras, depth maps, and normal maps, and the task of \Cref{fig:task}.
The task asks for the same output as ours: separate objects and room parts, PBR texture maps, emissive light sources, and an environment map or a sun.
We render the Blender scene that it saves at our cameras with the same settings as our scenes.

\begin{figure*}[t]
{\centering\scriptsize\ttfamily
\begin{minipage}{83\fontcharwd\font`m}
\begin{verbatim}
# Task

Reconstruct a photorealistic indoor scene from the posed views in `input/`.

You work in Blender through the Blender MCP tools, plus a shell in this folder.
This folder is all you have: the inputs, and `output/` for your results.

## Input

`input/inputs.json` lists the 10 views and every file's meaning. In short:

- `input/rgb/` -- the photographs: 8-bit LDR sRGB, tone-mapped.
- `input/depth/` -- planar depth in meters (`.npy` and the same values as `.exr`).
- `input/normal/` -- world-space unit normals (`.npy` and `.exr`).
- Per view: camera-to-world matrix (OpenGL axes, same as a Blender camera's
  `matrix_world`) and the horizontal field of view.

The world is metric, z-up, with the floor at z = 0. Poses, depth and normals are
estimates from the images, not ground truth.

numpy is not installed. Blender reads the `.exr` files directly
(`bpy.data.images.load`, float pixels; Blender stores rows bottom-up).

## What to deliver

Everything in the input's world frame, at metric scale.

1. **Objects, separated from the room.** Every movable object (furniture,
   lamps, decor) is its own watertight mesh, in collection `Objects`, named
   `<label>_<n>`. Objects rest on their supports and do not interpenetrate.
2. **Room shell.** Floor, walls, ceiling, windows and doors as separate meshes
   in collection `Room`, not merged with the objects.
3. **PBR materials.** Principled BSDF with texture maps (base color, roughness,
   metallic, normal) for every object and room surface. The base color is the
   surface's own reflectance: no shading, shadows or highlights baked into it.
4. **Lighting.** Every light fixture is a mesh with an emissive material at
   its real place. Daylight through windows comes from an HDR environment map
   (world shader) and/or a sun light. The scene's lighting comes from these
   sources, not from a uniform ambient term.
5. **Cameras.** The 10 input cameras, in collection `Cameras`, named like the
   views (`frame.0000` ...).

Write to `output/`:

- `output/scene.blend` -- the full scene, with Cycles render settings you chose.
  Textures and environment maps packed into the file or stored under `output/`.
- `output/objects.json` -- one entry per object: name, label, collection.
- `output/renders/frame.000k.png` -- a Cycles render from each input camera, at
  the input resolution.

## How it is judged

`output/scene.blend` is rendered as-is, with its own render settings, from the
input cameras and from other cameras of the same capture. The renders are
compared to the photographs. The objects are also dropped under gravity in a
physics simulator, and the materials are checked under new lighting.

## Rules

- Work only inside this folder.
- When you are done, write `output/NOTES.md`: what you built and what you
  know is wrong or missing.
\end{verbatim}
\end{minipage}\par}
\caption{\textbf{The task given to Claude + BlenderMCP}, shown for a Hypersim scene. For the other scenes, only the number of views and the description of the images differ.}
\label{fig:task}
\end{figure*}

\subsection{Disambiguation}
\label{sec:supp_disambiguation}

\begin{figure}[t]
\centering
\includegraphics[width=\columnwidth]{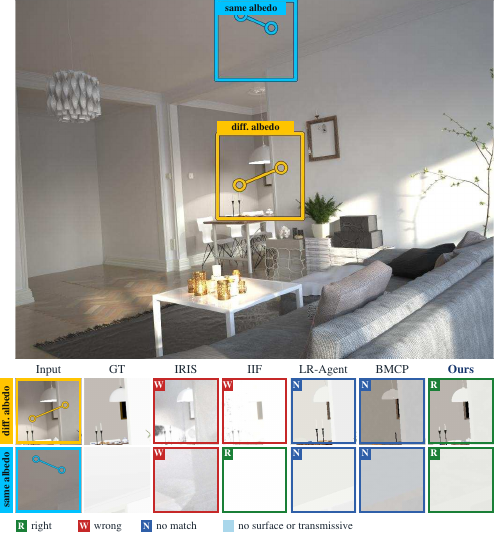}
\caption{\textbf{Patches.} Two points of the same color in the input image, joined by a line, whose albedos differ or are equal in the ground truth. Panels show the albedo. The input view on top marks each case in its color, with its points and the square of its zoom-in. Below, each row zooms into one case: the input, the ground truth, and each method, tagged with its outcome on the case: right (R), wrong (W), or no match with the input image (N).}
\label{fig:supp_cases_patches}
\end{figure}

\begin{figure}[t]
\centering
\includegraphics[width=\columnwidth]{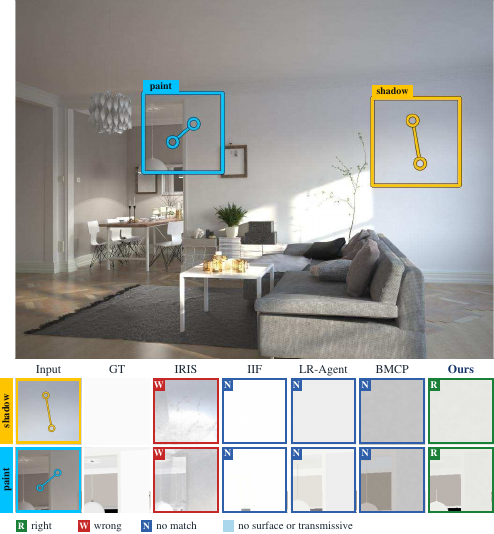}
\caption{\textbf{Edges.} Two nearby points across a brightness step, joined by a line, where the step is a cast shadow or paint. Panels show the albedo. The input view on top marks each case in its color, with its points and the square of its zoom-in. Below, each row zooms into one case: the input, the ground truth, and each method, tagged with its outcome on the case: right (R), wrong (W), or no match with the input image (N).}
\label{fig:supp_cases_edges}
\end{figure}

\begin{figure}[t]
\centering
\includegraphics[width=\columnwidth]{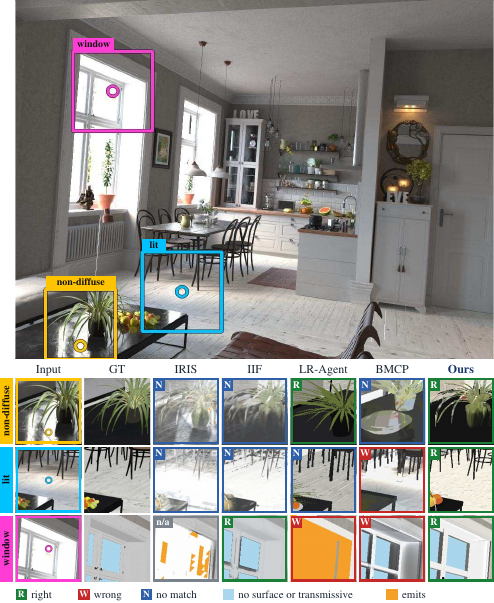}
\caption{\textbf{Bright spots.} A near-white point that is a highlight or a light source, a diffuse surface in strong light, or the outside seen through a window. Panels show the albedo, with emitting surfaces filled. The input view on top marks each case in its color, with its points and the square of its zoom-in. Below, each row zooms into one case: the input, the ground truth, and each method, tagged with its outcome on the case: right (R), wrong (W), or no match with the input image (N).}
\label{fig:supp_cases_spots}
\end{figure}

\begin{figure}[t]
\centering
\includegraphics[width=\columnwidth]{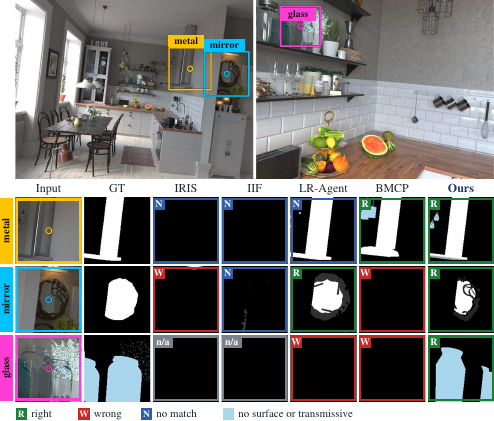}
\caption{\textbf{Materials.} A point on metal, a mirror, or glass that has the color of a diffuse point in the same view. The glass case is from a second view of the same scene. Panels show metallic, from black at 0 to white at 1, with transmissive surfaces filled. The input views on top mark each case in its color, with its points and the square of its zoom-in. Below, each row zooms into one case: the input, the ground truth, and each method, tagged with its outcome on the case: right (R), wrong (W), or no match with the input image (N).}
\label{fig:supp_cases_materials}
\end{figure}

An ambiguity is a set of points that look alike in an input image but have different causes in the ground truth.
We measure it in three steps on every test view of the five synthetic scenes: (1) we select the points in the input image, (2) label each set by its cause in the ground truth, and (3) test whether each method assigns the same cause at the same points.
\Cref{tab:supp_cases} gives the rules of the ten cases, and \Cref{fig:supp_cases_patches,fig:supp_cases_edges,fig:supp_cases_spots,fig:supp_cases_materials} show one case of each with the result of every method.

\begin{table*}[t]
\centering
\small
\setlength{\tabcolsep}{4pt}
\renewcommand{\arraystretch}{1.1}
\resizebox{\linewidth}{!}{%
\begin{tabular}{@{}l l l l l@{}}
\toprule
group & selected in the input image & case & ground truth & right when, in the method \\
\midrule
\multirow{2}{*}{patches} & \multirow{2}{*}{\begin{tabular}[t]{@{}l@{}}two points at least 48\,px apart,\\ every channel within 10\%\end{tabular}}
  & different albedo & albedos differ by at least $1.5\times$ & albedos differ by more than 10\%, in the same direction \\
& & same albedo & albedos within 5\% & albedos within 10\% \\
\midrule
\multirow{2}{*}{edges} & \multirow{2}{*}{\begin{tabular}[t]{@{}l@{}}two points 24--96\,px apart on one surface,\\ brightness differs by at least $1.5\times$\end{tabular}}
  & shadow & albedos within 5\%, diffuse illumination differs by at least $1.5\times$ & albedos within 10\% \\
& & paint & albedos differ by at least $1.5\times$, diffuse illumination within 15\% & albedos differ by more than 10\%, in the same direction \\
\midrule
\multirow{3}{*}{bright spots} & \multirow{3}{*}{\begin{tabular}[t]{@{}l@{}}one point with a luminance\\ of at least 0.8\end{tabular}}
  & non-diffuse & non-diffuse term at least 50\% of the image & non-diffuse term at least 50\% of its render, albedo not raised \\
& & lit & non-diffuse term below 20\% of the image & non-diffuse term below 50\% of its render, albedo not raised \\
& & window & the outside, seen through an opening & no surface or transmission at least 0.5, and no emission \\
\midrule
\multirow{3}{*}{materials} & \multirow{3}{*}{\begin{tabular}[t]{@{}l@{}}a point on a special surface and a diffuse\\ point of the same color, 48\,px apart\end{tabular}}
  & metal & metal & metallic at least 0.5 \\
& & mirror & mirror & metallic at least 0.5 and roughness at most 0.3 \\
& & glass & glass & transmission at least 0.5 \\
\bottomrule
\end{tabular}}
\caption{\textbf{The ten cases of \Cref{tab:regions}.} Each case is selected in the input image at a test view, labeled by the ground truth, and judged on the materials and lighting of each method at the same points. A method's albedo is its base color times one minus its metallic and one minus its transmission. An albedo is not raised when it is within 10\% of the method's albedo on a darker part of the same surface that has the same ground-truth albedo. A materials case is judged at the point on the special surface alone.}
\label{tab:supp_cases}
\end{table*}

\paragraph{Patches and edges}
A pair of points tests whether a method separates albedo from shading where the image cannot.
Two patches have the same color, so a method must find from the rest of the scene whether their albedos differ.
Two points across an edge differ in brightness, so a method must decide whether the step is a cast shadow, which leaves the albedo equal, or paint, which changes it.
Following WHDR~\cite{bell2014intrinsic}, two albedos are equal when they are within 10\%, and the ground truth decides which answer is right.
A step that is partly a shadow and partly paint is left out.

\paragraph{Bright spots}
A near-white point can be a highlight or a visible light source, a diffuse surface in strong light, or the outside seen through a window.
For the ground truth and for each method's own render, we split the image into the albedo times the diffuse illumination and a non-diffuse term.
A method is right when the same term as in the ground truth carries the spot, and when its albedo at the spot is not raised against a darker part of the same surface, so that the brightness is not baked into the albedo.
A lit spot is kept only where such a darker part exists, since without one a raised albedo cannot be told from light.
A non-diffuse spot is kept without one, since a light source is bright all over, and where the method itself emits at the spot, its albedo is not read.
The non-diffuse term holds specular reflection and emitted light together, because the Hypersim labels cannot distinguish a highlight from an emissive surface.
A window is right when the method shows the outside there, as an opening or a transmissive surface, and does not make it emit.

\paragraph{Materials}
A point on metal, a mirror, or glass that has the color of a diffuse point in the same view tests whether a method gives the surface its special material.
The diffuse point only selects the case, which is judged at the special point alone.

\paragraph{Points}
A point is valid only when one object fills its 8\,px neighborhood and the image and the ground-truth albedo change little within it, since the test cameras are a few pixels off.
Every image is smoothed by a $5\times5$ median and a $5\times5$ box filter before it is read, for the ground truth and for every method.
We draw at most 30 cases per case type and view, spread over the view by a grid, and count each place in a scene, a cell of 0.25\,m, once.

\paragraph{Render match}
An ambiguity exists for a method only where its render reproduces the input image, so a case counts for a method when its render at the test view matches the input image at the points of the case, with every color channel within 30\% of the larger value.
A case is right when it matches and the cause holds, wrong when it matches and the cause does not hold, and unmatched otherwise.
The cause is read at the points whatever surface the method shows there.
\Cref{tab:regions} reports the share right among the matched cases.

\paragraph{Labels of windows and materials}
The two Bitterli scenes come with their scene files, so their metal, glass, and windows are exact for every pixel.
Hypersim has no ground-truth metallic or transmission.
Its mirrors and windows are semantic classes, and its glass is a list of objects that we select by hand, and all of them include frames, handles, and lids.
A Hypersim point therefore counts as a window, mirror, or glass case only where the ground truth has no diffuse term: its diffuse reflectance is below 0.02 and the non-diffuse term carries at least half of the image.
This keeps the pane of a mirror or a window and leaves out its frame.
For metal, the Hypersim scene files name the material of every object.
A point counts as metal when this name is a metal (metal, chrome, or gold), the non-diffuse term carries at least half of the image, and the diffuse reflectance is below 0.05.
These label rules were fixed on the ground truth before any method was measured with them.

\subsection{Comparison with the Ground Truth}
\label{sec:supp_scene_gt}

We align each method to the ground truth by a similarity transform between its input cameras and the ground-truth ones.
Each number in \Cref{tab:scene_gt} is averaged over the scenes.
That is all five for geometry and shading, and the two Bitterli scenes for the other columns.
IRIS and IIF use our mesh, so they have no geometry of their own.

\paragraph{Geometry}
We rasterize each method's meshes at every test view of the five synthetic scenes and compare the depth and the normals with the ground truth.
The ground truth of Hypersim is its position and normal maps, from which we take the planar depth, and that of the Bitterli scenes is their mesh rasterized at the same cameras.
Over the pixels where both have a surface, we report the absolute relative depth error (AbsRel), the share of pixels whose depth ratio is within 1.25 ($\delta_1$), and the mean angular error of the normals in degrees.

\paragraph{Materials}
Materials are measured on the Kitchen and the White Room, whose scene assets give the material at every surface.
Each reconstructed object is matched to the ground-truth objects that it reconstructs.
A ground-truth object belongs to the reconstructed object that most of its surface is nearest to, and we correct this matching by hand where it fails.
On each reconstructed object we sample 1000 points, read the method's material there, and compare it with the ground-truth material at the nearest point of the matched ground truth.
For IRIS and IIF, we read their final material model at the points of our objects.
A method's albedo $\mathbf{a}$ is computed in linear color from its base color $\mathbf{b}$, metallic $m$, and transmission $t$:
\begin{equation}
\mathbf{a} = \mathbf{b}\,(1-m)\,(1-t).
\label{eq:supp_albedo}
\end{equation}
The error is the absolute difference, averaged over each method's surface with every point weighted by the area it stands for, separately over the points that an input view of the object sees (S) and those that none sees (U).
The scale-invariant albedo error (s.i.) first multiplies the method's albedo by the per-channel scale that minimizes its error over S, as in NeRFactor~\cite{zhang2021nerfactor} and TensoIR~\cite{jin2023tensoir}.
Transmission is measured on the White Room alone, since the Kitchen has no transmissive material.
Coverage (Cov.) is the share of the ground-truth materials of the two scenes that a method's surface reaches with at least 20 points.

\paragraph{Light sources}
A light source is a connected emitting region: a lamp, a connected emitting part of a mesh, or an emitting triangle of IRIS, with sources within 10\,cm of each other counted as one.
Light from outside is measured by the HDRI columns instead, so emitters within 30\,cm of a ground-truth window or outside the room are not counted.
A source matches a ground-truth source when their emitting points come within 30\,cm.
Precision is the share of a method's sources that match, and recall the share of the three ground-truth strip lights of the Kitchen that are matched; the White Room has no indoor light source, so every source there is a false one.

\paragraph{HDRI}
We render each method's outdoor light as an environment map in the axes of the ground truth, with every mesh hidden and each sun added as a disc of its irradiance.
Light that lies at a place rather than in a direction, such as the emitting window panels of IRIS, enters as its mean over 1500 points in the free space of the room.
We compare the maps only over the directions from which outdoor light enters the ground-truth room, those in which at least 0.5\% of these points see out of the scene, and in units of the median ground-truth radiance.
The irradiance error (irr.) is the RMSE of the irradiance that the map gives a diffuse surface, over all normals and relative to the mean ground-truth irradiance.
The map error (map) is the RMSE of $\log(1+L)$ of the radiance $L$.
The sun error (sun) is the angle between the method's sun and the ground-truth sun.

\paragraph{Shading}
Shading is measured at every test view of the five synthetic scenes.
The ground truth is the diffuse illumination of Hypersim and the diffuse direct and indirect passes of Cycles for the Bitterli scenes.
A method's shading is the diffuse term of its own render divided by its albedo, in grey, and is zero where it has no surface.
We compare the shadings where the ground truth shows a diffuse surface that is not an emitter, a metal, a mirror, glass, or a window.
The error is the squared error over the squared ground-truth shading, at the original scale with no scale fitted, since a fitted scale would forgive the ambiguity between light and albedo.
The ground-truth shading is first brought into the unit of the input frames, by the median ratio of the frames to the ground-truth render.
Both shadings are clipped at the 99th percentile of the ground-truth shading in the view, since sun patches are 10 to 50 times brighter than the rest of the room and would carry the whole error; the sun is measured in the HDRI columns.

\subsection{Editing}
\label{sec:supp_editing}

An edit is an object, material, or lighting change, written as one script that is applied to the Blender scene of every method and to the ground-truth scene; no agent takes part.
An object edit removes, moves, turns, or adds an object, together with what rests on it.
A material edit gives an object or a room part a new material.
A lighting edit turns the sun, replaces the sky, or switches on a lamp.
Positions and directions in an edit, such as where an object moves or where the sun points, are given in the coordinates of the ground truth and mapped into each method's coordinates by its similarity transform (\Cref{sec:supp_scene_gt}).
A method with no object for the target keeps its render unchanged.
IRIS and IIF store the light transport in a cached light field, which cannot follow an edit, so we bake their materials and light sources onto our mesh and render them in Blender.

\begin{figure*}[p]
\centering
\includegraphics[width=\textwidth]{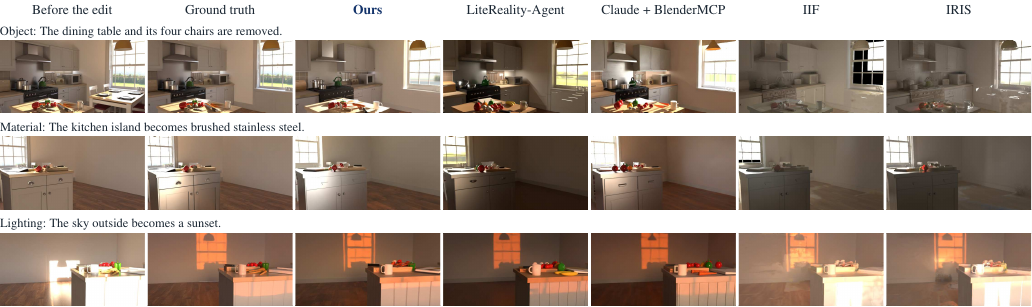}
\caption{\textbf{Edits of the Kitchen.} Each row is one edit, written above it, at one test view: the image of that view before the edit, the ground truth after it, and each method after it.}
\label{fig:supp_edits_kitchen}
\end{figure*}

\begin{figure*}[p]
\centering
\includegraphics[width=\textwidth]{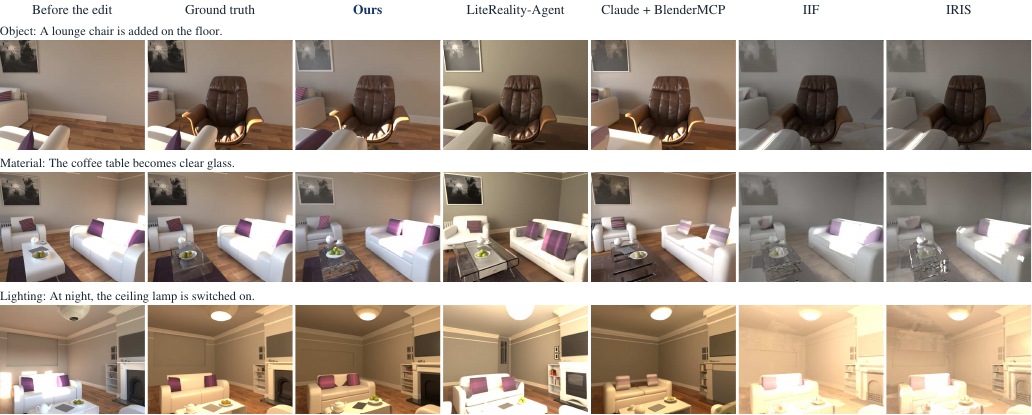}
\caption{\textbf{Edits of the White Room.} Each row is one edit, written above it, at one test view: the image of that view before the edit, the ground truth after it, and each method after it.}
\label{fig:supp_edits_white_room}
\end{figure*}

\begin{figure*}[p]
\centering
\includegraphics[width=\textwidth]{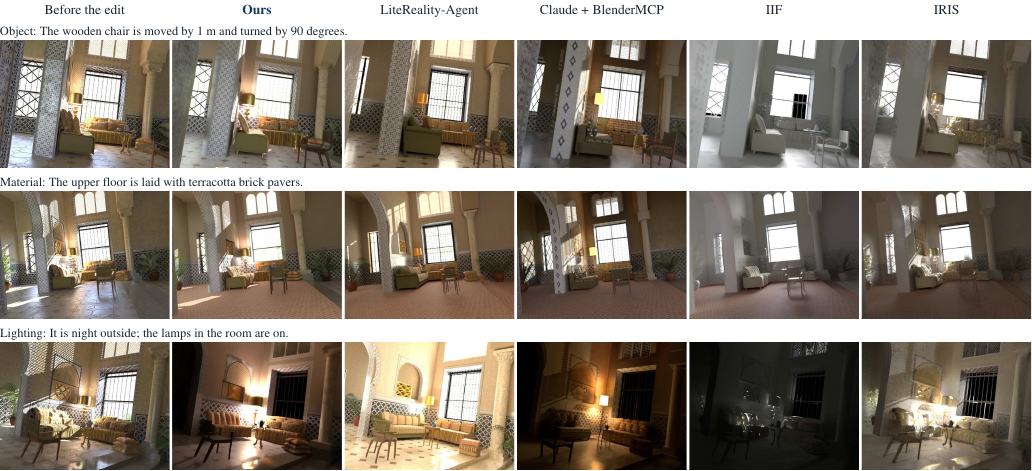}
\caption{\textbf{Edits of ai\_031\_006.} Each row is one edit, written above it, at one test view: the image of that view before the edit, and each method after it.}
\label{fig:supp_edits_ai_031_006}
\end{figure*}

\begin{figure*}[p]
\centering
\includegraphics[width=\textwidth]{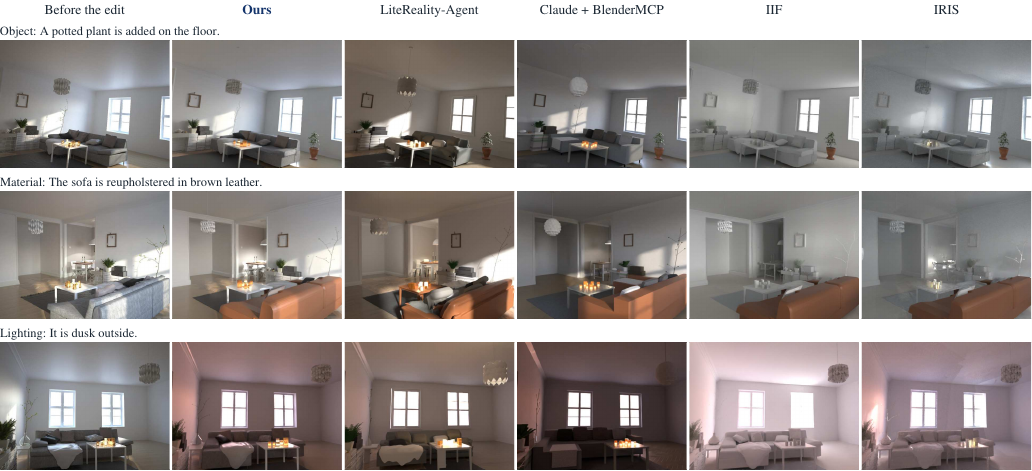}
\caption{\textbf{Edits of ai\_043\_010.} Each row is one edit, written above it, at one test view: the image of that view before the edit, and each method after it.}
\label{fig:supp_edits_ai_043_010}
\end{figure*}

\begin{figure*}[p]
\centering
\includegraphics[width=\textwidth]{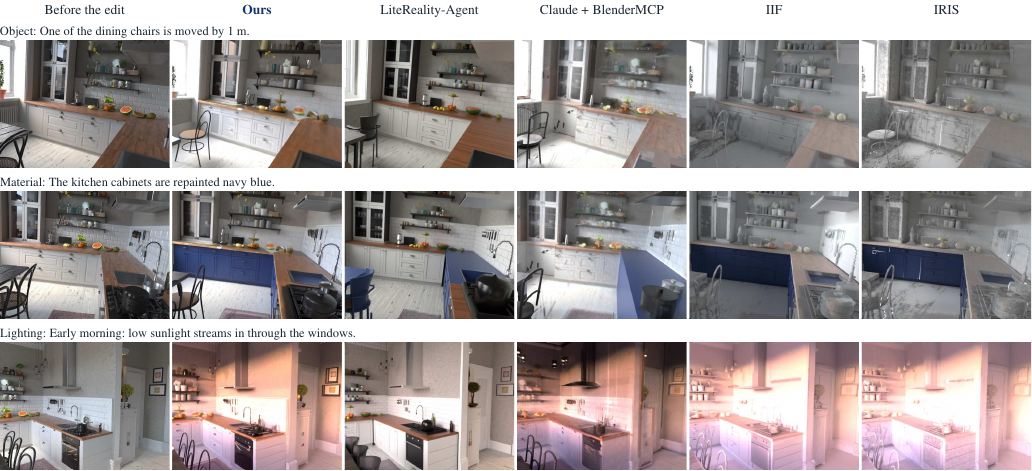}
\caption{\textbf{Edits of ai\_048\_006.} Each row is one edit, written above it, at one test view: the image of that view before the edit, and each method after it.}
\label{fig:supp_edits_ai_048_006}
\end{figure*}

\begin{figure*}[p]
\centering
\includegraphics[width=\textwidth]{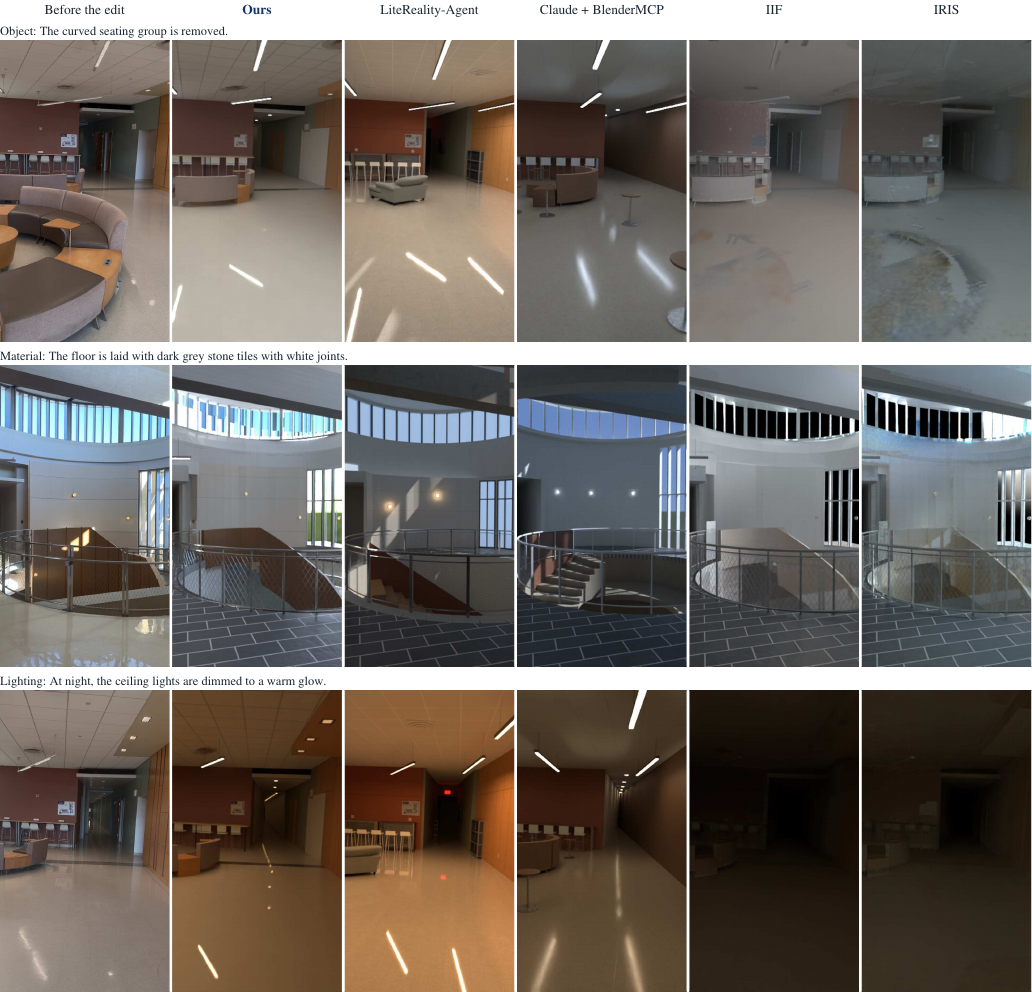}
\caption{\textbf{Edits of Real 1.} Each row is one edit, written above it, at one test view: the image of that view before the edit, and each method after it.}
\label{fig:supp_edits_real1}
\end{figure*}

\begin{figure*}[p]
\centering
\includegraphics[width=\textwidth]{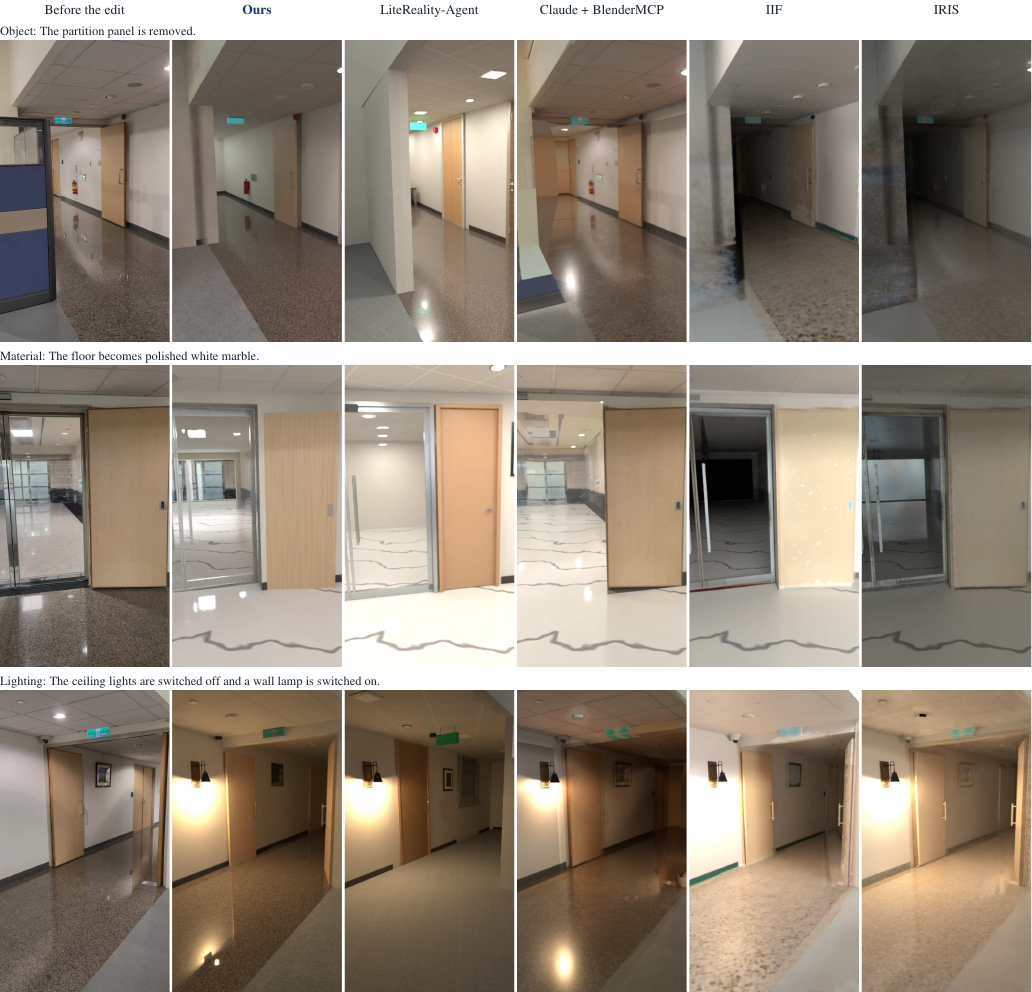}
\caption{\textbf{Edits of Real 2.} Each row is one edit, written above it, at one test view: the image of that view before the edit, and each method after it.}
\label{fig:supp_edits_real2}
\end{figure*}

\begin{figure*}[p]
\centering
\includegraphics[width=\textwidth]{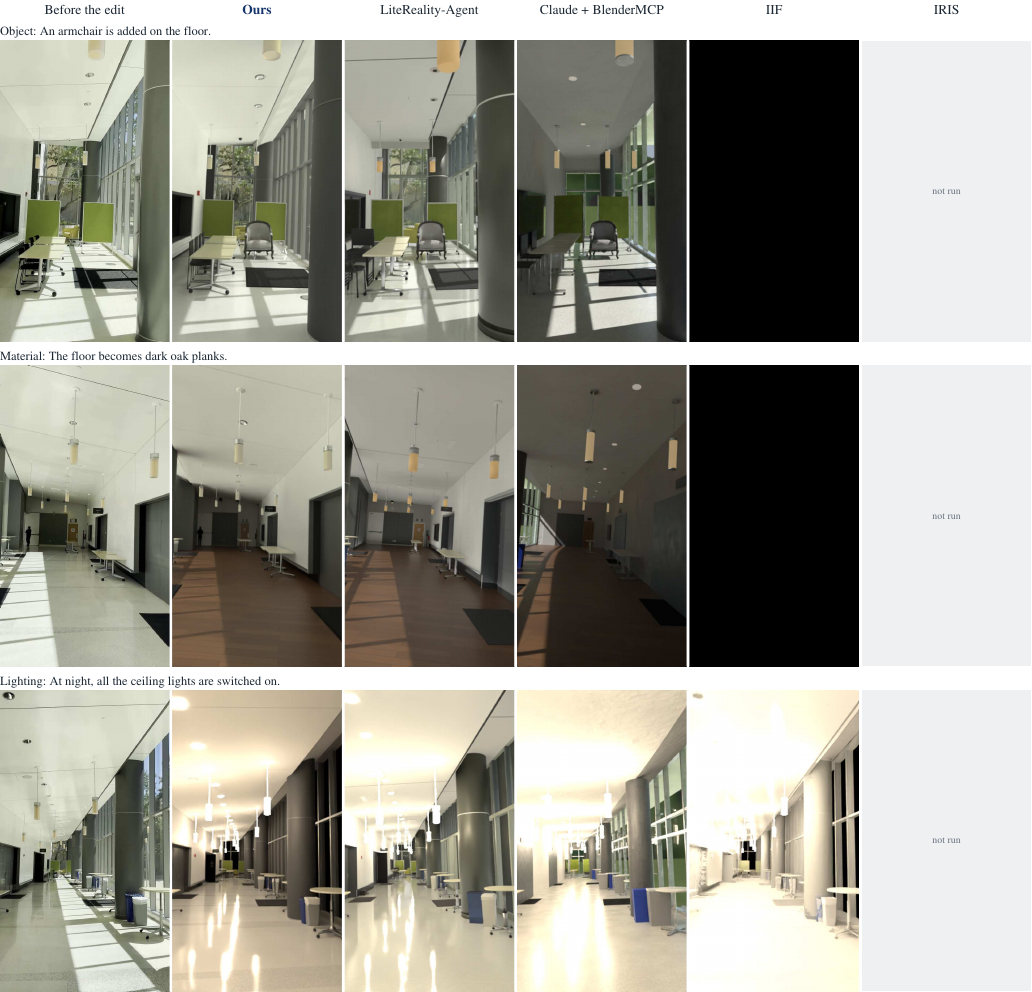}
\caption{\textbf{Edits of Real 3.} Each row is one edit, written above it, at one test view: the image of that view before the edit, and each method after it. IRIS has no run on Real 3.}
\label{fig:supp_edits_real3}
\end{figure*}

\begin{figure*}[p]
\centering
\includegraphics[width=\textwidth]{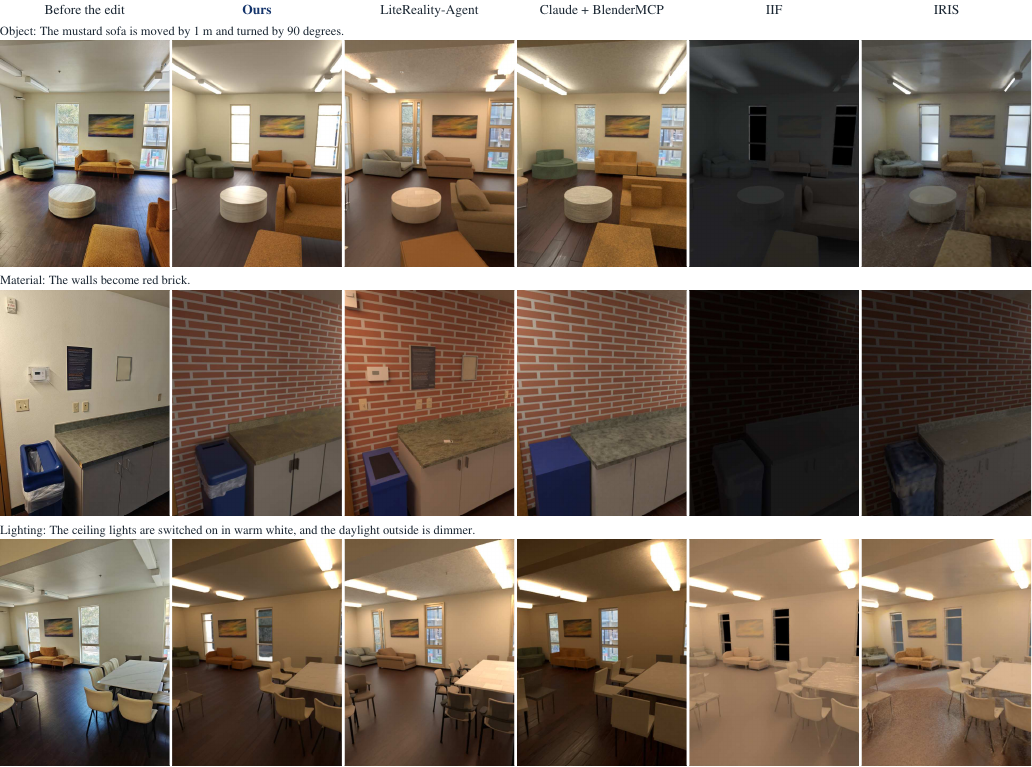}
\caption{\textbf{Edits of Real 4.} Each row is one edit, written above it, at one test view: the image of that view before the edit, and each method after it.}
\label{fig:supp_edits_real4}
\end{figure*}

\begin{figure*}[p]
\centering
\includegraphics[width=\textwidth]{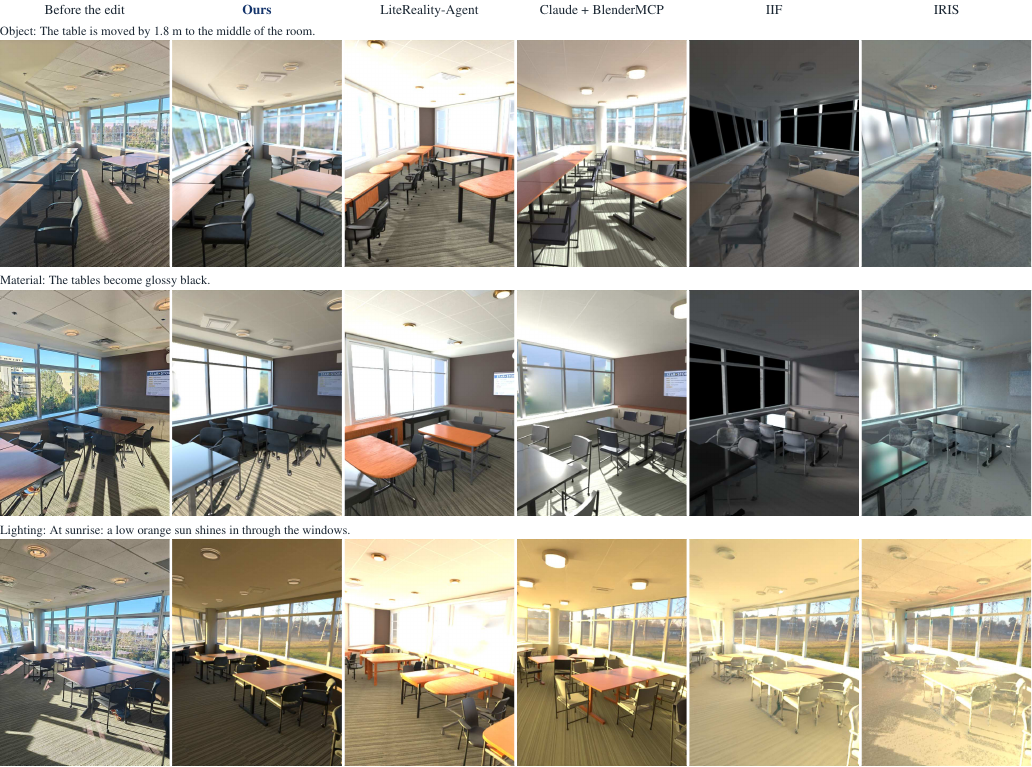}
\caption{\textbf{Edits of Real 5.} Each row is one edit, written above it, at one test view: the image of that view before the edit, and each method after it.}
\label{fig:supp_edits_real5}
\end{figure*}

\Cref{fig:supp_edits_kitchen,fig:supp_edits_white_room,fig:supp_edits_ai_031_006,fig:supp_edits_ai_043_010,fig:supp_edits_ai_048_006,fig:supp_edits_real1,fig:supp_edits_real2,fig:supp_edits_real3,fig:supp_edits_real4,fig:supp_edits_real5} show three edits of each scene, one object, one material, and one lighting edit, each at one of its three test views.
Night edits are brightened by the same exposure for every method.

\paragraph{Comparison with the ground truth}
\Cref{tab:edits} uses the Kitchen and the White Room, whose ground-truth scenes can be edited.
It averages 665 edits: 265 material, 265 lighting, and 135 object edits.
Each edit is rendered in Cycles at the three test views that the edited objects cover most, or, for lighting edits, that change most, and an image counts only where the ground-truth render changes.
We compare each method's render after the edit with the ground-truth render after the same edit by DreamSim~\cite{fu2023dreamsim} and PSNR, in sRGB, and average over the images of each kind.
Both measures include the re-rendering error of the method, which the edit does not remove.
We leave out targets that are not one object in every method, and eight Kitchen object edits in which the script moves the wrong objects in the ground-truth scene.

\subsection{Re-rendering}
\label{sec:supp_rerendering}

We render each method's scene at the test views of \Cref{tab:supp_scenes}, with the same cameras for every method.
The scenes in Blender are rendered in Cycles with 64 samples per pixel and denoising; IRIS and IIF are rendered by their own renderers.
We compare each render with the captured image by PSNR, SSIM, LPIPS~\cite{zhang2018unreasonable}, DISTS~\cite{ding2020image}, and DreamSim~\cite{fu2023dreamsim}, average over the test views of each scene, and then over the scenes.
LPIPS uses the AlexNet backbone.

\begin{figure*}[p]
\centering
\includegraphics[width=\textwidth]{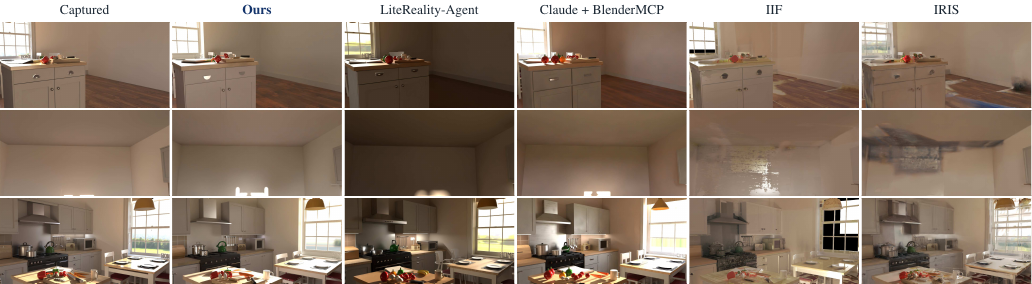}
\caption{\textbf{Re-rendering of the Kitchen.} Each row is one test view: the captured image and each method's render.}
\label{fig:supp_rerender_kitchen}
\end{figure*}

\begin{figure*}[p]
\centering
\includegraphics[width=\textwidth]{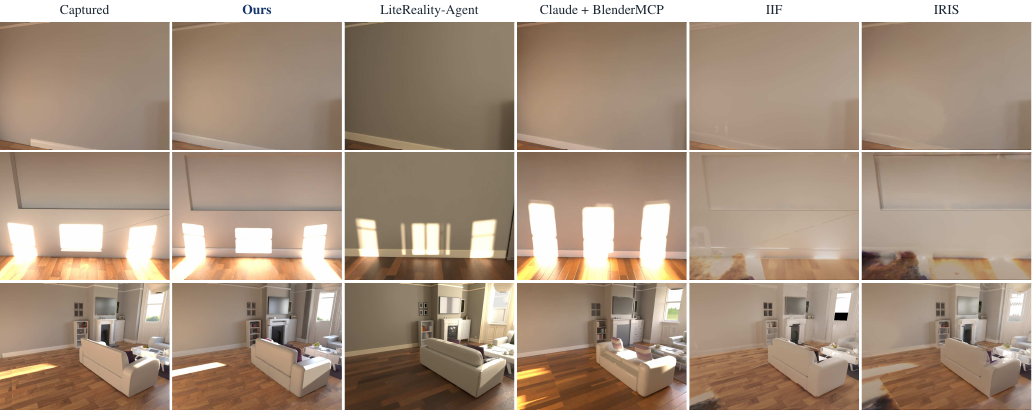}
\caption{\textbf{Re-rendering of the White Room.} Each row is one test view: the captured image and each method's render.}
\label{fig:supp_rerender_white_room}
\end{figure*}

\begin{figure*}[p]
\centering
\includegraphics[width=\textwidth]{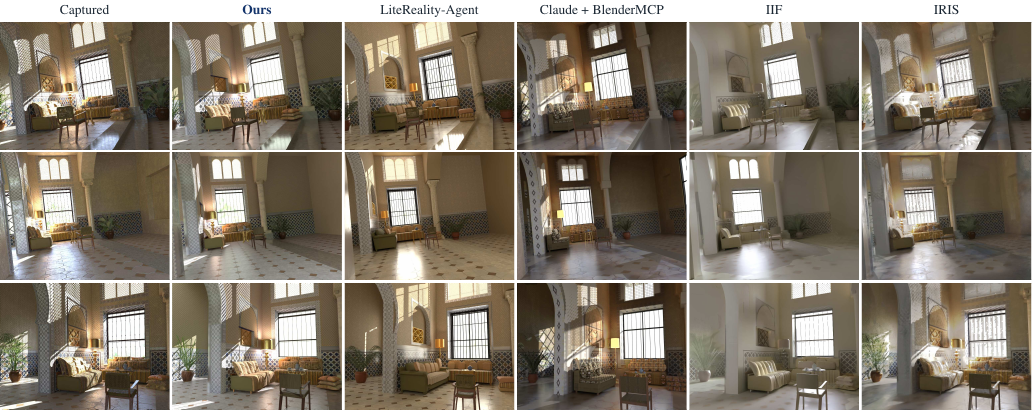}
\caption{\textbf{Re-rendering of ai\_031\_006.} Each row is one test view: the captured image and each method's render.}
\label{fig:supp_rerender_ai_031_006}
\end{figure*}

\begin{figure*}[p]
\centering
\includegraphics[width=\textwidth]{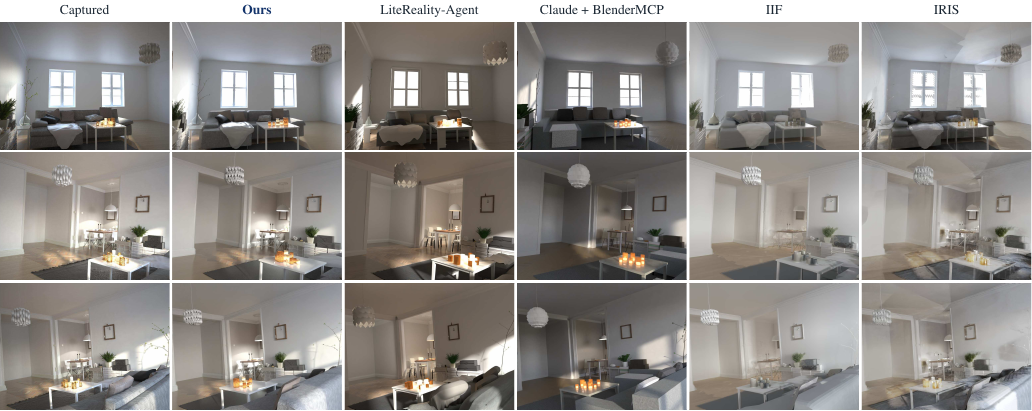}
\caption{\textbf{Re-rendering of ai\_043\_010.} Each row is one test view: the captured image and each method's render.}
\label{fig:supp_rerender_ai_043_010}
\end{figure*}

\begin{figure*}[p]
\centering
\includegraphics[width=\textwidth]{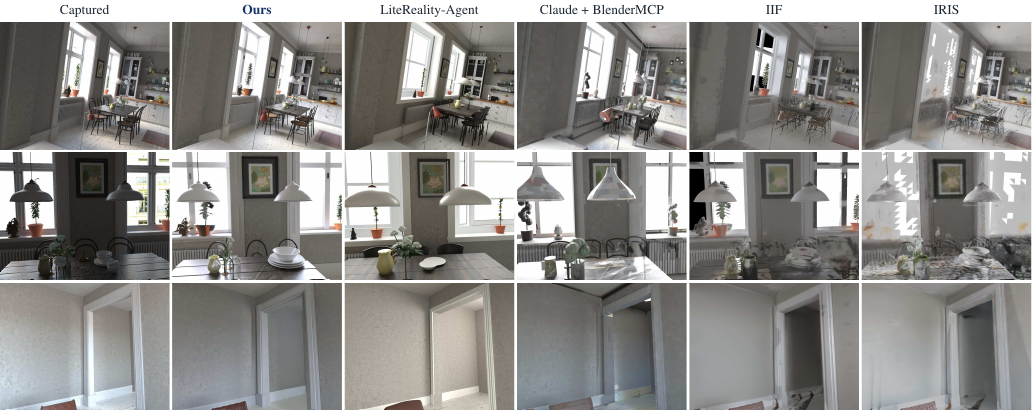}
\caption{\textbf{Re-rendering of ai\_048\_006.} Each row is one test view: the captured image and each method's render.}
\label{fig:supp_rerender_ai_048_006}
\end{figure*}

\begin{figure*}[p]
\centering
\includegraphics[width=\textwidth]{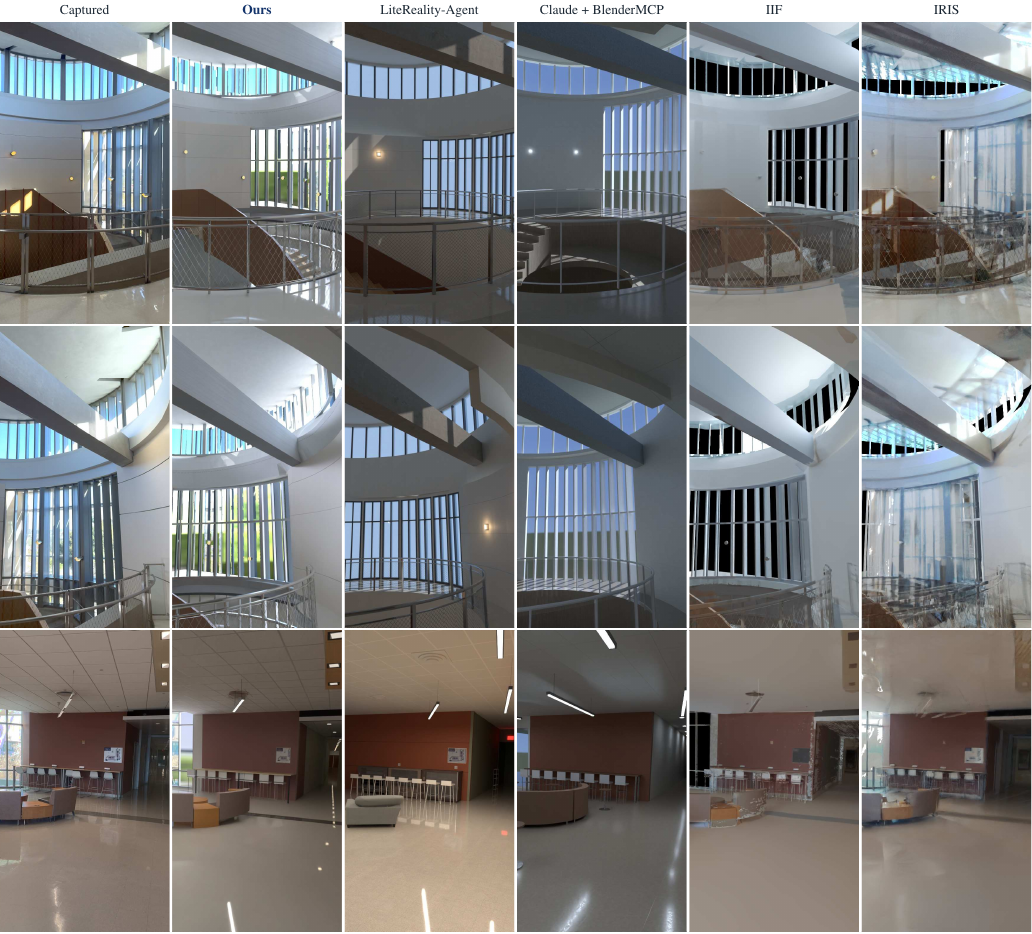}
\caption{\textbf{Re-rendering of Real 1.} Each row is one test view: the captured image and each method's render.}
\label{fig:supp_rerender_real1}
\end{figure*}

\begin{figure*}[p]
\centering
\includegraphics[width=\textwidth]{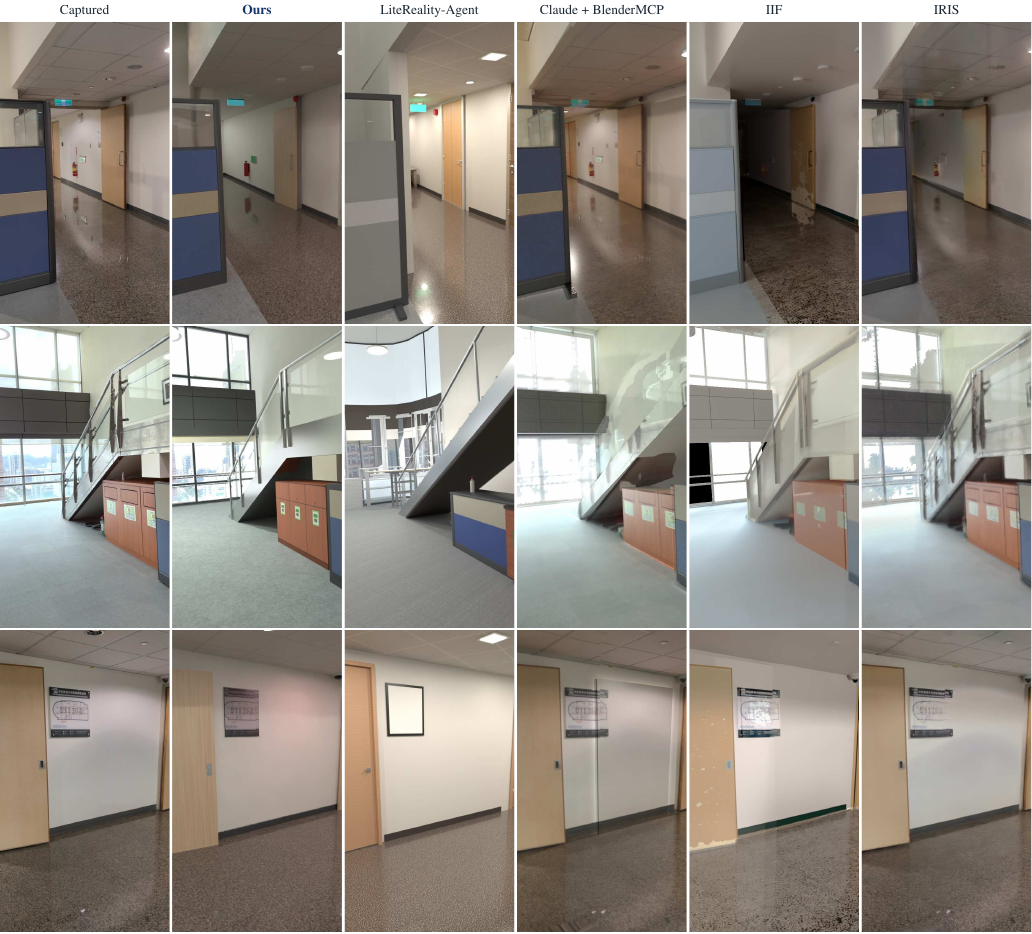}
\caption{\textbf{Re-rendering of Real 2.} Each row is one test view: the captured image and each method's render.}
\label{fig:supp_rerender_real2}
\end{figure*}

\begin{figure*}[p]
\centering
\includegraphics[width=\textwidth]{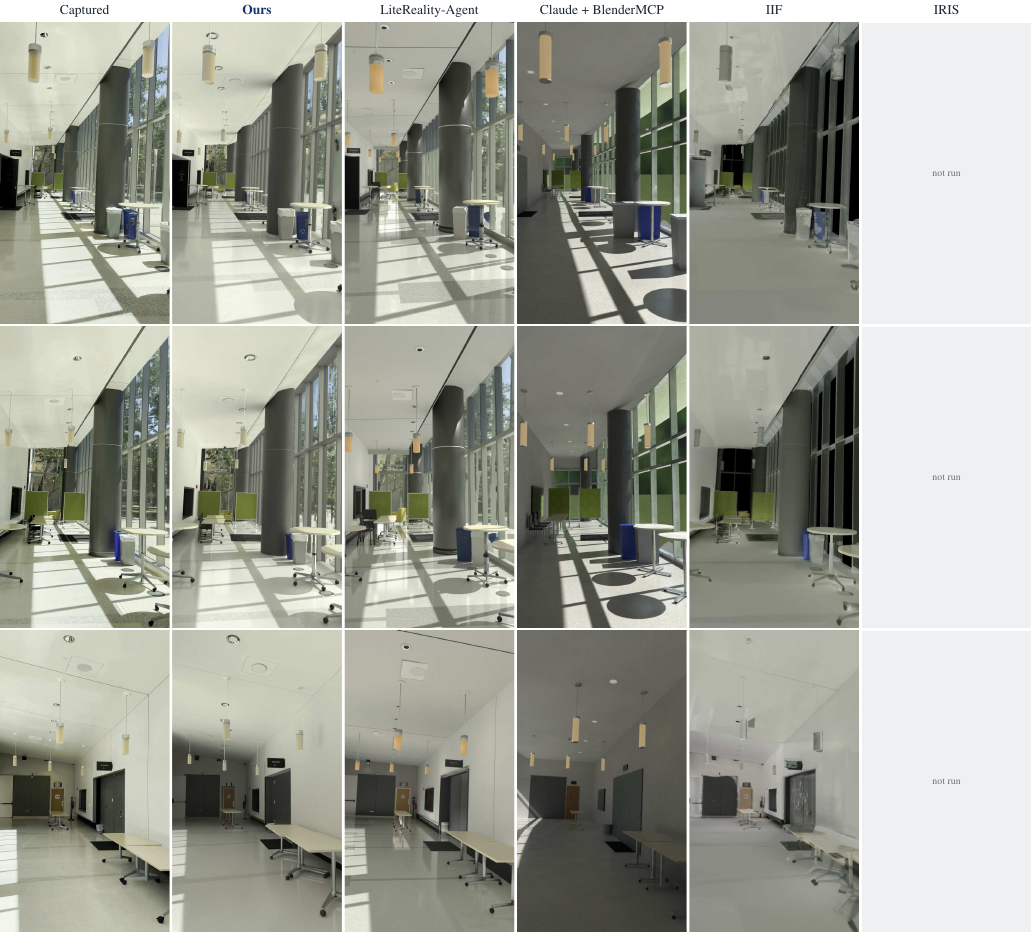}
\caption{\textbf{Re-rendering of Real 3.} Each row is one test view: the captured image and each method's render. IRIS has no run on Real 3.}
\label{fig:supp_rerender_real3}
\end{figure*}

\begin{figure*}[p]
\centering
\includegraphics[width=\textwidth]{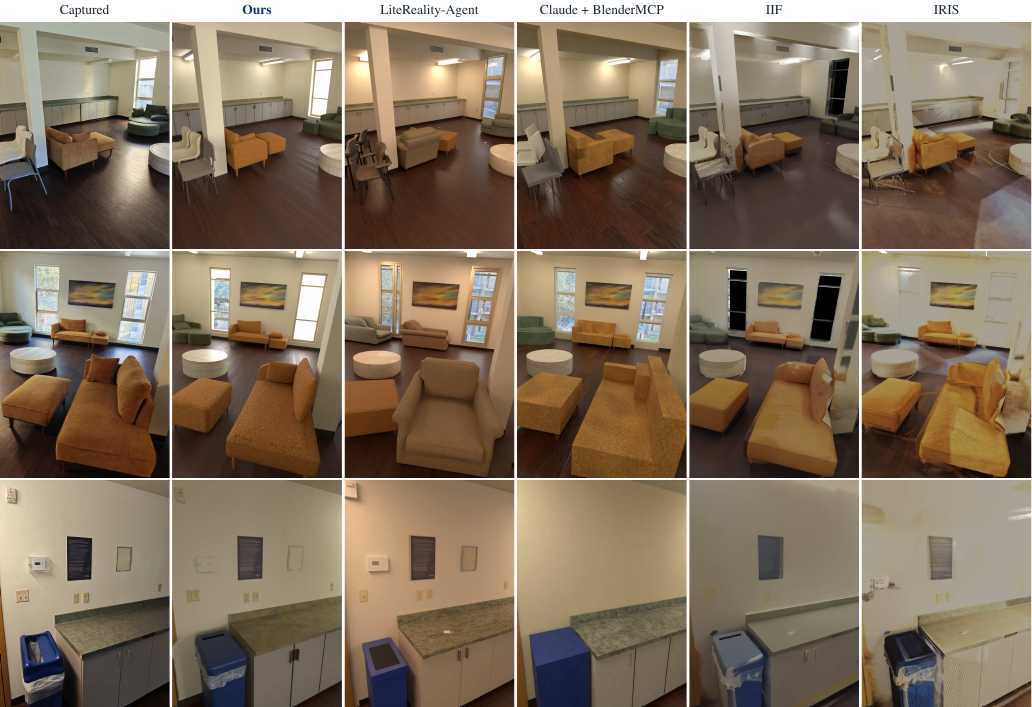}
\caption{\textbf{Re-rendering of Real 4.} Each row is one test view: the captured image and each method's render.}
\label{fig:supp_rerender_real4}
\end{figure*}

\begin{figure*}[p]
\centering
\includegraphics[width=\textwidth]{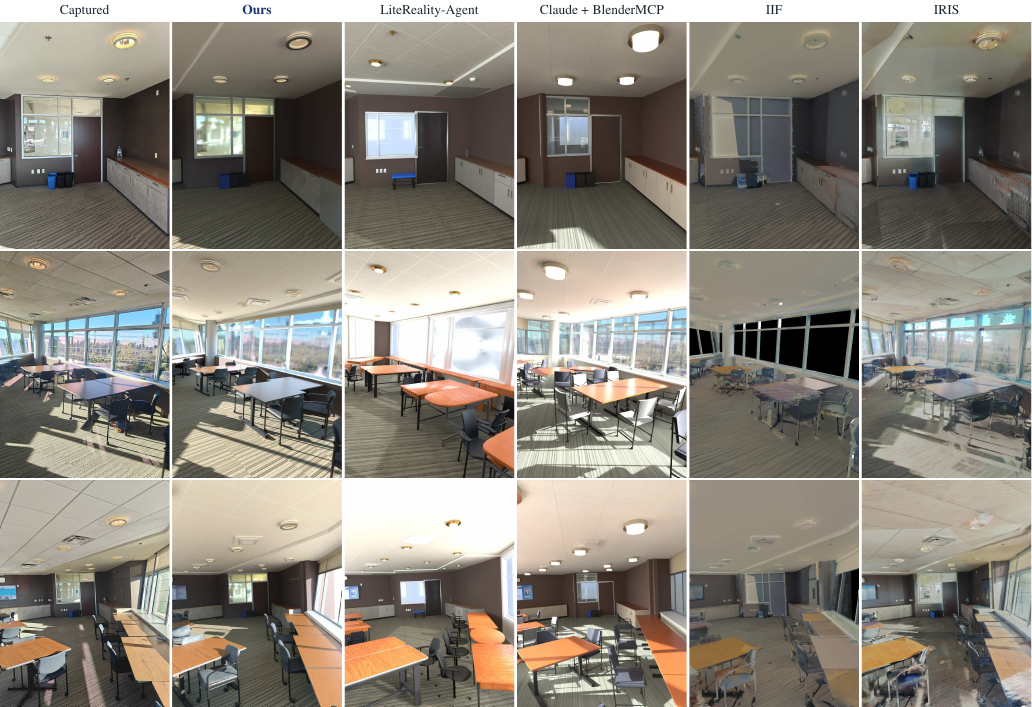}
\caption{\textbf{Re-rendering of Real 5.} Each row is one test view: the captured image and each method's render.}
\label{fig:supp_rerender_real5}
\end{figure*}

\Cref{fig:supp_rerender_kitchen,fig:supp_rerender_white_room,fig:supp_rerender_ai_031_006,fig:supp_rerender_ai_043_010,fig:supp_rerender_ai_048_006,fig:supp_rerender_real1,fig:supp_rerender_real2,fig:supp_rerender_real3,fig:supp_rerender_real4,fig:supp_rerender_real5} show three test views of each scene, the ones at one sixth, one half, and five sixths of its list of test views, so that the views are not chosen by their result.
On Real 4, the view at one half is replaced by a nearby test view, since its estimated camera does not match its image.

\subsection{Ablation}
\label{sec:supp_ablation}

\paragraph{Runs}
We run each variant once on each of the ten scenes and compare it with the final run of the same scene.
\Cref{tab:ablation} reports four of them, ai\_031\_006, the Kitchen, Real 1, and Real 3, and \Cref{tab:supp_ablation_all} reports all ten.
Every variant uses the code and the models of the final runs, Claude Opus 5.5 with high effort for the planner and every stage agent.
No person writes to a run, and a run that stops early is not restarted.

\paragraph{$-$ skills, $-$ tools, $-$ verification}
These three variants ablate the Texture and Lighting stages, which build the materials and the lighting.
Each starts from the geometry of the final run and refuses any geometry stage.
All three receive the same first message, which says that the geometry is done, the run should make the materials and the lighting, and nothing about the variant.
\emph{$-$ skills} removes the 26 case skills and the workflow of the Texture and Lighting stage skills, which advises what to do and in which order, and keeps how each tool is called and what it returns.
\emph{$-$ tools} removes the tools of the two stages that select regions, fit materials and light, and fill a surface from the input views, together with the MVInverse estimates and every mention of them in the skills.
The agents keep Blender, TRELLIS.2, and the scripts that record a material, a light source, and the sun, and they can write any code of their own.
\emph{$-$ verification} removes the completeness check of the two stages, the photometric reports, and the thresholds that hold the planner's stop.
The agents can still render the scene and compare it with the input views themselves.

\paragraph{$-$ adaptive planning}
This variant removes the planner and runs all five stages from the input of the scene.
Code dispatches the stages in the order Object-3D, Background, Transformation, Texture, and Lighting, each with a fixed task and the verification report of the stage before it.
The stages run in this order twice, and each stage of the second pass receives the photometric report, the renders beside the input views, and the judge's descriptions from the end of the first pass.
The stop thresholds are off, so the run ends after the second pass.
The stage agents, skills, and tools are unchanged.

\paragraph{Measures}
The test-view columns of \Cref{tab:ablation} average PSNR and DreamSim over the four scenes, as in \Cref{sec:supp_rerendering}.
The ground-truth columns use the two synthetic scenes: AbsRel and Shad. as in \Cref{sec:supp_scene_gt}, and the RMSE of the albedo (\Cref{eq:supp_albedo}) of the surface that each test-view pixel shows, at the original scale.
The variants without the geometry stages keep the geometry of the final run, so their AbsRel equals the full system's.

\begin{table*}[t]
\centering
\scriptsize
\setlength{\tabcolsep}{2pt}
\resizebox{\textwidth}{!}{%
\begin{tabular}{@{}l cc cc cc cc cc cc cc cc cc cc@{}}
\toprule
& \multicolumn{2}{c}{Kitchen} & \multicolumn{2}{c}{White Room} & \multicolumn{2}{c}{ai\_031\_006} & \multicolumn{2}{c}{ai\_043\_010} & \multicolumn{2}{c}{ai\_048\_006}
& \multicolumn{2}{c}{Real 1} & \multicolumn{2}{c}{Real 2} & \multicolumn{2}{c}{Real 3} & \multicolumn{2}{c}{Real 4} & \multicolumn{2}{c}{Real 5} \\
\cmidrule(lr){2-3}\cmidrule(lr){4-5}\cmidrule(lr){6-7}\cmidrule(lr){8-9}\cmidrule(lr){10-11}\cmidrule(lr){12-13}\cmidrule(lr){14-15}\cmidrule(lr){16-17}\cmidrule(lr){18-19}\cmidrule(lr){20-21}
variant & PSNR$\uparrow$ & DS$\downarrow$ & PSNR$\uparrow$ & DS$\downarrow$ & PSNR$\uparrow$ & DS$\downarrow$ & PSNR$\uparrow$ & DS$\downarrow$ & PSNR$\uparrow$ & DS$\downarrow$
& PSNR$\uparrow$ & DS$\downarrow$ & PSNR$\uparrow$ & DS$\downarrow$ & PSNR$\uparrow$ & DS$\downarrow$ & PSNR$\uparrow$ & DS$\downarrow$ & PSNR$\uparrow$ & DS$\downarrow$ \\
\midrule
Artisan3D (full)      & 17.73 & 0.115 & \textbf{20.51} & \textbf{0.097} & \textbf{16.19} & \textbf{0.113} & \textbf{19.26} & \textbf{0.087} & \textbf{15.43} & \textbf{0.088} & \textbf{16.06} & \textbf{0.175} & \textbf{17.58} & 0.182 & \textbf{17.14} & \textbf{0.120} & \textbf{15.33} & \textbf{0.173} & \textbf{12.59} & \textbf{0.205} \\
\midrule
$-$ adaptive planning & 15.90 & 0.125 & 17.49 & 0.137 & 12.66 & 0.199 & 16.01 & 0.158 & 12.25 & 0.292 & 11.29 & 0.358 & 14.81 & 0.303 & 14.36 & 0.205 & 15.03 & 0.188 & 12.39 & 0.257 \\
$-$ skills            & 16.75 & 0.124 & 19.74 & 0.132 & 15.39 & 0.123 & 18.34 & 0.114 & 15.12 & 0.116 & 15.04 & 0.206 & 17.34 & \textbf{0.170} & 16.38 & 0.137 & 14.72 & 0.182 & 12.45 & 0.224 \\
$-$ tools             & 16.81 & 0.141 & 20.33 & 0.098 & 15.76 & 0.127 & 18.58 & 0.116 & 14.99 & 0.110 & 15.82 & 0.189 & 17.26 & 0.192 & 15.96 & 0.148 & 15.00 & 0.177 & 12.55 & 0.210 \\
$-$ verification      & \textbf{17.80} & \textbf{0.107} & 19.91 & 0.102 & 15.49 & 0.131 & 17.95 & 0.120 & 14.77 & 0.111 & 15.57 & 0.189 & 15.52 & 0.240 & 13.94 & 0.173 & 14.82 & 0.176 & 11.00 & 0.251 \\
\bottomrule
\end{tabular}}
\caption{\textbf{Ablation on all ten scenes.} PSNR and DreamSim (DS) at the test views of each scene, for the variants of \Cref{tab:ablation}. The best of each column is in bold.}
\label{tab:supp_ablation_all}
\end{table*}

\subsection{User Study}
\label{sec:supp_user_study}

\begin{figure*}[t]
\centering
\includegraphics[width=\textwidth]{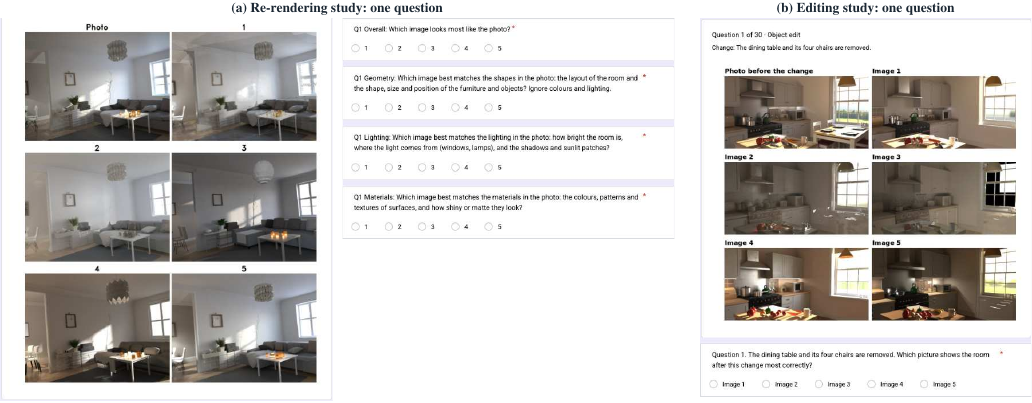}
\caption{\textbf{The two user studies as the participants see them.} (a) A re-rendering question: the photo of a view and the renders of all methods at that view, numbered in a random order, followed by four questions. (b) An editing question: the photo before the edit, the edit in words, and the renders of all methods after it. The five answer options of each question, one per line in the form, are shown here in one row.}
\label{fig:supp_study_form}
\end{figure*}

We run two studies as online forms on all ten scenes (\Cref{fig:supp_study_form}).
Each question shows the renders of all methods, numbered in an order drawn per question and without the method names.
IRIS has no run on Real 3, so the questions of that scene show four renders.

\paragraph{Re-rendering}
Seventeen participants answer 20 questions, two test views per scene.

\paragraph{Editing}
Fifteen participants answer 30 questions, one object, one material, and one lighting edit per scene, shown in \Cref{fig:supp_edits_kitchen} to \Cref{fig:supp_edits_real5}.

\paragraph{Score}
\Cref{tab:study} reports, per method, the share of the answers that choose its render, over the questions that show it.

\subsection{Time and Cost}
\label{sec:supp_time_cost}

\begin{figure*}[t]
\centering
\includegraphics[width=\textwidth]{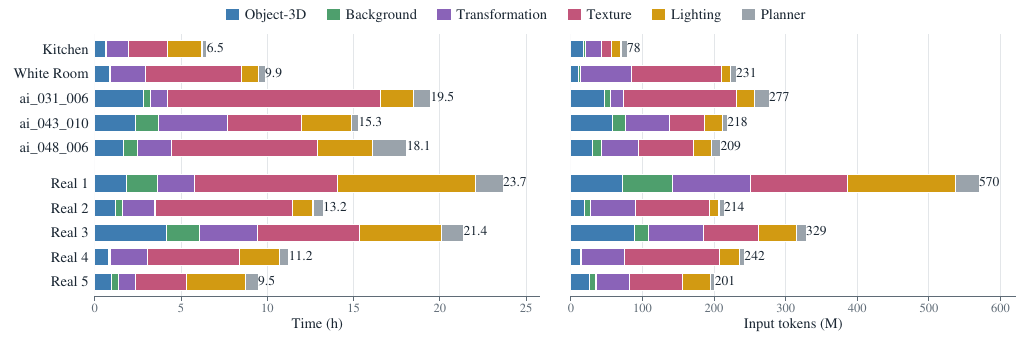}
\caption{\textbf{Time and input tokens of every run, per stage.} Each bar is one run, split by stage, with its total at the end. A stage's segment sums all of its stage agents in the run, and the planner's time is the time of the run in which no stage agent works.}
\label{fig:supp_profile}
\end{figure*}

\Cref{fig:supp_profile} reports the time and the input tokens of every run, split by stage.

\paragraph{Time}
The time of a run leaves out the stretches in which the run was stopped and resumed later.
The time of a stage is the sum over its stage agents, each from the planner's call to the agent's return.
The planner's time is the rest of the run, in which no stage agent works.

\paragraph{Tokens}
Tokens are the usage that the API reports for each model turn, summed over the planner and the stage agents.
Input tokens include the cached context that every turn reads again.
The tokens of the judge are not counted.
Per run, Artisan3D reads a median of 225\,M input tokens and generates 1.8\,M output tokens, LiteReality-Agent 80\,M and 0.9\,M, and Claude + BlenderMCP a mean of 18\,M and 0.13\,M over five of the scenes.

\paragraph{Stages}
Over the ten runs, the Texture stage takes 43\% of the time and 37\% of the input tokens, and the Lighting stage 21\% and 15\%.
The three geometry stages together take 31\% and 43\%, and the planner 6\% and 5\%.

\end{document}